\documentclass[letterpaper]{article} %
\usepackage[preprint]{aaai2027}
\usepackage[hyphens]{url}  %
\usepackage{graphicx} %
\usepackage{natbib}  %
\usepackage{caption} %
\usepackage{amsmath}
\usepackage{booktabs}
\usepackage{multirow}
\usepackage{makecell}
\usepackage{tabularx}
\usepackage{amssymb}
\usepackage{subcaption}
\usepackage{longtable}
\usepackage[ruled,vlined]{algorithm2e}

\newif\ifshowchanges
\showchangesfalse
\ifshowchanges
  \usepackage{xcolor}
  \definecolor{approvedgreen}{RGB}{0,135,0}
  \DeclareRobustCommand{\chg}[1]{\ifvmode\leavevmode\fi{\color{red}#1}}
  \DeclareRobustCommand{\apr}[1]{\ifvmode\leavevmode\fi{\color{approvedgreen}#1}}
\else
  \DeclareRobustCommand{\chg}[1]{\ifvmode\leavevmode\fi#1}
  \DeclareRobustCommand{\apr}[1]{\ifvmode\leavevmode\fi#1}
\fi

\title{Multi-Resolution Satellite Data Processing for\\Contextually Relevant Land Use--Land Cover Mapping}
\author{
    \apr{Raman Kumar\textsuperscript{\rm 1}},
    \apr{Aatif Nisar Dar\textsuperscript{\rm 2}},
    \apr{Aaditeshwar Seth\textsuperscript{\rm 1}}
}
\affiliations{
    \apr{\textsuperscript{\rm 1}Indian Institute of Technology Delhi, New Delhi, India}\\
    \apr{\textsuperscript{\rm 2}Virginia Tech, Blacksburg, Virginia, USA}\\
    \apr{raman.kumar@alumni.iitd.ac.in, aatifnd@vt.edu, aseth@cse.iitd.ac.in}
}

\begin{document}

\maketitle

\begin{abstract}
Scrub-shrub areas and rain-fed farmlands form a major share of India’s semi-arid and dryland landscapes but are difficult to distinguish reliably in global land-use products derived from satellite data, such as Google’s Dynamic World, because these classes have highly similar spectral signatures. The absence of large, geographically distributed, high-quality training datasets prevents current state-of-the-art global land-cover models from accurately capturing the differences and restricts their usefulness for restoration planning, agroforestry, and ecological monitoring. To address this challenge, we present a scalable pipeline that automatically identifies a diverse \apr{sample} of \apr{high-resolution} (1.19 m) RGB satellite map tiles from across India, \apr{applies computer-vision methods to} these tiles to accurately delineate the two classes, \apr{and} then uses the delineated areas to automatically create training datasets that can be used on \apr{medium-resolution (10\,m)} spectral satellite data to produce wall-to-wall maps. The sampling is done using a greedy \apr{information-theoretic} algorithm that can be applied on a less accurate land-use product, to eventually build improved classifiers that can transform it into a more accurate end product. This strategy keeps monetary and compute costs low \apr{by acquiring and processing high-resolution} imagery for only 3\% of the geographic area. The methodology is fairly generic and can be adapted to improving the classification of other land-use classes too. In addition to successfully improving the accuracy of \apr{scrub-shrub} and farm classes, we also show that a new class of \apr{agro-horticultural} plantations can be introduced in a similar manner. Finally, we use this method to produce \apr{annual pan-India land-use maps} from 2017 to 2025\apr{, used by organizations for drought monitoring and farm-stress estimation}.
\end{abstract}

\begin{links}
    \link{\apr{Code}}{https://github.com/ramank1137/Scrubland-Field-Delineation}
    \link{\apr{Dataset}}{https://doi.org/10.5281/zenodo.25161825}
\end{links}

\section{Introduction}

\subsection{Background and Motivation}
Scrublands are an important component of India's semi-arid and dryland landscapes, supporting biodiversity, groundwater recharge, pastoral livelihoods, and rural commons that provide fodder, fuelwood, and grazing resources \cite{madhusudan2023mapping, mcgahey2014pastoralism}. Yet, these open natural ecosystems have historically been classified as ``wastelands'' within administrative frameworks, contributing to their neglect in restoration and land-management programs and increasing their vulnerability to agricultural conversion, infrastructure development, urban expansion, and tree plantations \cite{jodha2000waste, gadgil2013ecology, lahiri2023grassland, lahiri2025india, arasumani2018not}.

Accurately distinguishing scrublands from agricultural land remains challenging in existing Land Use Land Cover (LULC) products \cite{xu2024comparative, macdougall2026global, madhusudan2023mapping, brown2022dynamic, karra2021global, zanaga2022esa}. This distinction is particularly difficult in India's semi-arid landscapes, where scrublands and rain-fed farms can exhibit similar spectral and seasonal vegetation characteristics. As a result, broad land-cover models may fail to capture the regional differences needed to reliably separate these two land-use classes.

A key limitation is the lack of large, geographically representative training datasets that capture the diversity of India's \apr{agro-ecological zones (AEZs)}. Building such datasets through field surveys or exhaustive manual interpretation of very-high-resolution imagery is costly and difficult to scale nationally. The challenge is therefore not only to design better classifiers, but to generate sufficient high-quality training labels from a limited amount of high-resolution imagery.

\begin{figure*}[t]
    \centering
    \includegraphics[width=\textwidth]{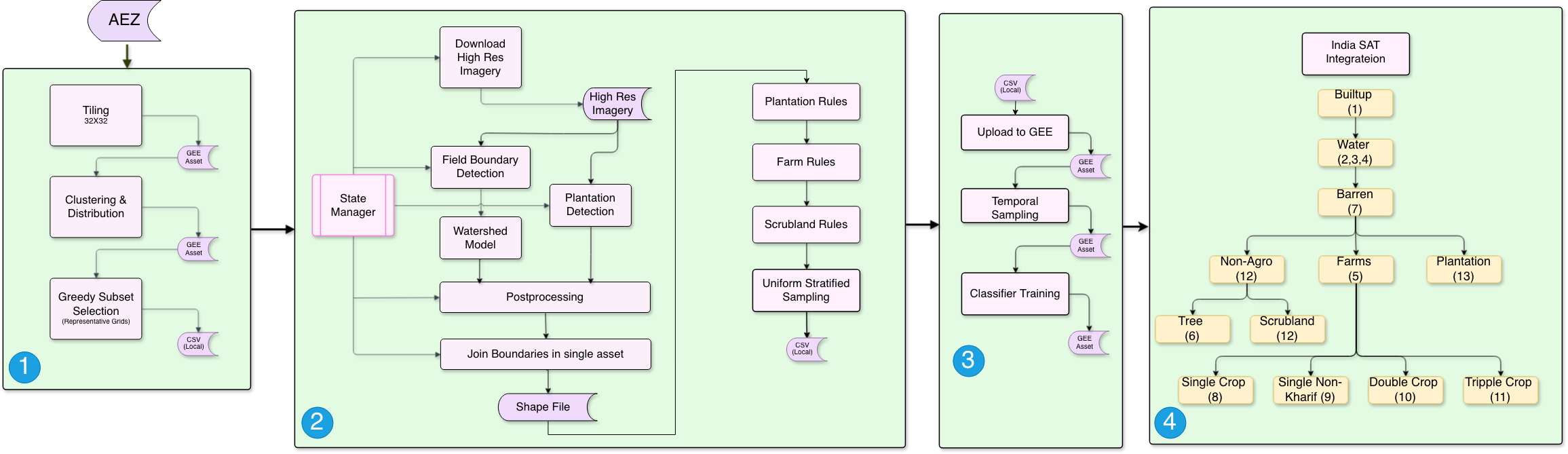}
    \caption{\apr{Overview of the proposed pipeline: (1) representative grid selection; (2) high-resolution boundary delineation and high-confidence filtering; (3) AEZ-specific training; (4) integration with IndiaSAT V3 LULC.}}
    \label{fig:pipeline}
\end{figure*}

\subsection{Present Study and Contributions}

We address this challenge through a multi-resolution framework that selectively uses very-high-resolution imagery to generate high-confidence training labels for scalable land-use classification at 10 m resolution. Representative regions are first selected across India's \apr{AEZs}, after which computer-vision models and geometric and textural filtering are used to derive reliable labels for the target classes. These labels are then used to train region-specific classifiers for national-scale mapping. We evaluate the framework primarily on the challenging scrubland--farmland distinction and further demonstrate its extensibility by introducing agro-horticultural plantations as an additional land-use class.

The main contributions of this work are:

\begin{enumerate}
\item \textbf{Representative sampling of high-resolution imagery:} We propose an information-theoretic sampling strategy to identify a small subset of locations that captures the landscape diversity within each \apr{AEZ}, reducing the amount of high-resolution imagery required for label generation.

\item \textbf{Automated generation of high-confidence training labels:} We combine high-resolution computer-vision models with geometric and textural filtering to derive reliable training samples for farms, scrublands, and plantations with limited manual annotation.

\item \textbf{Regionally contextualized 10\,m land-use classification:} We use the generated labels to train \apr{AEZ-specific} classifiers and produce annual pan-India LULC maps from 2017--2025 with improved separation of scrublands and farms and an explicit agro-horticultural plantation class. \apr{The maps and code are publicly released, and the maps are used by organizations for drought monitoring and farm-stress estimation.}
\end{enumerate}

\section{Related Work}

\textbf{Global and specialized land-cover products.}
Recent global LULC products such as Dynamic World, Esri Global Land Cover, and ESA WorldCover provide wall-to-wall land-cover maps at \apr{10\,m} resolution from Sentinel imagery using globally distributed training datasets \cite{brown2022dynamic, karra2021global, zanaga2022esa}. These products provide valuable globally consistent baselines, but do not always resolve regionally important land-use distinctions reliably. In particular, distinguishing scrublands from rain-fed agricultural land remains challenging, while agro-horticultural plantations are generally not represented as a distinct land-use class. Comparative assessments have similarly reported lower accuracies for shrubland and related heterogeneous vegetation classes \cite{xu2024comparative, madhusudan2023mapping}. More specialized products, such as WRI Global Pasture Watch, improve the representation of grasslands and pastures using globally distributed reference samples and multi-temporal satellite features \cite{parente2024annual}, but operate at coarser spatial resolution and target broader grassland categories rather than the land-use distinctions considered here.

\apr{\textbf{India-specific land-cover products.} India's official AWiFS-based LULC maps are annual at 56\,m (up to 2022--23), and the LULC-50K series is at about 24\,m (latest cycle 2015--16) \cite{nrsc_awifs, nrsc_lulc50k}; the research maps of \citet{roy2015development} and \citet{moulds2018spatio} are at 100\,m and end before 2011. None provides annual 10\,m coverage for 2017--2025, so we compare against global 10\,m products.}

\textbf{High-resolution imagery for land-parcel delineation.}
A complementary body of work uses very-high-resolution imagery and computer vision to recover object-level land-cover structure. Encoder--decoder architectures such as FracTAL-ResUNet have been used to delineate smallholder agricultural fields, while object-detection and instance-segmentation methods have been applied to structures such as tree crowns, plantations, and built-up features \cite{waldner2021detect, wang2022unlocking, zheng2019large}. More recently, foundation segmentation models such as Segment Anything have also been adapted to remote-sensing imagery \cite{kirillov2023segment, osco2023segment}. These approaches demonstrate the value of high-resolution imagery for extracting precise spatial boundaries, but are generally applied directly to produce local or regional mapping outputs.

\textbf{Positioning of this work.}
Our work connects high-resolution object delineation with scalable medium-resolution land-use classification. Rather than treating very-high-resolution imagery as the final mapping substrate, we use it selectively to generate high-confidence training labels from representative locations across India's \apr{AEZs}. These labels are then transferred to 10 m satellite representations to train region-specific classifiers for national-scale mapping. This allows high-resolution imagery to provide detailed structural supervision while limiting the geographic area that must be processed at high resolution. \apr{High-resolution imagery is needed for the labels because smallholder field boundaries and plantation structure are not resolved at 10\,m; delineating Indian fields requires imagery finer than about 2\,m \cite{wang2022unlocking}.}

\section{Methodology}

Our framework combines very-high-resolution (1.19 m) imagery with medium-resolution (10 m) satellite representations to generate land-use maps at national scale. The central design principle is to restrict the computationally expensive high-resolution processing to a small set of representative locations, use these locations to derive high-confidence training labels, and subsequently transfer this supervision to 10 m imagery that can be processed wall-to-wall. To account for India's substantial ecological and agricultural heterogeneity, the framework operates independently across the country's 19 \apr{AEZs}.

As illustrated in Fig.~\ref{fig:pipeline}, the pipeline consists of four stages. First, representative regions are selected within each AEZ using an information-theoretic sampling strategy. Second, computer-vision models are applied to high-resolution imagery from these regions to generate candidate farm, non-agricultural, and plantation segments, which are filtered to retain high-confidence training labels. Third, these labels are used to train AEZ-specific classifiers on 10 m satellite representations. Finally, predictions from all AEZs are combined and integrated with the existing \apr{IndiaSAT V3} LULC framework \apr{\cite{IndiaSatPaper}} to produce annual pan-India maps.

\subsection{Representative \apr{Grid} Selection}

Processing very-high-resolution imagery uniformly across India is computationally expensive. We therefore select a small but representative subset of locations independently within each of India's 19 \apr{AEZs}. Each AEZ is partitioned into a set of grids,
\begin{equation}
G = \{g_1, g_2, \ldots, g_N\}
\end{equation}
where each grid covers approximately $9 \times 9$ km and consists of $32 \times 32$ image tiles at zoom level 17. This grid size is large enough to capture heterogeneous mosaics of farms, scrublands, and plantations while remaining computationally tractable for subsequent high-resolution processing. Our objective is to select a subset $S \subset G$, with $|S| = p$ and $p \ll N$, that preserves the landscape variability of the complete AEZ.

\textbf{Grid representation.}
To characterize landscape variability, we use Google's 64-dimensional AlphaEarth satellite embeddings \cite{brown2025alphaearth}, which encode spectral, temporal, and structural information at \apr{10\,m} resolution. Urban, water, and barren pixels are excluded using the existing IndiaSAT V3 LULC layer, so that the analysis focuses on landscapes relevant to the target classes.

For each candidate grid, approximately 100 valid embedding vectors are \apr{randomly} sampled. The samples from all grids within an AEZ are pooled and partitioned into 32 clusters using AEZ-specific $k$-means clustering. \apr{We chose $k=32$ from a sensitivity study over $k \in \{8, 16, 32, 48, 64\}$ across all 19 AEZs and three random seeds: it is more granular than 8 or 16 clusters while avoiding the fragmentation and instability observed at 48 and 64 (extended version, Tables S5--S6).} Each grid $g_i$ is subsequently represented by a normalized cluster-frequency distribution,
\begin{equation}
P_i = (p_{i1}, p_{i2}, \ldots, p_{ik}),
\end{equation}
where $p_{ij}$ denotes the proportion of valid pixels in grid $g_i$ assigned to cluster $j$.

The AEZ-wide distribution is defined as
\begin{equation}
P_{\mathrm{AEZ}}=\frac{1}{N}\sum_{g_i \in G} P_i,
\end{equation}
while the aggregate distribution of a selected subset $S$ is
\begin{equation}
P_S = \frac{1}{|S|} \sum_{g_i \in S} P_i.
\end{equation}
We seek a subset whose aggregate distribution closely matches $P_{\mathrm{AEZ}}$, such that the selected locations preserve the mixture of landscape patterns observed across the complete AEZ.

\textbf{Greedy representative selection.}
Finding the optimal subset by evaluating all combinations of $p$ grids is computationally infeasible. We therefore construct $S$ greedily using Jensen--Shannon (JS) divergence as the measure of distributional similarity. At each iteration, we select the candidate grid whose inclusion minimizes the divergence between the resulting subset distribution and the AEZ-wide distribution:
\begin{equation}
g^* = \underset{g_i \in G \setminus S}{\arg\min}\;
D_{\mathrm{JS}}\left(P_{\mathrm{AEZ}} \parallel P_{S \cup \{g_i\}}\right).
\end{equation}
The \apr{JS} divergence is defined as
\begin{equation}
D_{\mathrm{JS}}(P \parallel Q) =
\frac{1}{2}D_{\mathrm{KL}}(P \parallel M)
+
\frac{1}{2}D_{\mathrm{KL}}(Q \parallel M),
\end{equation}
where
\begin{equation}
M = \frac{1}{2}(P + Q),
\end{equation}
and $D_{\mathrm{KL}}$ denotes the Kullback--Leibler divergence \apr{\cite{kullback1951information, lin1991divergence}}.

The procedure is repeated until the desired sampling budget $p$ is reached. We evaluate sampling budgets corresponding to 1\%, 2\%, 3\%,  4\% and 5\% of the grids within each AEZ and use 3\% for the subsequent pipeline. This operating point provides a balance between preserving the landscape distribution of the complete AEZ and limiting the amount of high-resolution imagery that must be acquired and processed. \apr{The Representative Sampling Evaluation subsection of Evaluation and Results} evaluates this choice by comparing the proposed greedy JS-divergence strategy against random selection and examining the sensitivity of representativeness to the sampling budget.

\begin{figure*}[t]
    \centering
    \includegraphics[
        width=\textwidth,
        height=0.8\textheight,
        keepaspectratio
    ]{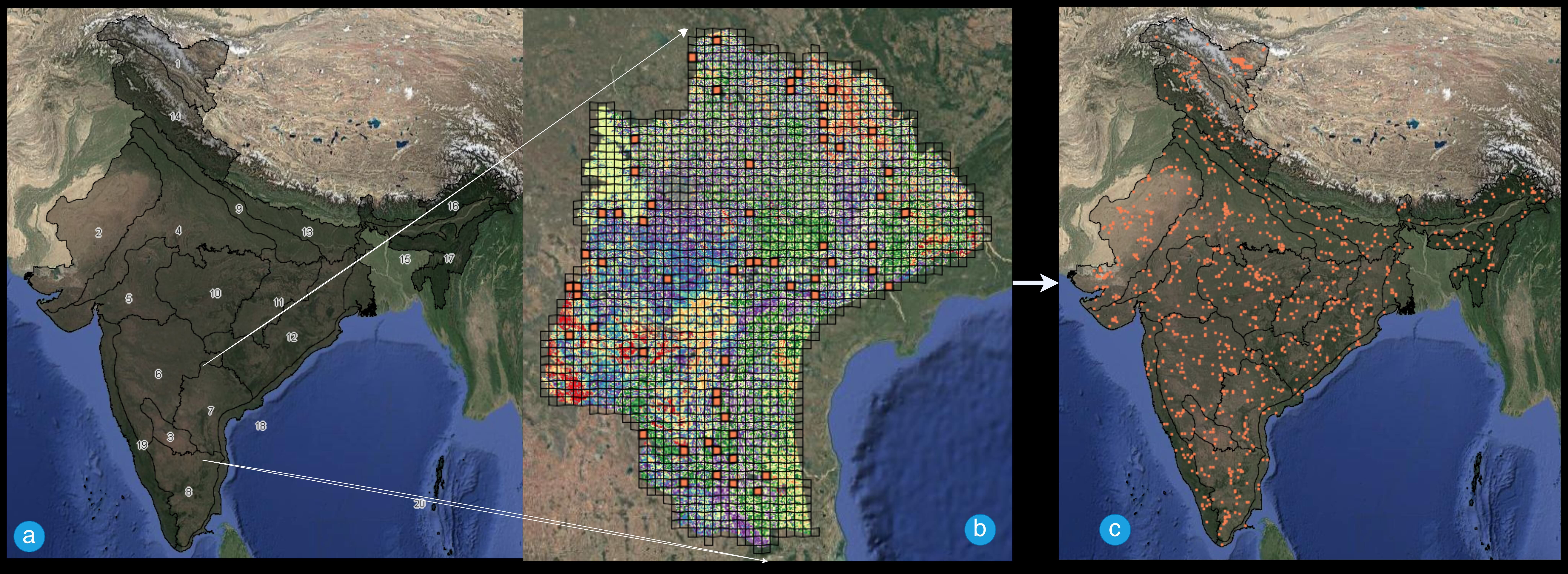}
    \caption{\apr{Representative grid selection across India. (a) India divided into AEZs. (b) For AEZ 7, the candidate grids, their clusters, and the selected grids (orange). (c) Representative grids selected across India.}}
    \label{fig:Rep_fig}
\end{figure*}

Each selected $32 \times 32$ grid is subsequently divided into four $16 \times 16$ processing blocks for high-resolution image acquisition and boundary delineation. Figure~\ref{fig:Rep_fig} illustrates the selection procedure and the spatial distribution of the selected regions across India.

\subsection{High-Resolution Label Generation}

For each selected processing block, we acquire RGB imagery at 1.19 m spatial resolution and use computer-vision models to generate candidate land-use segments. Farm and non-agricultural candidates are obtained from a pretrained field-boundary segmentation model, while agro-horticultural plantations are detected using a separately trained instance-segmentation model.

\apr{The model outputs are treated as candidates, not labels: the goal of this stage is a reliable set of training examples, not a complete map at 1.19\,m.}

\subsubsection{Farm and Non-Agricultural Segment Generation}

We use the pretrained FracTAL-ResUNet field-boundary model of \citet{wang2022unlocking}, trained on more than 10,000 annotated agricultural field boundaries from India. The model operates on $256 \times 256$ high-resolution image patches and predicts field-extent and boundary-probability maps. Predictions from all patches within a processing block are mosaicked and converted into contiguous segments using hierarchical watershed segmentation following the original implementation.

Although the model was developed specifically for agricultural-field delineation, its outputs exhibit systematically different spatial characteristics over cultivated and non-agricultural landscapes. Agricultural regions typically produce compact, field-like segments with relatively regular geometry and mostly smooth texture, whereas scrublands and other non-agricultural regions tend to produce larger, irregular segments with greater internal heterogeneity. We exploit these differences rather than treating every predicted segment as an agricultural field.

\subsubsection{Plantation Segment Generation}

Unlike agricultural fields, no suitable pretrained model was available for delineating agro-horticultural plantations in our setting. We therefore trained a dedicated YOLOv11 \cite{khanam2024yolov11} instance-segmentation model using 1.19 m RGB imagery from plantation-rich regions in Karnataka and Maharashtra. The initial dataset contained 657 training images and 72 test images with 1,215 manually annotated plantation polygons.

Initial inference revealed false detections over natural tree clusters and other vegetation patterns with plantation-like spatial structure. To improve robustness, we introduced hard-negative samples from regions where such errors were frequent and applied CutMix-based augmentation \cite{yun2019cutmix} using annotated plantation instances. This increased the training set to 857 images and 1,415 polygon annotations. The final model was applied to the same $256 \times 256$ high-resolution image patches used in the farm segmentation stage, and predictions with confidence scores above 0.5 were retained as plantation candidates.

As with the farm and non-agricultural segments, these detections are treated as candidate regions rather than final training labels. Additional geometric filtering is applied in the subsequent refinement stage to remove implausibly small detections and large forest-like regions. Further details on dataset construction, augmentation, and model performance are provided in \apr{the extended version}.

\subsubsection{High-Confidence Segment Filtering}
\label{sec:boundary_refinement}

The candidate segments generated by the computer-vision models contain both reliable land-use objects and ambiguous or erroneous detections. Since these segments are used to generate training labels for the downstream 10 m classifier, we prioritize label precision over spatial coverage. We therefore retain only segments that satisfy class-specific geometric, textural, spatial, and contextual criteria\apr{, summarized in Table~\ref{tab:label_filtering}}.

\begin{table}[t]
\centering
\small
\setlength{\tabcolsep}{3pt}
\begin{tabularx}{\columnwidth}{l c X}
\toprule
\textbf{Class} & \textbf{Area (m$^2$)} & \textbf{Additional criteria} \\
\midrule
Farm &
500--2,000 &
Entropy $<1.0$; rectangularity $>0.67$; at least three neighboring candidates. \\
Non-agricultural &
60,000--5,000,000 &
$>50\%$ non-agricultural pixels in IndiaSAT. \\
Plantation &
1,000--20,000 &
Model confidence $>0.5$. \\
\bottomrule
\end{tabularx}
\caption{\apr{Criteria for retaining high-confidence candidate segments.}}
\label{tab:label_filtering}
\end{table}

\textbf{Farm candidates.}
Agricultural fields tend to exhibit relatively homogeneous interiors and regular parcel geometries, whereas naturally occurring non-agricultural regions are generally more heterogeneous and irregular. We characterize these differences using segment entropy, rectangularity, area, and spatial proximity to other farm candidates.

For each segment, local Shannon entropy is computed from image intensities \cite{shannon1948mathematical} as
\begin{equation}
H = -\sum_{i=1}^{L} p_i \log_2(p_i),
\end{equation}
where $p_i$ is the normalized frequency of intensity level $i$ within the local neighborhood and $L$ is the number of intensity levels. A segment-level entropy statistic is then computed over its interior to reduce the influence of high-contrast parcel boundaries. Lower values indicate greater internal homogeneity and are therefore more characteristic of cultivated fields.

Geometric regularity is measured using rectangularity,
\begin{equation}
R = \frac{A_{\mathrm{segment}}}{A_{\mathrm{MBR}}},
\end{equation}
where $A_{\mathrm{segment}}$ is the area of the segment and $A_{\mathrm{MBR}}$ is the area of its minimum-area bounding rectangle. Values approaching one correspond to increasingly rectangular shapes.

We retain farm candidates with segment entropy below 1.0, rectangularity greater than 0.67, and area between 500 and \apr{2,000\,m$^2$}. We additionally remove isolated detections by grouping neighboring farm candidates whose boundaries lie within 10 m of one another and retaining only groups containing at least three candidate segments. This spatial-consistency criterion suppresses isolated farm-like artifacts occurring within non-agricultural landscapes.

\textbf{Non-agricultural candidates.}
The FracTAL-ResUNet model typically produces substantially larger contiguous segments over scrub and other non-agricultural landscapes than over individual agricultural fields. We therefore retain candidate non-agricultural segments with areas between 60,000 and \apr{5,000,000\,m$^2$}. The upper bound prevents excessively large segments from creating computational difficulties during subsequent processing.

Large burnt or recently ploughed agricultural regions can occasionally produce similarly irregular segments. To reduce such false positives, candidate segments are cross-checked against the existing IndiaSAT LULC layer and retained only when more than 50\% of their pixels are classified as non-agricultural. This layer is used only as a contextual filtering criterion at this stage; the retained regions subsequently provide labels for the independently trained 10 m classifier.

\textbf{Plantation candidates.}
Plantation detections are filtered primarily by segment area to remove small isolated tree patches and implausibly large forest-like detections. We retain plantation segments between 1,000 and \apr{20,000\,m$^2$}, in addition to the model confidence threshold described in the previous section.

Segments satisfying these criteria constitute the high-confidence label set used for downstream sample generation and AEZ-specific classification.

\apr{\textbf{Threshold selection and validation.}
The final thresholds were set by visually inspecting whole candidate polygons on the 1.19\,m imagery across geographically diverse regions. We used 2,743 Geo-Wiki points that fall inside processed blocks to test the filters quantitatively across 810 threshold configurations (extended version, Tables S10--S12). Tightening the scrub/tree size threshold raises point precision from 0.70 to 0.99, and the most precision-oriented farm configuration reaches 1.00, at the expected cost of recall (0.21 and 0.10, respectively). This low coverage is by design: ambiguous segments, which are common in fragmented landscapes, are discarded rather than mislabeled, so difficult regions contribute fewer training samples rather than noisier ones. These diagnostic configurations informed, but were not adopted directly as, the production thresholds in Table~\ref{tab:label_filtering}.}

\subsection{\apr{Training-Sample Generation and AEZ-Specific Classification}}

The high-confidence segments retained in the previous stage are converted into training samples for classification at 10 m resolution. From each selected $16 \times 16$ processing block, approximately 150 spatially distributed samples are generated per class wherever sufficient labeled area is available. Samples from the target year and the preceding two years are treated independently, with each training instance represented by its corresponding 64-dimensional AlphaEarth embedding.

\apr{The 4,436 processed blocks yield 1,461,450 labeled training vectors, whereas about 400,000 vectors already reach Google Earth Engine's training-data limit of roughly 100\,MB} \cite{gorelick2017google}. Training a single pan-India model would therefore require aggressive subsampling of the available labels, limiting the representation of geographically diverse landscapes. We instead partition the training data by AEZ and train a separate Random Forest classifier for each zone \cite{breiman2001random}. This allows a larger fraction of the locally generated training samples to be retained while also enabling each classifier to learn decision boundaries specific to the ecological and agricultural conditions of its region\apr{, consistent with evidence that localized models outperform global ones \cite{hermosilla2022land, kerner2024accurate}}.

Each AEZ-specific classifier predicts three classes---farm, non-agricultural land, and plantation---and is applied wall-to-wall within its corresponding zone at \apr{10\,m} resolution. Predictions from all 19 AEZs are subsequently mosaicked to obtain national coverage.

\subsection{Integration into the Final LULC Framework}

The AEZ-specific predictions are integrated with the existing \apr{hierarchical} IndiaSAT framework to produce the final annual LULC maps. Built-up, water, and barren classes are first retained from the existing IndiaSAT layers. The remaining \apr{vegetated} pixels are assigned the farm, non-agricultural, or plantation labels predicted by the AEZ-specific classifiers.

\apr{Farm pixels are then split into cropping-intensity classes with the IndiaSAT crop-intensity method, non-agricultural pixels are split into tree/forest and scrubland with the IndiaSAT tree-cover classifier, and plantation predictions are kept as a distinct class. The results are mosaicked into annual 10\,m pan-India LULC maps for 2017--2025.}

\section{Evaluation and Results}
\label{sec:evaluation}

We evaluate the proposed framework along three dimensions. First, we examine whether the greedy representative-sampling strategy preserves the landscape distribution of each \apr{AEZ} more effectively than random selection and determine an appropriate sampling budget. Second, we assess the resulting maps against four public reference datasets containing both agricultural and scrub-like land-cover samples. Third, we conduct an additional class-specific evaluation using public farmland and natural-vegetation reference datasets. Detailed per-AEZ results, sensitivity analyses, and additional evaluations are provided in the \apr{extended version}.

\subsection{Representative Sampling Evaluation}
\label{sec:sampling_evaluation}

We evaluated the representative-grid-selection strategy across the 19 AEZs included in the experiment. For each AEZ, the sampled embedding vectors were clustered independently, and each candidate grid was represented by its normalized cluster-frequency distribution. The complete AEZ distribution was defined as the unweighted average of the normalized distributions of all candidate grids. All experiments in this section use $k=32$ clusters; sensitivity to the number of clusters is reported in the \apr{extended version}.

The proposed greedy strategy iteratively selected the grid that minimized the \apr{JS} divergence between the aggregate distribution of the selected subset and the complete AEZ distribution. We compared this strategy with random sampling without replacement using the same number of grids. For each AEZ and sampling budget, the random baseline was repeated 100 times. Sampling budgets ranging from 1\% to 5\% of the candidate grids were evaluated. Lower JS divergence indicates that the selected subset more closely preserves the landscape distribution of the complete AEZ.

\begin{table}[t]
\centering
\small
\setlength{\tabcolsep}{4pt}
\begin{tabular}{ccccc}
\toprule
\textbf{Budget} &
\textbf{Selected} &
\textbf{Greedy} &
\textbf{Random} &
\textbf{Greedy better} \\
\textbf{(\%)} &
\textbf{grids} &
\textbf{mean JS} &
\textbf{mean JS} &
\textbf{than random} \\
\midrule
1 & 377   & 0.003299 & 0.049311 & 19/19 \\
2 & 743   & 0.000947 & 0.025371 & 19/19 \\
3 & 1,109 & 0.000399 & 0.016674 & 19/19 \\
4 & 1,474 & 0.000239 & 0.012423 & 19/19 \\
5 & 1,841 & 0.000183 & 0.009867 & 19/19 \\
\bottomrule
\end{tabular}
\caption{\apr{Greedy and random representative-grid selection across 19 AEZs. Random values are averaged over 100 trials per AEZ and budget. JS values are unweighted means across AEZs.}}
\label{tab:representative_sampling}
\end{table}

\begin{table*}[t]
\centering
\small
\setlength{\tabcolsep}{5pt}
\begin{tabular}{llccccc}
\toprule
\textbf{Dataset \apr{(farm / scrub--tree support)}} &
\textbf{Product} &
\textbf{OA} &
\makecell{\textbf{Farm}\\\textbf{Precision}} &
\makecell{\textbf{Farm}\\\textbf{Recall}} &
\makecell{\textbf{Scrub--tree}\\\textbf{Precision}} &
\makecell{\textbf{Scrub--tree}\\\textbf{Recall}} \\
\midrule

\multirow{3}{*}{\makecell[l]{Dynamic World Test Tiles 2019\\\apr{(1,910,469 / 107,419 pixels)}}}
& Ours          & \textbf{69.86} & 98.56          & \textbf{71.66} & \textbf{16.79} & 37.96 \\
& WorldCover    & 67.28          & \textbf{99.16} & 69.00          & 10.10          & 36.68 \\
& Dynamic World & 50.54          & 98.33          & 50.05          & 12.11          & \textbf{59.21} \\
\midrule

\multirow{3}{*}{\makecell[l]{SRS Validation 2020\\\apr{(1,114 / 125 points)}}}
& Ours          & \textbf{74.01} & 97.76          & \textbf{74.33} & \textbf{35.04} & 71.20 \\
& WorldCover    & 70.14          & 98.52          & 71.90          & 26.67          & 54.40 \\
& Dynamic World & 68.04          & \textbf{98.94} & 67.15          & 27.62          & \textbf{76.00} \\
\midrule

\multirow{3}{*}{\makecell[l]{Geo-Wiki 2015\\\apr{(106,371 / 34,484 points)}}}
& Ours          & \textbf{75.42} & 92.09          & 77.96          & \textbf{58.21} & \textbf{67.58} \\
& WorldCover    & 72.85          & \textbf{93.23} & \textbf{79.08} & 57.25          & 53.64 \\
& Dynamic World & 41.93          & 91.78          & 39.52          & 39.00          & 49.37 \\
\midrule

\multirow{3}{*}{\makecell[l]{GLV 2015\\\apr{(154 / 70 points)}}}
& Ours          & \textbf{82.61} & \textbf{98.25} & \textbf{81.75} & \textbf{77.63} & \textbf{84.29} \\
& WorldCover    & 68.60          & 98.15          & 77.37          & 67.92          & 51.43 \\
& Dynamic World & 78.26          & 97.20          & 75.91          & 67.44          & 82.86 \\
\bottomrule
\end{tabular}
\caption{\apr{Farm versus scrub--tree evaluation using four public reference datasets restricted to India. Values are percentages; the best result for each metric and dataset is in bold. Reference support (farm / scrub--tree) is given under each dataset name.}}
\label{tab:farm_scrub_results}
\end{table*}

As shown in Table~\ref{tab:representative_sampling}, the greedy strategy produces substantially lower JS divergence than random selection at every tested budget. At the 3\% budget, the mean JS divergence decreases from 0.016674 under random selection to 0.000399 under greedy selection, corresponding to a 97.61\% reduction based on the aggregate means. Greedy selection also outperforms the mean random result in every evaluated AEZ at every sampling budget\apr{; at 3\%, the greedy subset is more representative than even the best of the 100 random trials in every AEZ (extended version, Table S4)}.

\apr{Increasing the budget improves representativeness with diminishing returns: relative to the total reduction in mean greedy JS divergence between the 1\% and 5\% budgets, the 2\%, 3\%, and 4\% budgets capture 75.49\%, 93.06\%, and 98.20\% of the improvement, respectively. Moving from 3\% to 5\% would increase the number of selected grids by 66.0\% (from 1,109 to 1,841) while reducing mean JS divergence by only a further 0.000216. We therefore adopt 3\% as the operating budget for the downstream high-resolution pipeline.}

\subsection{Evaluation Against Public Farm--Scrub Reference Data}
\label{sec:farm_scrub_evaluation}

We next evaluate the ability of the resulting LULC maps to distinguish agricultural land from scrub-dominated non-agricultural landscapes. Four public reference datasets\apr{, restricted to India,} are used: Dynamic World Test Tiles \apr{2019} \cite{dynamicworld_testtiles_v2}, \apr{SRS Validation 2020} \cite{liu2023srsval}, Geo-Wiki 2015 \cite{lesiv2025globalreference}, and GLV 2015 \cite{liu2019glv2015}. \apr{To our knowledge, these are the only public reference sets with both farm and scrub labels over India; their class support is given in Table~\ref{tab:farm_scrub_results}.}

The evaluation is formulated as a binary classification problem between \emph{farm} and \emph{scrub--tree}. The scrub and tree classes are combined because the proposed LULC framework identifies individual and sparse tree-covered pixels within scrub-dominated landscapes. The same harmonization is applied consistently to all evaluated products. Pixels belonging to classes outside the two evaluation categories are excluded from the binary comparison.

We compare the proposed maps with ESA WorldCover \cite{zanaga2022esa} and Google Dynamic World \cite{brown2022dynamic}. Esri Global Land Cover \cite{karra2021global} is not included in this binary comparison because its rangeland category does not provide a directly comparable scrub class. We report overall accuracy (OA), class precision, and class recall.

As shown in Table~\ref{tab:farm_scrub_results}, the proposed LULC achieves the highest \apr{OA} on all four reference datasets. Relative to the next-best product, the improvement in OA ranges from 2.57 percentage points on Geo-Wiki 2015 to 4.35 percentage points on GLV 2015.

All products obtain high farm precision, indicating that pixels predicted as agricultural land are generally reliable. The proposed map obtains the highest farm recall on three of the four datasets and the highest scrub--tree precision on all four datasets.

Dynamic World obtains higher scrub--tree recall on Dynamic World Test Tiles \apr{2019} and \apr{SRS Validation 2020}, but this is accompanied by lower scrub--tree precision and lower \apr{OA}. This pattern suggests a comparatively broader assignment of pixels to non-agricultural vegetation, recovering more reference scrub--tree samples while introducing more false-positive predictions. The proposed map provides a more balanced distinction between the two classes, particularly on Geo-Wiki 2015 and GLV 2015.

\subsection{Additional Class-Specific Evaluation}
\label{sec:class_specific_evaluation}

We further evaluate class-specific agreement using three public reference datasets. Global Pasture Watch reference samples \cite{parente2024annual} represent natural open landscapes, while 10,000 Crop Field Boundaries \cite{wang2022_10000fields} and AgriFieldNet \cite{agrifieldnet2022} provide agricultural-field samples. Because each dataset evaluates a single reference category, the reported value is the proportion of reference samples assigned to the corresponding harmonized target class and is therefore equivalent to target-class recall.

For the Global Pasture Watch evaluation, we define a broad \emph{open-land} target by merging product-specific classes corresponding to grassland or rangeland, scrubland, tree cover, and bare or sparsely vegetated land. This harmonization is applied consistently to the proposed map, ESA WorldCover (WC) \cite{zanaga2022esa}, Dynamic World (DW) \cite{brown2022dynamic}, and Esri Global Land Cover \cite{karra2021global}. The resulting metric should therefore be interpreted as agreement with a broad open-land category rather than with scrubland or grassland alone.

\begin{table}[t]
\centering
\small
\setlength{\tabcolsep}{3pt}
\begin{tabular}{lccccc}
\toprule
\textbf{Dataset} &
\textbf{Target} &
\textbf{Ours} &
\textbf{WC} &
\textbf{DW} &
\textbf{Esri} \\
\midrule
\apr{Global} Pasture Watch & Open land & \textbf{95.67} & 82.00 & 90.00 & 84.00 \\
10K Fields           & Farm      & \textbf{90.82} & 89.96 & 79.53 & 85.37 \\
AgriFieldNet         & Farm      & \textbf{95.29} & 84.72 & 72.70 & 83.50 \\
\bottomrule
\end{tabular}
\caption{\apr{Additional class-specific evaluation. Values represent target-class recall in percent.}}
\label{tab:class_specific_results}
\end{table}

As shown in Table~\ref{tab:class_specific_results}, the proposed map achieves the highest target-class recall on all three datasets. Taken together, the reference-based evaluations indicate that the proposed framework provides more consistent agreement with agricultural and open-land reference classes.

\section{Discussion\apr{, Limitations,} and Future Work}
\label{sec:discussion}

The results show that a small, representative subset of very-high-resolution imagery can provide effective supervision for national-scale land-use mapping. \apr{Our maps are trained only on automatically generated labels, yet they outperform global products trained on manually annotated data for this distinction, which suggests that regionally relevant labels from representative sites can reduce the need for extensive manual annotation.}

\apr{\textbf{Limitations.}
First, we did not test whether lower JS divergence translates into higher final map accuracy: doing so would require rerunning the full high-resolution acquisition, labeling, and training pipeline for every selection strategy and budget, at substantial imagery and compute cost. Second, the automatically generated labels are not equivalent to manually verified ground truth and may exclude irregular agricultural parcels or retain some erroneous segments. \apr{Third}, we have not evaluated the framework outside India. Within India it runs independently in 19 AEZs spanning arid, semi-arid, sub-humid, humid tropical, temperate, and alpine conditions, each with its own sampling, labels, and classifier, and the same settings ($k=32$, about 100 samples per grid) worked in all of them. This provides a diverse internal test bed but does not replace cross-country validation.}

\apr{\textbf{Future work.} Cross-country validation is a priority; transfer would likely need a regionally appropriate segmentation model and recalibrated filter thresholds.} Future work should directly examine the relationship between sampling representativeness, generated-label quality, and final map accuracy using manually interpreted reference data focused on scrubland--farmland transitions. Uncertainty-aware sampling, temporal-consistency constraints, and adaptive zone-specific sampling budgets could further improve the framework. The same approach may also support other contextually important distinctions, such as natural forests versus plantations, grasslands versus shrublands, orchards, and agroforestry systems. \apr{Further classes can be added as we did for plantations, with a suitable segmentation model, class-specific filters, and classifier retraining.}

\section*{\apr{Ethical Statement}}
\apr{Land-use maps inform restoration, agricultural, and land-allocation decisions, so their errors can have unequal consequences. Scrublands in India have historically been labeled ``wastelands,'' which made them targets for conversion; misclassifying scrub as farm, or farm as scrub, could reinforce such decisions or misdirect programs that rely on farm masks, such as drought relief. Our automatically generated labels are biased toward clear-cut cases: the precision-first filters favor regular, homogeneous fields and large contiguous scrub, so small, irregular, or mixed parcels are under-represented in training and may be mapped less accurately. Accuracy also varies across AEZs (extended version), and some reference datasets are small. The current maps do not provide per-pixel uncertainty. We therefore recommend using them as decision support alongside local knowledge and field verification, not as the sole basis for decisions on land rights, land allocation, or eligibility for benefits, and we plan to publish per-pixel uncertainty with future releases.}

\bibliography{references}

\begin{thebibliography}{39}
\providecommand{\natexlab}[1]{#1}

\bibitem[{Arasumani et~al.(2018)Arasumani, Khan, Das, Lockwood, Stewart, Kiran,
  Muthukumar, Bunyan, and Robin}]{arasumani2018not}
Arasumani, M.; Khan, D.; Das, A.; Lockwood, I.; Stewart, R.; Kiran, R.~A.;
  Muthukumar, M.; Bunyan, M.; and Robin, V. 2018.
\newblock Not seeing the grass for the trees: Timber plantations and
  agriculture shrink tropical montane grassland by two-thirds over four decades
  in the Palani Hills, a {Western Ghats} sky island.
\newblock \emph{PLoS ONE}, 13(1): e0190003.

\bibitem[{Bansal et~al.(2026)Bansal, Nandi, Ramachandran, Dsouza, Mittal,
  Bajaj, Kumar, Sachdeva, Vishnubhatla, Agarwal, and Seth}]{IndiaSatPaper}
Bansal, C.; Nandi, A.; Ramachandran, B.; Dsouza, C.; Mittal, D.; Bajaj, E.;
  Kumar, R.; Sachdeva, S.; Vishnubhatla, S.; Agarwal, V.; and Seth, A. 2026.
\newblock Beyond Flat Classifiers: Practical Methodologies for Regionally
  Accurate and Relevant Land Use and Land Cover Classification Using Landsat
  and Sentinel Data.
\newblock \emph{ACM Journal on Computing and Sustainable Societies}, 4(2).

\bibitem[{Breiman(2001)}]{breiman2001random}
Breiman, L. 2001.
\newblock Random Forests.
\newblock \emph{Machine Learning}, 45(1): 5--32.

\bibitem[{Brown et~al.(2021)Brown, Brumby, Guzder-Williams, Birch, Hyde,
  Mazzariello, Czerwinski, Pasquarella, Haertel, Ilyushchenko, Schwehr, Weisse,
  Stolle, Hanson, Guinan, Moore, and Tait}]{dynamicworld_testtiles_v2}
Brown, C.~F.; Brumby, S.~P.; Guzder-Williams, B.; Birch, T.; Hyde, S.~B.;
  Mazzariello, J.; Czerwinski, W.; Pasquarella, V.~J.; Haertel, R.;
  Ilyushchenko, S.; Schwehr, K.; Weisse, M.; Stolle, F.; Hanson, C.; Guinan,
  O.; Moore, R.; and Tait, A.~M. 2021.
\newblock Dynamic World Test Tiles (Version v2).
\newblock Zenodo.

\bibitem[{Brown et~al.(2022)Brown, Brumby, Guzder-Williams, Birch, Hyde,
  Mazzariello, Czerwinski, Pasquarella, Haertel, Ilyushchenko
  et~al.}]{brown2022dynamic}
Brown, C.~F.; Brumby, S.~P.; Guzder-Williams, B.; Birch, T.; Hyde, S.~B.;
  Mazzariello, J.; Czerwinski, W.; Pasquarella, V.~J.; Haertel, R.;
  Ilyushchenko, S.; et~al. 2022.
\newblock {Dynamic World}, near real-time global 10 m land use land cover
  mapping.
\newblock \emph{Scientific Data}, 9(1): 251.

\bibitem[{Brown et~al.(2025)Brown, Kazmierski, Pasquarella, Rucklidge,
  Samsikova, Zhang, Shelhamer, Lahera, Wiles, Ilyushchenko
  et~al.}]{brown2025alphaearth}
Brown, C.~F.; Kazmierski, M.~R.; Pasquarella, V.~J.; Rucklidge, W.~J.;
  Samsikova, M.; Zhang, C.; Shelhamer, E.; Lahera, E.; Wiles, O.; Ilyushchenko,
  S.; et~al. 2025.
\newblock {AlphaEarth Foundations}: An embedding field model for accurate and
  efficient global mapping from sparse label data.
\newblock arXiv:2507.22291.

\bibitem[{Gadgil and Guha(2013)}]{gadgil2013ecology}
Gadgil, M.; and Guha, R. 2013.
\newblock \emph{Ecology and Equity: The Use and Abuse of Nature in Contemporary
  {India}}.
\newblock Routledge.

\bibitem[{Gorelick et~al.(2017)Gorelick, Hancher, Dixon, Ilyushchenko, Thau,
  and Moore}]{gorelick2017google}
Gorelick, N.; Hancher, M.; Dixon, M.; Ilyushchenko, S.; Thau, D.; and Moore, R.
  2017.
\newblock Google Earth Engine: Planetary-Scale Geospatial Analysis for
  Everyone.
\newblock \emph{Remote Sensing of Environment}, 202: 18--27.

\bibitem[{Hermosilla et~al.(2022)Hermosilla, Wulder, White, and
  Coops}]{hermosilla2022land}
Hermosilla, T.; Wulder, M.~A.; White, J.~C.; and Coops, N.~C. 2022.
\newblock Land cover classification in an era of big and open data: Optimizing
  localized implementation and training data selection to improve mapping
  outcomes.
\newblock \emph{Remote Sensing of Environment}, 268.

\bibitem[{Jodha(2000)}]{jodha2000waste}
Jodha, N.~S. 2000.
\newblock Waste lands management in {India}: Myths, motives and mechanisms.
\newblock \emph{Economic and Political Weekly}, 466--473.

\bibitem[{Karra et~al.(2021)Karra, Kontgis, Statman-Weil, Mazzariello, Mathis,
  and Brumby}]{karra2021global}
Karra, K.; Kontgis, C.; Statman-Weil, Z.; Mazzariello, J.~C.; Mathis, M.; and
  Brumby, S.~P. 2021.
\newblock Global land use/land cover with {Sentinel 2} and deep learning.
\newblock In \emph{IEEE International Geoscience and Remote Sensing Symposium
  (IGARSS)}, 4704--4707. IEEE.

\bibitem[{Kerner et~al.(2024)Kerner, Nakalembe, Yang, Zvonkov, McWeeny, Tseng,
  and Becker-Reshef}]{kerner2024accurate}
Kerner, H.; Nakalembe, C.; Yang, A.; Zvonkov, I.; McWeeny, R.; Tseng, G.; and
  Becker-Reshef, I. 2024.
\newblock How accurate are existing land cover maps for agriculture in
  {Sub-Saharan Africa}?
\newblock \emph{Scientific Data}, 11: 486.

\bibitem[{Khanam and Hussain(2024)}]{khanam2024yolov11}
Khanam, R.; and Hussain, M. 2024.
\newblock {YOLOv11}: An overview of the key architectural enhancements.
\newblock arXiv:2410.17725.

\bibitem[{Kirillov et~al.(2023)Kirillov, Mintun, Ravi, Mao, Rolland, Gustafson,
  Xiao, Whitehead, Berg, Lo et~al.}]{kirillov2023segment}
Kirillov, A.; Mintun, E.; Ravi, N.; Mao, H.; Rolland, C.; Gustafson, L.; Xiao,
  T.; Whitehead, S.; Berg, A.~C.; Lo, W.-Y.; et~al. 2023.
\newblock Segment Anything.
\newblock In \emph{Proceedings of the IEEE/CVF International Conference on
  Computer Vision (ICCV)}, 4015--4026.

\bibitem[{Kullback and Leibler(1951)}]{kullback1951information}
Kullback, S.; and Leibler, R.~A. 1951.
\newblock On Information and Sufficiency.
\newblock \emph{The Annals of Mathematical Statistics}, 22(1): 79--86.

\bibitem[{Lahiri and Reddy(2025)}]{lahiri2025india}
Lahiri, S.; and Reddy, S. 2025.
\newblock India’s grasslands are not “wastelands”.
\newblock \emph{Science}, 387(6735): 726--727.

\bibitem[{Lahiri, Roy, and Fleischman(2023)}]{lahiri2023grassland}
Lahiri, S.; Roy, A.; and Fleischman, F. 2023.
\newblock Grassland conservation and restoration in {India}: A governance
  crisis.
\newblock \emph{Restoration Ecology}, 31(4): e13858.

\bibitem[{Lesiv et~al.(2025)Lesiv, Fritz, D{\"u}rauer, Georgieva, Buchhorn,
  Bertels, Tsendbazar, Van De~Kerchove, Zanaga, Schepaschenko, See, Herold,
  Smets, Cherlet, Brink, and McCallum}]{lesiv2025globalreference}
Lesiv, M.; Fritz, S.; D{\"u}rauer, M.; Georgieva, I.; Buchhorn, M.; Bertels,
  L.; Tsendbazar, N.; Van De~Kerchove, R.; Zanaga, D.; Schepaschenko, D.; See,
  L.; Herold, M.; Smets, B.; Cherlet, M.; Brink, A.; and McCallum, I. 2025.
\newblock A Global Reference Data Set for Land Cover Mapping at 10\,m
  Resolution.
\newblock \emph{Earth System Science Data}, 17(11): 6149--6155.

\bibitem[{Lin(1991)}]{lin1991divergence}
Lin, J. 1991.
\newblock Divergence Measures Based on the Shannon Entropy.
\newblock \emph{IEEE Transactions on Information Theory}, 37(1): 145--151.

\bibitem[{Liu et~al.(2019)Liu, Gao, Zhang, Chen, and Xie}]{liu2019glv2015}
Liu, L.; Gao, Y.; Zhang, X.; Chen, X.; and Xie, S. 2019.
\newblock A Dataset of Global Land Cover Validation Samples.
\newblock Zenodo.

\bibitem[{Liu, Zhao, and Zhang(2023)}]{liu2023srsval}
Liu, L.; Zhao, T.; and Zhang, X. 2023.
\newblock A Novel Stratified Random Sampling Global Validation Dataset in
  2020---SRS\_Val Dataset.
\newblock Zenodo.

\bibitem[{MacDougall et~al.(2026)MacDougall, Vanzant, Sulik, Bagchi, Naidu,
  Muraina, Seabloom, Borer, Wilfahrt, Slette et~al.}]{macdougall2026global}
MacDougall, A.; Vanzant, B.; Sulik, J.; Bagchi, S.; Naidu, D.; Muraina, T.;
  Seabloom, E.; Borer, E.; Wilfahrt, P.; Slette, I.; et~al. 2026.
\newblock The global extent of the grassland biome and implications for the
  terrestrial carbon sink.
\newblock \emph{Nature Ecology \& Evolution}, 10(2): 246--257.

\bibitem[{Madhusudan and Vanak(2023)}]{madhusudan2023mapping}
Madhusudan, M.; and Vanak, A.~T. 2023.
\newblock Mapping the distribution and extent of {India's} semi-arid open
  natural ecosystems.
\newblock \emph{Journal of Biogeography}, 50(8): 1377--1387.

\bibitem[{McGahey et~al.(2014)McGahey, Davies, Hagelberg, and
  Ouedraogo}]{mcgahey2014pastoralism}
McGahey, D.; Davies, J.; Hagelberg, N.; and Ouedraogo, R. 2014.
\newblock Pastoralism and the Green Economy -- a Natural Nexus?
\newblock Technical report, IUCN and UNEP, Nairobi.

\bibitem[{Moulds, Buytaert, and Mijic(2018)}]{moulds2018spatio}
Moulds, S.; Buytaert, W.; and Mijic, A. 2018.
\newblock A spatio-temporal land use and land cover reconstruction for {India}
  from 1960--2010.
\newblock \emph{Scientific Data}, 5: 180159.

\bibitem[{{National Remote Sensing Centre}(2016)}]{nrsc_lulc50k}
{National Remote Sensing Centre}. 2016.
\newblock Land Use Land Cover at 1:50,000 Scale ({LULC-50K}): 2005--06,
  2011--12 and 2015--16 Cycles.
\newblock NRSC, ISRO, Hyderabad.
  \url{https://www.nrsc.gov.in/readmore_LULC_50000}.
\newblock Accessed 13 December 2026.

\bibitem[{{National Remote Sensing Centre}(2024)}]{nrsc_awifs}
{National Remote Sensing Centre}. 2024.
\newblock Annual Land Use and Land Cover Atlas of {India}.
\newblock NRSC, ISRO, Hyderabad. \url{https://www.nrsc.gov.in/Atlas_LULC}.
\newblock Accessed 13 December 2026.

\bibitem[{Osco et~al.(2023)Osco, Wu, De~Lemos, Gon{\c{c}}alves, Ramos, Li, and
  Junior}]{osco2023segment}
Osco, L.~P.; Wu, Q.; De~Lemos, E.~L.; Gon{\c{c}}alves, W.~N.; Ramos, A. P.~M.;
  Li, J.; and Junior, J.~M. 2023.
\newblock The {Segment Anything Model (SAM)} for remote sensing applications:
  From zero to one shot.
\newblock \emph{International Journal of Applied Earth Observation and
  Geoinformation}, 124: 103540.

\bibitem[{Parente et~al.(2024)Parente, Sloat, Mesquita, Consoli, Stanimirova,
  Hengl, Bonannella, Teles, Wheeler, Hunter et~al.}]{parente2024annual}
Parente, L.; Sloat, L.; Mesquita, V.; Consoli, D.; Stanimirova, R.; Hengl, T.;
  Bonannella, C.; Teles, N.; Wheeler, I.; Hunter, M.; et~al. 2024.
\newblock Annual 30-m maps of global grassland class and extent (2000--2022)
  based on spatiotemporal machine learning.
\newblock \emph{Scientific Data}, 11(1): 1303.

\bibitem[{{Radiant Earth Foundation} and {IDinsight}(2022)}]{agrifieldnet2022}
{Radiant Earth Foundation}; and {IDinsight}. 2022.
\newblock AgriFieldNet Competition Dataset (Version 1.0).
\newblock Radiant MLHub.

\bibitem[{Roy et~al.(2015)Roy, Roy, Joshi, Kale, Srivastava, Srivastava,
  Dwevidi, Joshi, Behera, Meiyappan et~al.}]{roy2015development}
Roy, P.~S.; Roy, A.; Joshi, P.~K.; Kale, M.~P.; Srivastava, V.~K.; Srivastava,
  S.~K.; Dwevidi, R.~S.; Joshi, C.; Behera, M.~D.; Meiyappan, P.; et~al. 2015.
\newblock Development of Decadal (1985--1995--2005) Land Use and Land Cover
  Database for {India}.
\newblock \emph{Remote Sensing}, 7(3): 2401--2430.

\bibitem[{Shannon(1948)}]{shannon1948mathematical}
Shannon, C.~E. 1948.
\newblock A Mathematical Theory of Communication.
\newblock \emph{Bell System Technical Journal}, 27(3): 379--423.

\bibitem[{Waldner et~al.(2021)Waldner, Diakogiannis, Batchelor,
  Ciccotosto-Camp, Cooper-Williams, Herrmann, Mata, and
  Toovey}]{waldner2021detect}
Waldner, F.; Diakogiannis, F.~I.; Batchelor, K.; Ciccotosto-Camp, M.;
  Cooper-Williams, E.; Herrmann, C.; Mata, G.; and Toovey, A. 2021.
\newblock Detect, consolidate, delineate: Scalable mapping of field boundaries
  using satellite images.
\newblock \emph{Remote Sensing}, 13(11): 2197.

\bibitem[{Wang, Waldner, and Lobell(2022{\natexlab{a}})}]{wang2022_10000fields}
Wang, S.; Waldner, F.; and Lobell, D.~B. 2022{\natexlab{a}}.
\newblock 10,000 Crop Field Boundaries across India.
\newblock Zenodo.

\bibitem[{Wang, Waldner, and Lobell(2022{\natexlab{b}})}]{wang2022unlocking}
Wang, S.; Waldner, F.; and Lobell, D.~B. 2022{\natexlab{b}}.
\newblock Unlocking large-scale crop field delineation in smallholder farming
  systems with transfer learning and weak supervision.
\newblock \emph{Remote Sensing}, 14(22): 5738.

\bibitem[{Xu et~al.(2024)Xu, Tsendbazar, Herold, De~Bruin, Koopmans, Birch,
  Carter, Fritz, Lesiv, Mazur et~al.}]{xu2024comparative}
Xu, P.; Tsendbazar, N.-E.; Herold, M.; De~Bruin, S.; Koopmans, M.; Birch, T.;
  Carter, S.; Fritz, S.; Lesiv, M.; Mazur, E.; et~al. 2024.
\newblock Comparative validation of recent 10 m-resolution global land cover
  maps.
\newblock \emph{Remote Sensing of Environment}, 311: 114316.

\bibitem[{Yun et~al.(2019)Yun, Han, Oh, Chun, Choe, and Yoo}]{yun2019cutmix}
Yun, S.; Han, D.; Oh, S.~J.; Chun, S.; Choe, J.; and Yoo, Y. 2019.
\newblock {CutMix}: Regularization strategy to train strong classifiers with
  localizable features.
\newblock In \emph{Proceedings of the IEEE/CVF International Conference on
  Computer Vision (ICCV)}, 6023--6032.

\bibitem[{Zanaga et~al.(2022)Zanaga, Van De~Kerchove, Daems, De~Keersmaecker,
  Brockmann, Kirches, Wevers, Cartus, Santoro, Fritz et~al.}]{zanaga2022esa}
Zanaga, D.; Van De~Kerchove, R.; Daems, D.; De~Keersmaecker, W.; Brockmann, C.;
  Kirches, G.; Wevers, J.; Cartus, O.; Santoro, M.; Fritz, S.; et~al. 2022.
\newblock {ESA WorldCover} 10 m 2021 v200.
\newblock Zenodo.

\bibitem[{Zheng et~al.(2019)Zheng, Li, Xia, Dong, Fu, and
  Yuan}]{zheng2019large}
Zheng, J.; Li, W.; Xia, M.; Dong, R.; Fu, H.; and Yuan, S. 2019.
\newblock Large-scale oil palm tree detection from high-resolution remote
  sensing images using {Faster R-CNN}.
\newblock In \emph{IEEE International Geoscience and Remote Sensing Symposium
  (IGARSS)}, 1422--1425. IEEE.

\end{thebibliography}

\clearpage
\appendix
\section*{Supplementary Material}
\setcounter{table}{0}\renewcommand{\thetable}{S\arabic{table}}
\setcounter{figure}{0}\renewcommand{\thefigure}{S\arabic{figure}}
\setcounter{equation}{0}\renewcommand{\theequation}{S\arabic{equation}}
\setcounter{algocf}{0}\renewcommand{\thealgocf}{S\arabic{algocf}}

\section{Supplementary Overview}
\label{sec:supp_overview}

This supplementary material provides additional methodological details,
expanded experimental analyses, class-harmonization information, qualitative
results, and reproducibility information that could not be included in the
main paper. It complements the description of the proposed multi-resolution
framework by providing further details on representative-grid selection,
very-high-resolution candidate-segment generation, precision-oriented label
filtering, generation of training samples at 10\,m resolution,
agro-ecological-zone-specific classification, and integration into the final
annual land-use--land-cover maps.

\chg{The resulting annual pan-India LULC maps from 2017 to 2025 are publicly available at \url{https://doi.org/10.5281/zenodo.25161825}.}

\section{Study Area and Agro-Ecological-Zone Organization}
\label{sec:study_area}

The study covers the complete geographic extent of India. To account for
substantial regional differences in climate, vegetation, agricultural
practices, terrain, and land-use patterns, the proposed framework organizes
the study area into 19 agro-ecological zones (AEZs). These AEZs constitute
the primary spatial units for representative-region selection, embedding
clustering, training-sample organization, classifier training, and
wall-to-wall prediction.

Processing the AEZs independently serves two purposes. First, it allows the
representative-sampling procedure to preserve landscape patterns that may be
locally important but uncommon at the national scale. Second, it enables the
downstream classifiers to learn relationships between satellite
representations and land-use classes that are specific to the ecological and
agricultural conditions of each zone.

\subsection{Candidate-Grid Construction}
\label{sec:grid_construction}

Each AEZ is partitioned into a set of non-overlapping candidate grids. A
candidate grid covers approximately \(9 \times 9\,\mathrm{km}\) and consists
of \(32 \times 32\) map tiles at zoom level~17. These grids define the
candidate spatial units considered by the representative-selection algorithm.

The grid dimensions were selected to provide sufficient spatial context to
capture heterogeneous combinations of agricultural fields, scrublands,
plantations, tree cover, and surrounding land-cover patterns, while remaining
computationally manageable for subsequent very-high-resolution imagery
processing.

After representative grids are selected, each \(32 \times 32\)-tile grid is
divided into four \(16 \times 16\)-tile processing blocks.
Very-high-resolution imagery is acquired and processed independently for each
block. This subdivision reduces the memory and storage requirements associated
with imagery acquisition, mosaicking, computer-vision inference, and
geospatial post-processing, while preserving the geographic extent of the
originally selected grid.

Table~\ref{tab:aez_grid_counts} summarizes the number of candidate grids
considered within each AEZ, the number retained at the 3\% operating budget,
and the resulting number of very-high-resolution processing blocks. Across
the 19 AEZs, the selection procedure retains 1,109 grids from a total of
36,624 candidate grids. Dividing every selected grid into four processing
blocks results in 4,436 blocks for imagery acquisition and computer-vision
inference.

\begin{table}[t]
\centering
\caption{Candidate grids, grids selected at the 3\% operating budget, and
resulting very-high-resolution processing blocks for each agro-ecological
zone. Each selected grid is divided into four processing blocks.}
\label{tab:aez_grid_counts}
\footnotesize
\setlength{\tabcolsep}{4pt}
\renewcommand{\arraystretch}{1.05}
\begin{tabular}{crrr}
\toprule
\textbf{AEZ} &
\makecell{\textbf{Candidate}\\\textbf{grids}} &
\makecell{\textbf{Selected}\\\textbf{grids}} &
\makecell{\textbf{Processing}\\\textbf{blocks}} \\
\midrule
1  & 1,774 & 54  & 216 \\
2  & 3,961 & 119 & 476 \\
3  & 475   & 15  & 60  \\
4  & 3,727 & 112 & 448 \\
5  & 1,948 & 59  & 236 \\
6  & 3,310 & 100 & 400 \\
7  & 1,710 & 52  & 208 \\
8  & 1,813 & 55  & 220 \\
9  & 1,374 & 42  & 168 \\
10 & 2,793 & 84  & 336 \\
11 & 1,531 & 46  & 184 \\
12 & 3,159 & 95  & 380 \\
13 & 1,182 & 36  & 144 \\
14 & 2,708 & 82  & 328 \\
15 & 1,039 & 32  & 128 \\
16 & 1,121 & 34  & 136 \\
17 & 1,205 & 37  & 148 \\
18 & 626   & 19  & 76  \\
19 & 1,168 & 36  & 144 \\
\midrule
\textbf{Total} &
\textbf{36,624} &
\textbf{1,109} &
\textbf{4,436} \\
\bottomrule
\end{tabular}
\end{table}

The spatial distribution of the AEZs and selected representative grids is
shown in the representative-grid-selection figure in the main paper. The figure illustrates the
national AEZ organization, the candidate-grid and cluster representation for
an example AEZ, and the distribution of representative locations selected
across India.

\section{Representative-Grid Selection}
\label{sec:representative_selection}

Processing very-high-resolution imagery uniformly across the complete study
area would require substantial imagery acquisition, storage, and computation.
The proposed framework therefore selects a small subset of candidate grids
within each agro-ecological zone (AEZ) whose landscape composition
approximates that of the complete zone.

The representative-selection procedure is performed independently for each of
the 19 AEZs. This prevents landscape patterns that are locally important but
nationally uncommon from being overlooked during selection.

\subsection{Satellite Representation of Candidate Grids}
\label{sec:grid_representation}

Each candidate grid is represented using 64-dimensional AlphaEarth satellite
embeddings, which summarize spectral, temporal, and structural characteristics
at a nominal spatial resolution of 10\,m. Before sampling the embeddings,
pixels corresponding to built-up areas, water, and barren land are excluded
using the IndiaSAT V3 LULC layer. This masking step focuses the
representative-selection procedure on landscapes relevant to the target
classes, including farms, scrublands, tree-covered areas, and plantations.

Approximately 100 valid embedding vectors are sampled from each candidate
grid. The use of a fixed approximate sample count limits the computational
cost of clustering while preventing geographically larger or more densely
valid grids from dominating the AEZ-level representation.

For a given AEZ, the sampled embedding vectors from all candidate grids are
pooled and clustered using \(k\)-means. The main pipeline uses

\begin{equation}
k = 32.
\end{equation}

Because clustering is performed independently within each AEZ, the resulting
clusters represent landscape patterns specific to the ecological and
agricultural conditions of that zone.

\subsection{Cluster-Frequency Distributions}
\label{sec:cluster_distributions}

Let the set of candidate grids within an AEZ be

\begin{equation}
G = \{g_1,g_2,\ldots,g_N\},
\end{equation}

where \(N\) is the number of grids eligible for representative selection.

After assigning the sampled embedding vectors to the AEZ-specific clusters,
each candidate grid \(g_i\) is represented by a normalized
cluster-frequency distribution,

\begin{equation}
P_i = (p_{i1},p_{i2},\ldots,p_{ik}),
\end{equation}

where \(p_{ij}\) is the proportion of sampled embedding vectors from grid
\(g_i\) assigned to cluster \(j\). Consequently,

\begin{equation}
\sum_{j=1}^{k}p_{ij}=1.
\end{equation}

The landscape distribution of the complete AEZ is defined as the unweighted
average of the normalized per-grid distributions:

\begin{equation}
P_{\mathrm{AEZ}}
=
\frac{1}{N}
\sum_{g_i\in G}P_i.
\end{equation}

Similarly, for a selected subset \(S\subseteq G\), the aggregate subset
distribution is

\begin{equation}
P_S
=
\frac{1}{|S|}
\sum_{g_i\in S}P_i.
\end{equation}

Using normalized per-grid distributions and an unweighted average ensures
that every candidate grid contributes equally to the AEZ-level objective,
irrespective of differences in the number of valid pixels available within
individual grids.

\subsection{Jensen--Shannon-Divergence Objective}
\label{sec:js_objective}

The objective is to select a subset \(S\) whose aggregate cluster-frequency
distribution closely approximates \(P_{\mathrm{AEZ}}\). Distributional
similarity is measured using Jensen--Shannon (JS) divergence.

For two discrete probability distributions \(P\) and \(Q\), the JS divergence
is defined as

\begin{equation}
D_{\mathrm{JS}}(P\parallel Q)
=
\frac{1}{2}D_{\mathrm{KL}}(P\parallel M)
+
\frac{1}{2}D_{\mathrm{KL}}(Q\parallel M),
\end{equation}

where

\begin{equation}
M=\frac{1}{2}(P+Q),
\end{equation}

and \(D_{\mathrm{KL}}\) denotes Kullback--Leibler divergence.

A lower value of \(D_{\mathrm{JS}}\) indicates that the selected subset more
closely preserves the cluster composition of the complete AEZ.

\subsection{Greedy Subset Construction}
\label{sec:greedy_selection}

Finding the globally optimal subset would require evaluating all combinations
of candidate grids and is computationally infeasible for the AEZ-level
candidate pools considered in this work. We therefore construct the subset
greedily.

Starting from an empty subset, the method evaluates every remaining candidate
grid at each iteration. The grid whose addition produces the lowest JS
divergence from the complete AEZ distribution is selected:

\begin{equation}
g^*
=
\underset{g_i\in G\setminus S}{\arg\min}
D_{\mathrm{JS}}
\left(
P_{\mathrm{AEZ}}
\parallel
P_{S\cup\{g_i\}}
\right).
\end{equation}

The selected grid is added to \(S\), and the procedure is repeated until the
required number of grids has been selected. Algorithm~\ref{alg:greedy_selection}
summarizes the complete procedure.

\begin{algorithm}[t]
\DontPrintSemicolon
\caption{Greedy Subset Selection for AEZ Representativeness}
\label{alg:greedy_selection}

\KwIn{Grids \(G=\{g_1,\dots,g_N\}\), AEZ-level distribution
\(P_{\mathrm{AEZ}}\), desired subset size \(p\)}

\KwOut{Representative subset \(S\)}

\(S \leftarrow \varnothing\)
\tcp*{Initialize empty subset}

\While{\(|S| < p\)}{
    \ForEach{\(g_i \in G \setminus S\)}{
        Compute JS divergence after adding \(g_i\):\\
        \hspace{16pt}
        \(d_i =
        D_{\mathrm{JS}}
        \left(
        P_{\mathrm{AEZ}}
        \,\big\|\,
        P_{S\cup\{g_i\}}
        \right)\)\;
    }

    Select the grid that minimizes divergence:\\
    \hspace{16pt}
    \(g^* =
    \arg\min_{g_i\in G\setminus S} d_i\)\;

    Update subset:\\
    \hspace{16pt}
    \(S \leftarrow S\cup\{g^*\}\)\;
}

\Return \(S\)\;
\end{algorithm}

\subsection{Sampling Budgets}
\label{sec:sampling_budgets}

The representative-selection procedure is evaluated using budgets
corresponding to 1\%, 2\%, 3\%, 4\%, and 5\% of the candidate grids within
each AEZ. For every budget, the required subset size is determined
independently for each AEZ, and the greedy procedure is continued until that
number of grids has been selected.

The 3\% budget is used for the downstream very-high-resolution processing
pipeline. At this operating point, 1,109 of the 36,624 candidate grids are
selected across the 19 AEZs. Each selected grid is subsequently divided into
four processing blocks, as described in
Section~\ref{sec:grid_construction}.

The proposed method is compared with random sampling without replacement
using the same AEZ-specific subset sizes. Additional results on the sampling
budgets, random-trial variability, and performance across individual AEZs are
reported in Section~\ref{sec:sampling_analysis}.

\section{Expanded Representative-Sampling Results}
\label{sec:sampling_analysis}

This section provides additional analysis of the representative-grid-selection
procedure described in Section~\ref{sec:representative_selection}. We examine
the effect of the sampling budget, variation across agro-ecological zones
(AEZs), the distribution of the random baseline, and sensitivity to the number
of embedding clusters.

All reported AEZ-level aggregate values are unweighted means across the 19
AEZs. For the random baseline, sampling without replacement was repeated 100
times independently for every AEZ and sampling budget. The Jensen--Shannon
(JS) divergence calculations use natural logarithms.

\subsection{Sampling-Budget Analysis}
\label{sec:budget_analysis}

The proposed greedy strategy was evaluated using sampling budgets ranging from
1\% to 5\% of the candidate grids within each AEZ. For every AEZ and budget,
the greedy method was compared with random sampling using the same number of
selected grids.

Table~\ref{tab:supp_sampling_summary} reports the mean JS divergence across
the 19 AEZs. For the random baseline, divergence is first averaged across the
100 trials within each AEZ and then averaged across AEZs. Lower divergence
indicates that the selected subset more closely reproduces the
cluster-frequency distribution of the complete AEZ.

\begin{table}[t]
\centering
\caption{Representative-grid-selection results across the 19
agro-ecological zones. Random values are based on 100 trials per AEZ and
sampling budget.}
\label{tab:supp_sampling_summary}
\small
\setlength{\tabcolsep}{4pt}
\renewcommand{\arraystretch}{1.08}
\begin{tabular}{ccccc}
\toprule
\textbf{Budget} &
\makecell{\textbf{Selected}\\\textbf{grids}} &
\makecell{\textbf{Greedy}\\\textbf{mean JS}} &
\makecell{\textbf{Random}\\\textbf{mean JS}} &
\makecell{\textbf{AEZs where}\\\textbf{greedy is better}} \\
\midrule
1\% & 377   & 0.003299 & 0.049311 & 19/19 \\
2\% & 743   & 0.000947 & 0.025371 & 19/19 \\
3\% & 1,109 & 0.000399 & 0.016674 & 19/19 \\
4\% & 1,474 & 0.000239 & 0.012423 & 19/19 \\
5\% & 1,841 & 0.000183 & 0.009867 & 19/19 \\
\bottomrule
\end{tabular}
\end{table}

As shown in Table~\ref{tab:supp_sampling_summary}, the proposed greedy method
achieves substantially lower mean JS divergence than random sampling at every
evaluated budget. It also outperforms the mean random result in every AEZ at
every budget.

At the 3\% operating budget, mean JS divergence decreases from 0.016674 under
random selection to 0.000399 under greedy selection, corresponding to a
97.61\% reduction relative to the random mean. Increasing the sampling budget
progressively reduces JS divergence, although the magnitude of the improvement
diminishes as additional grids are selected.

The mean greedy divergence decreases from 0.003299 at 1\% to 0.000947 at 2\%
and 0.000399 at 3\%. It then decreases more gradually to 0.000239 at 4\% and
0.000183 at 5\%. Relative to the total reduction observed between the 1\% and
5\% budgets, the 3\% budget captures 93.06\% of the improvement.

Increasing the budget from 3\% to 5\% requires 732 additional grids,
representing a 66.0\% increase in the number of selected grids, while reducing
the mean JS divergence by only an additional 0.000216. These diminishing
returns motivate the use of the 3\% budget for the subsequent
very-high-resolution processing pipeline.

\subsection{Variation Across Agro-Ecological Zones}
\label{sec:per_aez_sampling}

Aggregate mean values can conceal differences among agro-ecological zones.
Table~\ref{tab:per_aez_sampling} therefore reports the greedy result and the
mean and standard deviation of the 100 random trials separately for each AEZ
at the 3\% operating budget.

\begin{table*}[t]
\centering
\caption{Per-AEZ representative-selection results at the 3\% operating
budget. Random statistics are computed over 100 trials.}
\label{tab:per_aez_sampling}
\footnotesize
\setlength{\tabcolsep}{5pt}
\renewcommand{\arraystretch}{1.05}
\begin{tabular}{crrrrr}
\toprule
\textbf{AEZ} &
\makecell{\textbf{Candidate}\\\textbf{grids}} &
\makecell{\textbf{Selected}\\\textbf{grids}} &
\makecell{\textbf{Greedy}\\\textbf{JS}} &
\makecell{\textbf{Random JS}\\\textbf{mean}} &
\makecell{\textbf{Random JS}\\\textbf{standard deviation}} \\
\midrule
1  & 1,774 & 54  & 0.000141564 & 0.010308622 & 0.004939928 \\
2  & 3,961 & 119 & 0.000101201 & 0.012522367 & 0.003973769 \\
3  & 475   & 15  & 0.001357709 & 0.037432790 & 0.013602312 \\
4  & 3,727 & 112 & 0.000063260 & 0.008356908 & 0.003278209 \\
5  & 1,948 & 59  & 0.000288461 & 0.014845645 & 0.005003098 \\
6  & 3,310 & 100 & 0.000042107 & 0.006491905 & 0.002409681 \\
7  & 1,710 & 52  & 0.000195970 & 0.014019091 & 0.004978387 \\
8  & 1,813 & 55  & 0.000153382 & 0.012678913 & 0.005074392 \\
9  & 1,374 & 42  & 0.000409884 & 0.019310239 & 0.006317216 \\
10 & 2,793 & 84  & 0.000070269 & 0.007884360 & 0.002904696 \\
11 & 1,531 & 46  & 0.000159591 & 0.010777616 & 0.004519567 \\
12 & 3,159 & 95  & 0.000051241 & 0.007099510 & 0.002715443 \\
13 & 1,182 & 36  & 0.000346692 & 0.016718637 & 0.005539460 \\
14 & 2,708 & 82  & 0.000087042 & 0.009015092 & 0.003614949 \\
15 & 1,039 & 32  & 0.000478185 & 0.018612205 & 0.007286602 \\
16 & 1,121 & 34  & 0.000235270 & 0.016561176 & 0.007218003 \\
17 & 1,205 & 37  & 0.000232644 & 0.011574974 & 0.005435475 \\
18 & 626   & 19  & 0.002857907 & 0.059191744 & 0.018221253 \\
19 & 1,168 & 36  & 0.000307892 & 0.023404945 & 0.008905151 \\
\midrule
\multicolumn{3}{r}{\textbf{Unweighted mean}} &
\textbf{0.000398962} &
\textbf{0.016674039} &
-- \\
\bottomrule
\end{tabular}
\end{table*}

The greedy strategy produces lower JS divergence than the mean random result
in all 19 AEZs. More strongly, the greedy value is lower than the minimum
divergence observed among the 100 random trials in every AEZ. The improvement
is therefore not driven by a small subset of zones or by unusually poor
individual random trials.

The absolute divergence values vary across AEZs. For example, AEZ~6 obtains
the lowest greedy divergence, at 0.000042107, whereas AEZ~18 obtains the
highest, at 0.002857907. Nevertheless, the greedy result for AEZ~18 remains
substantially below the minimum random divergence observed for that zone.

\subsection{Distribution of the Random Baseline}
\label{sec:random_variability}

Table~\ref{tab:random_variability} reports the distribution of JS divergence
across the 100 random trials for each AEZ at the 3\% operating budget. In
addition to the mean and standard deviation, the table reports the median,
interquartile range, minimum, and maximum.

\begin{table*}[t]
\centering
\caption{Distribution of JS divergence across 100 random selections for each
AEZ at the 3\% sampling budget and \(k=32\).}
\label{tab:random_variability}
\scriptsize
\setlength{\tabcolsep}{3pt}
\renewcommand{\arraystretch}{1.04}
\begin{tabular}{crrrrrrrr}
\toprule
\textbf{AEZ} &
\textbf{Trials} &
\textbf{Mean} &
\textbf{Std. dev.} &
\textbf{Median} &
\textbf{Q1} &
\textbf{Q3} &
\textbf{Minimum} &
\textbf{Maximum} \\
\midrule
1  & 100 & 0.010309 & 0.004940 & 0.009390 & 0.007108 & 0.012659 & 0.003001 & 0.036428 \\
2  & 100 & 0.012522 & 0.003974 & 0.011810 & 0.009555 & 0.014247 & 0.006798 & 0.025781 \\
3  & 100 & 0.037433 & 0.013602 & 0.035708 & 0.027634 & 0.043820 & 0.011788 & 0.081487 \\
4  & 100 & 0.008357 & 0.003278 & 0.007727 & 0.006054 & 0.010121 & 0.003049 & 0.021715 \\
5  & 100 & 0.014846 & 0.005003 & 0.013417 & 0.011450 & 0.016989 & 0.006035 & 0.029292 \\
6  & 100 & 0.006492 & 0.002410 & 0.006087 & 0.004875 & 0.007775 & 0.002326 & 0.014213 \\
7  & 100 & 0.014019 & 0.004978 & 0.014397 & 0.010423 & 0.017176 & 0.005280 & 0.029507 \\
8  & 100 & 0.012679 & 0.005074 & 0.012043 & 0.009443 & 0.014248 & 0.004828 & 0.034673 \\
9  & 100 & 0.019310 & 0.006317 & 0.017672 & 0.015139 & 0.022007 & 0.007918 & 0.044406 \\
10 & 100 & 0.007884 & 0.002905 & 0.007810 & 0.005783 & 0.009787 & 0.001538 & 0.016251 \\
11 & 100 & 0.010778 & 0.004520 & 0.010171 & 0.007498 & 0.013652 & 0.002892 & 0.024636 \\
12 & 100 & 0.007100 & 0.002715 & 0.006704 & 0.004913 & 0.008420 & 0.002727 & 0.016327 \\
13 & 100 & 0.016719 & 0.005539 & 0.016140 & 0.012197 & 0.020511 & 0.006956 & 0.030539 \\
14 & 100 & 0.009015 & 0.003615 & 0.008824 & 0.006222 & 0.011190 & 0.003035 & 0.023344 \\
15 & 100 & 0.018612 & 0.007287 & 0.017358 & 0.012753 & 0.022813 & 0.008603 & 0.044182 \\
16 & 100 & 0.016561 & 0.007218 & 0.015342 & 0.010760 & 0.021077 & 0.005531 & 0.037723 \\
17 & 100 & 0.011575 & 0.005435 & 0.010110 & 0.007508 & 0.013782 & 0.004639 & 0.036846 \\
18 & 100 & 0.059192 & 0.018221 & 0.057858 & 0.045814 & 0.070244 & 0.023491 & 0.114209 \\
19 & 100 & 0.023405 & 0.008905 & 0.022321 & 0.016848 & 0.029620 & 0.005935 & 0.048606 \\
\bottomrule
\end{tabular}
\end{table*}

The distributions show substantial variability among random subsets,
particularly in AEZs~3 and~18. However, even the best random trial in every
AEZ produces a higher divergence than the corresponding greedy subset. The
result therefore demonstrates that the proposed procedure consistently
identifies subsets that are more representative than those obtained through
the evaluated random selections.

\subsection{Sensitivity to the Number of Clusters}
\label{sec:k_sensitivity}

The main representative-selection experiments use \(k=32\) clusters to
construct the AEZ-specific landscape representation. To examine the
sensitivity of the selected subsets to clustering granularity, we repeated the
greedy selection procedure using

\begin{equation}
k\in\{8,16,32,48,64\}.
\end{equation}

The same candidate grids and 3\% sampling budget were used in every
configuration. For each value of \(k\), KMeans clustering was repeated using
three random seeds, and the reported per-AEZ JS-divergence values were
averaged across those seeds.

Table~\ref{tab:k_sensitivity} summarizes the results across the 19 AEZs. In
addition to the mean and median greedy JS divergence, the ablation outputs
report the standard deviation across AEZs, the mean fraction of clusters
identified as very small by the clustering implementation, and the mean
stability of the selected subsets across the three KMeans seeds.

\begin{table*}[t]
\centering
\caption{Sensitivity of greedy representative-grid selection to the number
of AEZ-specific embedding clusters at the 3\% sampling budget. JS-divergence
statistics are computed across the 19 AEZs after averaging each AEZ result
over three KMeans seeds.}
\label{tab:k_sensitivity}
\footnotesize
\setlength{\tabcolsep}{5pt}
\renewcommand{\arraystretch}{1.08}
\begin{tabular}{crrrrrr}
\toprule
\textbf{\(k\)} &
\textbf{AEZs} &
\makecell{\textbf{Mean}\\\textbf{greedy JS}} &
\makecell{\textbf{Median}\\\textbf{greedy JS}} &
\makecell{\textbf{Std. dev.}\\\textbf{across AEZs}} &
\makecell{\textbf{Mean tiny-cluster}\\\textbf{fraction}} &
\makecell{\textbf{Mean selection}\\\textbf{stability}} \\
\midrule
8  & 19 & 0.000041250 & 0.000017933 & 0.000059607 & 0.000000000 & 0.404667708 \\
16 & 19 & 0.000160165 & 0.000073773 & 0.000268136 & 0.007675439 & 0.267697379 \\
32 & 19 & 0.000431228 & 0.000197032 & 0.000685067 & 0.046052632 & 0.194293434 \\
48 & 19 & 0.000943010 & 0.000404011 & 0.001611735 & 0.110380117 & 0.163082831 \\
64 & 19 & 0.001434095 & 0.000662575 & 0.002342576 & 0.206688596 & 0.150855331 \\
\bottomrule
\end{tabular}
\end{table*}

The mean and median JS divergence increase as the number of clusters
increases. The same pattern is observed in every AEZ, with \(k=8\) producing
the smallest absolute divergence among the evaluated configurations.
However, JS-divergence values computed using different values of \(k\) are not
directly comparable as model-selection scores. Increasing \(k\) changes both
the dimensionality and sparsity of the probability distributions being
compared, making it easier for small mismatches between the selected subset
and the complete AEZ distribution to contribute to the divergence.

The diagnostic statistics additionally show that increasing \(k\) produces
more small clusters and reduces the consistency of the selected subsets across
KMeans seeds. The mean tiny-cluster fraction increases from zero at \(k=8\)
to 0.2067 at \(k=64\), while mean selection stability decreases from 0.4047
to 0.1509. These results reflect the greater fragmentation and seed
sensitivity of increasingly fine-grained cluster representations.

We retain \(k=32\) as an intermediate representation. It provides greater
landscape granularity than \(k=8\) or \(k=16\), while avoiding the stronger
cluster fragmentation observed for \(k=48\) and \(k=64\). The purpose of this
choice is therefore not to minimize absolute JS divergence across different
distribution dimensionalities, but to balance representation detail with
cluster sparsity and selection stability.

Table~\ref{tab:k_sensitivity_per_aez} provides the corresponding results for
each AEZ.

\begin{table*}[t]
\centering
\caption{Per-AEZ sensitivity of greedy representative-grid selection to the
number of embedding clusters at the 3\% sampling budget. Each value is the
mean JS divergence across three KMeans seeds.}
\label{tab:k_sensitivity_per_aez}
\scriptsize
\setlength{\tabcolsep}{5pt}
\renewcommand{\arraystretch}{1.05}
\begin{tabular}{crrrrrr}
\toprule
\textbf{AEZ} &
\makecell{\textbf{Selected}\\\textbf{grids}} &
\textbf{\(k=8\)} &
\textbf{\(k=16\)} &
\textbf{\(k=32\)} &
\textbf{\(k=48\)} &
\textbf{\(k=64\)} \\
\midrule
1  & 54  & 0.000020839 & 0.000036834 & 0.000103737 & 0.000226854 & 0.000404758 \\
2  & 119 & 0.000010318 & 0.000033859 & 0.000108498 & 0.000142382 & 0.000224981 \\
3  & 15  & 0.000196762 & 0.000805198 & 0.001840897 & 0.004238279 & 0.006394296 \\
4  & 112 & 0.000007668 & 0.000014499 & 0.000059636 & 0.000109829 & 0.000189460 \\
5  & 59  & 0.000015772 & 0.000076581 & 0.000197032 & 0.000404011 & 0.000662575 \\
6  & 100 & 0.000005788 & 0.000012967 & 0.000042891 & 0.000097439 & 0.000211431 \\
7  & 52  & 0.000017538 & 0.000055103 & 0.000211482 & 0.000466489 & 0.000752584 \\
8  & 55  & 0.000017933 & 0.000073773 & 0.000172445 & 0.000313798 & 0.000514201 \\
9  & 42  & 0.000027376 & 0.000131201 & 0.000388738 & 0.000713848 & 0.001091774 \\
10 & 84  & 0.000004602 & 0.000018042 & 0.000069000 & 0.000116753 & 0.000239582 \\
11 & 46  & 0.000023459 & 0.000063919 & 0.000122131 & 0.000291812 & 0.000536279 \\
12 & 95  & 0.000003000 & 0.000019499 & 0.000053829 & 0.000093440 & 0.000157403 \\
13 & 36  & 0.000031098 & 0.000169287 & 0.000423197 & 0.000921956 & 0.001621109 \\
14 & 82  & 0.000012502 & 0.000027477 & 0.000078999 & 0.000140179 & 0.000244382 \\
15 & 32  & 0.000052278 & 0.000099290 & 0.000493316 & 0.000868305 & 0.001256678 \\
16 & 34  & 0.000061248 & 0.000099564 & 0.000350109 & 0.000787828 & 0.001124349 \\
17 & 37  & 0.000015607 & 0.000088283 & 0.000270559 & 0.000484752 & 0.000781244 \\
18 & 19  & 0.000210867 & 0.000993279 & 0.002723844 & 0.006386214 & 0.009224189 \\
19 & 36  & 0.000049088 & 0.000224483 & 0.000483000 & 0.001113022 & 0.001616521 \\
\bottomrule
\end{tabular}
\end{table*}

The per-AEZ results show a consistent increase in absolute divergence with
clustering granularity. AEZs with relatively few selected grids, particularly
AEZ~3 and AEZ~18, exhibit the largest divergence under the more fine-grained
configurations. This is expected because representing a heterogeneous
AEZ using a small selected subset becomes increasingly difficult as the number
of embedding clusters grows.

The \(k\)-sensitivity results demonstrate that the greedy selection procedure
continues to produce low-divergence subsets over a broad range of clustering
granularities. The main greedy-versus-random evaluation is conducted using the
fixed \(k=32\) configuration reported elsewhere in this supplementary.

\section{Very-High-Resolution Imagery and Preprocessing}
\label{sec:vhr_preprocessing}

For each selected grid, we use the latest available RGB imagery from Google's
open-source imagery dataset at an approximate spatial resolution of
\(1.19\,\mathrm{m}\).

\subsection{Processing-Block Construction}
\label{sec:processing_blocks}

Each selected \(32\times32\)-tile grid is divided into four non-overlapping
\(16\times16\)-tile processing blocks. Processing the imagery at the block
level reduces the memory requirements associated with computer-vision
inference, prediction mosaicking, and subsequent geospatial processing.

The geographic extent of every processing block is recorded so that the
model outputs can be transformed back to their original geographic
coordinates after inference.

\subsection{Patch Generation}
\label{sec:patch_generation}

The computer-vision models used for farm-boundary and plantation delineation
operate on \(256\times256\)-pixel RGB inputs. Each \(16\times16\)-tile
processing block is therefore divided into individual
\(256\times256\)-pixel patches.

A processing block contains

\begin{equation}
16\times16=256
\end{equation}

model input patches. Because each selected grid contains four processing
blocks, one selected grid contains

\begin{equation}
4\times256=1,024
\end{equation}

patches before any imagery-quality or availability checks.

Each patch is assigned a spatial identifier encoding its processing block and
its row and column position. This information is used to reconstruct the
patch-level predictions in their original spatial arrangement after
inference.

Table~\ref{tab:vhr_spatial_units} summarizes the spatial units used during
very-high-resolution image processing.

\begin{table}[t]
\centering
\caption{Spatial units used during very-high-resolution image processing.}
\label{tab:vhr_spatial_units}
\small
\setlength{\tabcolsep}{4pt}
\renewcommand{\arraystretch}{1.08}
\begin{tabular}{llp{2.9cm}}
\toprule
\textbf{Spatial unit} &
\textbf{Dimensions} &
\textbf{Purpose} \\
\midrule
Selected grid &
\(32\times32\) tiles &
Representative spatial unit \\

Processing block &
\(16\times16\) tiles &
Mosaicking and geospatial processing \\

Model input patch &
\(256\times256\) pixels &
Computer-vision inference \\
\bottomrule
\end{tabular}
\end{table}

\subsection{Prediction Mosaicking and Georeferencing}
\label{sec:prediction_mosaicking}

The computer-vision models generate predictions independently for each
\(256\times256\)-pixel patch. After inference, the patch-level outputs are
placed back into their original positions using the stored processing-block,
row, column, and geographic-coordinate information.

For farm and non-agricultural candidate generation, the predicted
field-extent and field-boundary probability maps are mosaicked across the
complete \(16\times16\)-tile processing block. Hierarchical watershed
segmentation is then applied to the mosaicked predictions. Performing
segmentation after mosaicking allows candidate segments to extend across
adjacent patch boundaries rather than being artificially truncated at the
edges of individual model inputs.

Plantation predictions are generated as instance-level masks. Their
coordinates are transformed from patch-level pixel coordinates to geographic
coordinates using the stored spatial information. The resulting georeferenced
plantation polygons are subsequently combined with the farm and
non-agricultural candidate segments during the filtering stage.

\section{Very-High-Resolution Model Details}
\label{sec:vhr_models}

Two complementary computer-vision workflows are used to generate candidate
land-use segments from the very-high-resolution imagery. Farm and
non-agricultural candidates are derived from a pretrained field-boundary
segmentation model, while agro-horticultural plantation candidates are
generated using a separately trained instance-segmentation model. The outputs
of both workflows are treated as candidate segments rather than final training
labels and are subjected to the filtering procedures described in
Section~\ref{sec:segment_filtering}.

\subsection{Farm and Non-Agricultural Candidate Generation}
\label{sec:farm_nonagri_generation}

Farm and non-agricultural candidates are generated using the pretrained
FracTAL-ResUNet field-boundary model of \citet{wang2022unlocking}. The model
was originally trained using more than 10,000 annotated agricultural-field
boundaries from India and operates on \(256\times256\)-pixel RGB image
patches.

For each input patch, the model predicts a field-extent probability map and a
field-boundary probability map. The patch-level predictions are subsequently
reassembled across the corresponding \(16\times16\)-tile processing block.
Mosaicking the probability maps before object extraction allows predicted
segments to extend across adjacent patch boundaries.

The mosaicked field-extent and boundary predictions are converted into
contiguous candidate segments using hierarchical watershed segmentation,
following the post-processing procedure associated with the original
field-boundary model. At this stage, all resulting segments are retained as
candidates and are not assumed to represent agricultural fields.

Although FracTAL-ResUNet was developed for agricultural-field delineation, its
outputs exhibit systematically different characteristics over cultivated and
non-agricultural landscapes. Agricultural regions generally produce multiple
compact, field-like segments with comparatively regular geometries and
homogeneous interiors. In contrast, scrub-dominated and other
non-agricultural landscapes often produce larger, irregular segments with
greater internal heterogeneity.

\begin{figure*}[t]
    \centering
    \includegraphics[width=\linewidth]{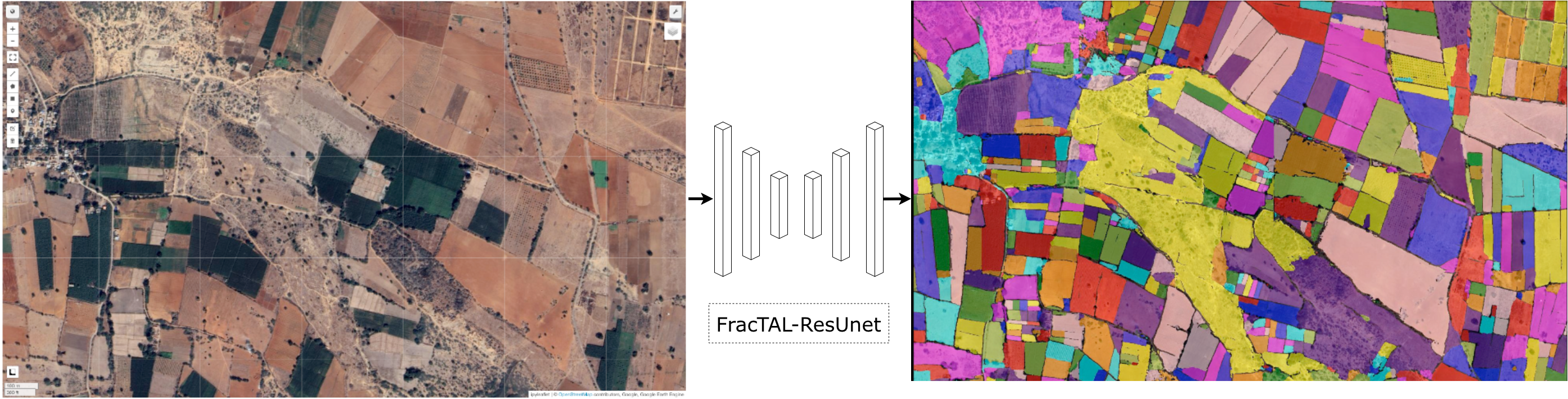}
    \caption{\textbf{Candidate-boundary generation from very-high-resolution
    imagery.} FracTAL-ResUNet is applied to \(1.19\,\mathrm{m}\) RGB imagery
    containing both agricultural fields and scrub-dominated land. The model
    output is converted into candidate segments, after which the geometric,
    textural, spatial, and contextual filtering criteria retain high-confidence
    farm and non-agricultural boundaries.}
    \label{fig:fractal_boundary_generation}
\end{figure*}

The proposed workflow uses these differences to identify candidate regions
for both classes. Smaller, geometrically regular, and internally homogeneous
segments are considered potential farm candidates, whereas sufficiently large
and irregular contiguous segments are considered potential
non-agricultural candidates. These assignments remain provisional until the
class-specific geometric, textural, spatial, and contextual criteria described
in Section~\ref{sec:segment_filtering} are applied.
Figure~\ref{fig:fractal_boundary_generation} shows an example of the
candidate-boundary generation and filtering workflow in a mixed farm--scrub
landscape.

\begin{figure*}[t]
    \centering
    \includegraphics[width=\linewidth]{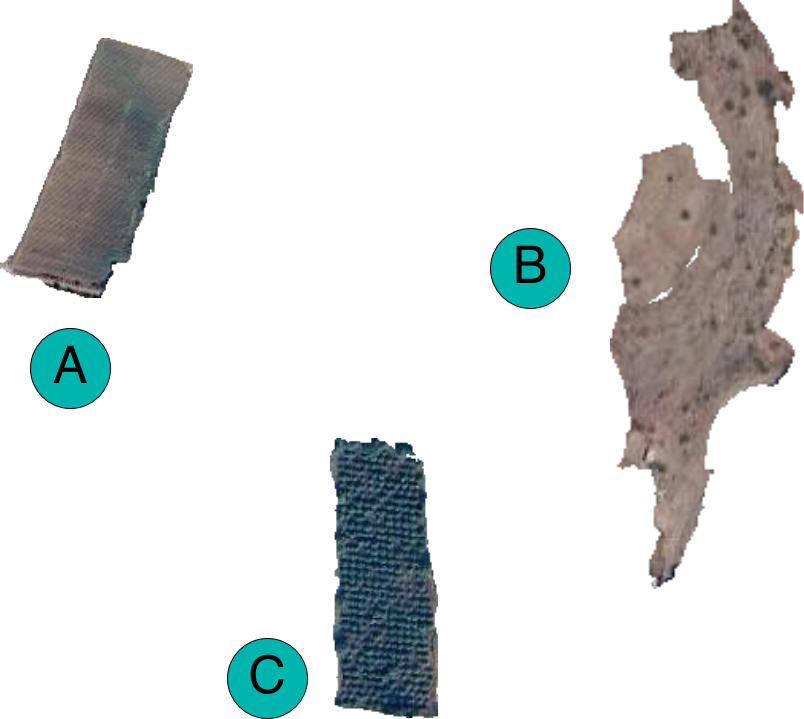}
    \caption{\textbf{Characteristics of farm, scrubland, and plantation
    segments.} (a) Farm parcels generally have homogeneous interiors, low
    entropy, regular geometry, and relatively small area. (b) Scrub-dominated
    regions have more heterogeneous texture and are commonly delineated as
    large, irregular segments with lower rectangularity. (c) Plantations may
    have regular outer boundaries, but the repeated canopy pattern within the
    segment produces greater textural variation. Such regions may not satisfy
    the farm-filtering criteria and are instead identified using the
    plantation instance-segmentation model.}
    \label{fig:class_segment_characteristics}
\end{figure*}

Figure~\ref{fig:class_segment_characteristics} illustrates the visual and
geometric characteristics used to distinguish the three candidate classes.

\subsection{Plantation Instance-Segmentation Model}
\label{sec:plantation_model}

Agro-horticultural plantations exhibit spatial organization that differs from
both ordinary agricultural parcels and natural tree-covered regions.
Plantation blocks commonly contain repeated canopy structures, regular
planting arrangements, and relatively well-defined management boundaries.
Because no suitable pretrained model was available for plantation
delineation in the study setting, a dedicated YOLOv11
instance-segmentation model was trained.

The plantation annotation dataset was constructed using very-high-resolution
RGB imagery from plantation-rich regions in Karnataka and Maharashtra.
Individual plantation blocks were manually annotated as polygon masks. The
initial dataset contained 657 training images and 72 held-out test images,
with a total of 1,215 annotated plantation polygons.

Initial inference showed that some natural tree clusters, orchards, and other
vegetation patterns could be confused with plantations because of their
similar spatial regularity. To reduce these errors, additional hard-negative
examples were collected from locations where false detections were observed.
These negative images contained visually challenging non-plantation
vegetation structures.

The training dataset was further expanded using a CutMix-based augmentation
procedure \cite{yun2019cutmix}. Annotated plantation instances were inserted
into selected negative-image contexts to generate additional training
examples while preserving the polygon annotations of the inserted plantation
regions. Following hard-negative enrichment and CutMix augmentation, the
training set increased to 857 images and the complete annotation set contained
1,415 plantation polygons. The held-out test set remained unchanged.

Table~\ref{tab:plantation_dataset} summarizes the plantation dataset before
and after the augmentation and hard-negative-enrichment stage.

\begin{table}[t]
\centering
\caption{Plantation instance-segmentation dataset before and after
hard-negative enrichment and CutMix augmentation.}
\label{tab:plantation_dataset}
\small
\setlength{\tabcolsep}{4pt}
\renewcommand{\arraystretch}{1.08}
\begin{tabular}{lrrrr}
\toprule
\textbf{Dataset stage} &
\textbf{Train} &
\textbf{Test} &
\textbf{Total} &
\textbf{Polygons} \\
\midrule
Initial dataset &
657 & 72 & 729 & 1,215 \\

After augmentation &
857 & 72 & 929 & 1,415 \\
\bottomrule
\end{tabular}
\end{table}

The trained model is applied to the same \(256\times256\)-pixel image patches
used in the farm-boundary workflow. For every detected instance, the model
produces a polygonal segmentation mask and an associated confidence score.
Predictions with confidence greater than 0.5 are retained as plantation
candidates before geometric filtering.

The predicted masks are transformed from patch-level pixel coordinates to
geographic coordinates using the stored spatial metadata. This produces
georeferenced plantation polygons that can be combined with the candidate
segments generated by the field-boundary workflow.

\subsection{Candidate-Segment Outputs}
\label{sec:candidate_outputs}

The two model workflows produce three types of candidate segments:

\begin{enumerate}
    \item compact field-like segments considered as potential farm regions;
    \item large contiguous segments considered as potential
    non-agricultural regions; and
    \item instance-level plantation masks produced by the YOLOv11 model.
\end{enumerate}

Farm and non-agricultural candidates originate from the same mosaicked
FracTAL-ResUNet outputs and watershed segmentation and are therefore mutually
exclusive at the candidate-generation stage. Plantation masks are generated
independently and may spatially overlap with either type of watershed-derived
segment.

None of these model outputs is directly treated as ground truth. The
subsequent filtering stage prioritizes the precision of the generated
supervision rather than exhaustive coverage. It removes geometrically,
texturally, spatially, or contextually implausible candidates and resolves
overlaps among the retained class-specific segments before samples are
generated for the \(10\,\mathrm{m}\) classifiers.

\section{High-Confidence Segment Filtering and Threshold Sensitivity}
\label{sec:segment_filtering}

The candidate segments generated by the very-high-resolution models contain
both reliable land-use objects and ambiguous or erroneous detections. Since
these segments are subsequently used to generate supervision for the
\(10\,\mathrm{m}\) classifiers, the filtering stage prioritizes label
precision over exhaustive spatial coverage.

Different filtering criteria are applied to farm, non-agricultural, and
plantation candidates. These criteria use geometric, textural, spatial, and
contextual properties that differ systematically across the target classes.

\subsection{Farm-Candidate Filtering}
\label{sec:farm_filtering}

Agricultural fields generally exhibit comparatively homogeneous interiors,
regular parcel geometries, and spatial grouping with neighbouring fields.
Farm candidates are therefore evaluated using entropy, rectangularity, area,
and local spatial consistency.

For each candidate segment, Shannon entropy is computed from the distribution
of image intensities:

\begin{equation}
H=-\sum_{i=1}^{L}p_i\log_2 p_i,
\end{equation}

where \(p_i\) is the normalized frequency of intensity level \(i\), and \(L\)
is the number of intensity levels. Lower entropy indicates greater internal
homogeneity and is therefore more characteristic of cultivated parcels.

Segment regularity is measured using rectangularity:

\begin{equation}
R=
\frac{A_{\mathrm{segment}}}
     {A_{\mathrm{MBR}}},
\end{equation}

where \(A_{\mathrm{segment}}\) is the area of the segment and
\(A_{\mathrm{MBR}}\) is the area of its minimum-area bounding rectangle.
Values approaching one correspond to increasingly rectangular geometries.

In the final production workflow, a farm candidate is retained when it
satisfies

\begin{equation}
H<1.0,
\end{equation}

\begin{equation}
R>0.67,
\end{equation}

and its area lies between \(500\) and \(2{,}000\,\mathrm{m}^2\).

An additional neighbourhood rule is applied to suppress isolated field-like
artifacts. Candidate segments whose boundaries lie within \(10\,\mathrm{m}\)
of one another are grouped, and only groups containing at least three
farm-like candidates are retained. This criterion favours locally coherent
collections of agricultural parcels over isolated regular segments occurring
within non-agricultural landscapes.

\subsection{Non-Agricultural-Candidate Filtering}
\label{sec:nonagri_filtering}

The field-boundary model generally produces larger and more irregular
contiguous segments over scrub-dominated and other non-agricultural
landscapes. Candidate non-agricultural segments are therefore retained when
their area lies between

\begin{equation}
60{,}000
\leq
A_{\mathrm{segment}}
\leq
5{,}000{,}000\,\mathrm{m}^2.
\end{equation}

The lower threshold removes ordinary field-scale segments, while the upper
threshold prevents extremely large polygons from creating practical
processing difficulties.

Large recently ploughed, harvested, or burnt agricultural regions may
occasionally produce similarly irregular segments. To reduce such errors, a
candidate is retained only when more than \(50\%\) of its pixels are assigned
to non-agricultural classes in the existing IndiaSAT layer. IndiaSAT is used
as a contextual filtering signal at this stage rather than as the final source
of the non-agricultural labels.

\subsection{Plantation-Candidate Filtering}
\label{sec:plantation_filtering}

Plantation candidates are first required to have a YOLOv11 confidence score
greater than \(0.5\). The retained masks are subsequently filtered by area:

\begin{equation}
1{,}000
\leq
A_{\mathrm{segment}}
\leq
20{,}000\,\mathrm{m}^2.
\end{equation}

The lower threshold removes small isolated tree patches, while the upper
threshold suppresses implausibly large forest-like detections.

Table~\ref{tab:final_filtering_rules} summarizes the class-specific criteria
used in the final production workflow.

\begin{table}[t]
\centering
\caption{Class-specific criteria used to retain high-confidence candidate
segments in the final production workflow.}
\label{tab:final_filtering_rules}
\small
\setlength{\tabcolsep}{3pt}
\renewcommand{\arraystretch}{1.08}
\begin{tabularx}{\columnwidth}{l c X}
\toprule
\textbf{Class} &
\textbf{Area range} &
\textbf{Additional criteria} \\
\midrule

Farm &
\(500\)--\(2{,}000\,\mathrm{m}^2\) &
Entropy \(<1.0\); rectangularity \(>0.67\); at least three neighbouring
candidates within \(10\,\mathrm{m}\). \\

Non-agricultural &
\(60{,}000\)--\(5{,}000{,}000\,\mathrm{m}^2\) &
More than \(50\%\) non-agricultural pixels in IndiaSAT. \\

Plantation &
\(1{,}000\)--\(20{,}000\,\mathrm{m}^2\) &
Model confidence \(>0.5\). \\

\bottomrule
\end{tabularx}
\end{table}

\subsection{Resolution of Overlapping Candidates}
\label{sec:overlap_resolution}

Farm and non-agricultural candidates originate from the same mosaicked
FracTAL-ResUNet outputs and watershed segmentation and are mutually exclusive
by construction. Plantation candidates are generated independently and may
therefore overlap with either type of watershed-derived segment.

Overlapping retained segments are resolved using the following precedence
order:

\begin{equation}
\text{Plantation}
>
\text{Farm}
>
\text{Non-agricultural}.
\end{equation}

When a plantation candidate overlaps a farm or non-agricultural segment, the
plantation label is retained within the overlapping region. This hierarchy
prevents the same spatial region from contributing conflicting class labels
to the downstream training dataset.

\subsection{Threshold Selection and Manual Visual Assessment}
\label{sec:threshold_selection}

The final filtering rules were determined through iterative visual assessment
of candidate segments across multiple geographically and ecologically diverse
regions. Candidate polygons were inspected together with the corresponding
very-high-resolution imagery and their surrounding landscape context.

This assessment considered not only whether a candidate overlapped a location
belonging to the expected class, but also whether the complete polygon
represented a coherent agricultural parcel, a contiguous scrub-dominated
region, or an erroneous segmentation extending into neighbouring land-use
classes.

Manual visual assessment was used as the primary threshold-selection mechanism
for two reasons. First, public reference points were sparse within many of the
representative grids for which very-high-resolution imagery and candidate
segments were available. Selecting thresholds using only locations containing
reference points would therefore overrepresent a small and geographically
uneven subset of the processed landscapes.

Second, point-based evaluation does not fully characterize the quality of a
generated polygon. A reference point may correctly fall within a candidate
segment even when a substantial portion of the polygon extends into a
different land-use class. Conversely, a visually valid polygon may contain no
reference point and would therefore make no contribution to a point-based
threshold metric.

Inspection of the complete polygon and its surrounding imagery was therefore
necessary to determine whether a candidate was sufficiently reliable for use
as training supervision. The quantitative sensitivity experiment described
below is used as supporting evidence for the behaviour of the filtering
attributes and their precision--coverage trade-off, rather than as the sole
procedure for selecting the final production thresholds.

\subsection{Local Threshold-Sensitivity Experiment}
\label{sec:boundary_threshold_sensitivity}

We conducted an additional local sensitivity experiment to examine how
entropy, rectangularity, segment size, and neighbourhood consistency affect
the precision and coverage of generated farm and scrub/non-agricultural
boundaries.

The experiment used an earlier top-\(k\) selected-grid dataset. Processed
grids were ranked according to the number of available Geo-Wiki reference
points, and crop-rich and scrub/tree-rich grids were retained for the local
analysis. The resulting evaluation extent contained 45 selected grid
polygons.

The reference data consisted of:

\begin{itemize}
    \item 1,661 crop or farm reference points;
    \item 1,082 scrub/tree reference points; and
    \item 45 selected grid polygons.
\end{itemize}

The experiment loaded 196 tile-level boundary files and retained only
candidate segments intersecting the selected grid polygons. After spatial
filtering and removal of plantation-labelled boundaries, 552,501 candidate
segments were available for the threshold sweep.

Each candidate segment contained the following stored model or
post-processing attributes:

\begin{itemize}
    \item \texttt{ent}: segment entropy;
    \item \texttt{rect}: segment rectangularity;
    \item \texttt{size}: segment pixel count recorded by the
    post-processing workflow; and
    \item \texttt{class}: candidate class, used to exclude plantation
    segments.
\end{itemize}

The \texttt{size} variable used in this local experiment is the stored
segment pixel-count attribute. It is therefore distinct from the geospatial
area thresholds, expressed in \(\mathrm{m}^2\), used in the final production
rules in Table~\ref{tab:final_filtering_rules}.

\subsubsection{Evaluated Threshold Combinations}

The farm sensitivity analysis evaluated all combinations of the following
parameter values:

\begin{align}
H_{\max} &\in \{0.75,1.00,1.25\},\\
R_{\min} &\in \{0.60,0.67,0.75\},\\
s_{\min} &\in \{300,500,700\},\\
s_{\max} &\in \{1{,}500,2{,}000,3{,}000\},\\
c_{\min} &\in \{1,3\},
\end{align}

where \(s\) denotes the stored segment pixel-count attribute and
\(c_{\min}\) is the minimum number of locally grouped candidate segments. A
fixed neighbourhood distance of \(10\,\mathrm{m}\) was used throughout.

The complete farm sweep contained 162 threshold combinations.

The scrub/tree sensitivity analysis evaluated

\begin{equation}
s_{\min}
\in
\{20{,}000,40{,}000,60{,}000,80{,}000,100{,}000\},
\end{equation}

with a fixed maximum stored size of \(5{,}000{,}000\). The complete
scrub/tree sweep therefore contained five threshold configurations. Combining
the farm and scrub/tree configurations produced 810 paired threshold
combinations.

The local sensitivity analysis focuses on the geometric, textural, and
neighbourhood attributes contained in the evaluated boundary outputs. It is
not intended to reproduce every component of the complete production
filtering workflow.

\subsubsection{Evaluation Metrics}

For farm candidates, point-based precision was calculated as

\begin{equation}
\mathrm{Precision}_{\mathrm{farm}}
=
\frac{N_{\mathrm{crop\ in\ farm}}}
{N_{\mathrm{crop\ in\ farm}}
+
N_{\mathrm{scrub/tree\ in\ farm}}},
\end{equation}

and recall was calculated as

\begin{equation}
\mathrm{Recall}_{\mathrm{farm}}
=
\frac{N_{\mathrm{crop\ in\ farm}}}
{1{,}661}.
\end{equation}

For scrub/tree candidates, precision was calculated as

\begin{equation}
\mathrm{Precision}_{\mathrm{scrub}}
=
\frac{N_{\mathrm{scrub/tree\ in\ scrub}}}
{N_{\mathrm{scrub/tree\ in\ scrub}}
+
N_{\mathrm{crop\ in\ scrub}}},
\end{equation}

and recall was calculated as

\begin{equation}
\mathrm{Recall}_{\mathrm{scrub}}
=
\frac{N_{\mathrm{scrub/tree\ in\ scrub}}}
{1{,}082}.
\end{equation}

For both classes, the F1 score was calculated as

\begin{equation}
F1=
2
\frac{\mathrm{Precision}\times\mathrm{Recall}}
{\mathrm{Precision}+\mathrm{Recall}}.
\end{equation}

Threshold combinations were ranked using precision as the primary objective,
followed by F1 score and recall. This ranking reflects the role of the
very-high-resolution outputs as a source of high-confidence training
supervision rather than as an exhaustive wall-to-wall prediction.

\subsubsection{Sensitivity Results}

Table~\ref{tab:threshold_sensitivity_best} reports the highest-ranked
precision-oriented configuration for each class.

\begin{table*}[t]
\centering
\caption{Highest-ranked precision-oriented configurations from the local
boundary-threshold sensitivity experiment. The size thresholds refer to the
segment pixel-count attribute stored in the local post-processing outputs.}
\label{tab:threshold_sensitivity_best}
\footnotesize
\setlength{\tabcolsep}{4pt}
\renewcommand{\arraystretch}{1.08}
\begin{tabular}{lcccccccc}
\toprule
\textbf{Class} &
\textbf{Entropy} &
\textbf{Rect.} &
\textbf{Size range} &
\makecell{\textbf{Minimum}\\\textbf{cluster}} &
\makecell{\textbf{Retained}\\\textbf{segments}} &
\textbf{TP} &
\textbf{FP} &
\makecell{\textbf{Precision /}\\\textbf{Recall / F1}} \\
\midrule

Farm &
\(<0.75\) &
\(>0.60\) &
700--3,000 &
3 &
199,810 &
169 &
0 &
1.000 / 0.102 / 0.185 \\

Scrub/tree &
-- &
-- &
100,000--5,000,000 &
-- &
3,467 &
229 &
3 &
0.987 / 0.212 / 0.349 \\

\bottomrule
\end{tabular}
\end{table*}

The selected farm configuration retained 199,810 candidate segments and
contained 169 crop reference points without containing any scrub/tree
reference points. It therefore achieved a point precision of 1.000, but a
recall of only 0.102. This result illustrates the strongly conservative nature
of precision-first farm filtering.

The selected scrub/tree configuration retained 3,467 large candidate
segments. These segments contained 229 scrub/tree reference points and three
crop reference points, resulting in a precision of 0.987, recall of 0.212,
and F1 score of 0.349.

For the combined highest-ranked configuration, macro precision was 0.994,
macro recall was 0.157, and macro F1 was 0.267. The high macro precision and
substantially lower macro recall demonstrate the intended
precision--coverage trade-off: stricter filtering produces cleaner candidate
labels but leaves a large proportion of the reference points uncovered.

\subsubsection{Complete Threshold Permutations}
\label{sec:complete_threshold_tables}

For completeness, Table~\ref{tab:complete_farm_thresholds} reports all 162
farm-filter configurations evaluated in the local sensitivity experiment.
The neighbourhood distance was fixed at \(10\,\mathrm{m}\) for every row.
Table~\ref{tab:complete_scrub_thresholds} reports all five scrub/tree
configurations.

The combined analysis evaluated the Cartesian product of the 162 farm
configurations and five scrub/tree configurations, resulting in 810 paired
settings. Because the combined table repeats the same class-specific results
across different pairings, the complete class-specific tables are reported
instead of reproducing all 810 combined rows.

\clearpage
\onecolumn
\begingroup
\scriptsize
\setlength{\tabcolsep}{2.4pt}
\renewcommand{\arraystretch}{1.03}

\begin{longtable}{rrrrrrrrrrr}
\caption{Complete farm-filter threshold permutations evaluated in the local
boundary-sensitivity experiment. The neighbourhood distance is fixed at
\(10\,\mathrm{m}\). Blank precision or F1 entries indicate configurations
that retained no crop reference points.}
\label{tab:complete_farm_thresholds}\\
\toprule
\textbf{Ent.} &
\textbf{Rect.} &
\textbf{\(s_{\min}\)} &
\textbf{\(s_{\max}\)} &
\textbf{Cluster} &
\textbf{Segments} &
\textbf{Crop TP} &
\textbf{Scrub FP} &
\textbf{Precision} &
\textbf{Recall} &
\textbf{F1} \\
\midrule
\endfirsthead

\multicolumn{11}{c}{\tablename\ \thetable\ continued} \\
\toprule
\textbf{Ent.} &
\textbf{Rect.} &
\textbf{\(s_{\min}\)} &
\textbf{\(s_{\max}\)} &
\textbf{Cluster} &
\textbf{Segments} &
\textbf{Crop TP} &
\textbf{Scrub FP} &
\textbf{Precision} &
\textbf{Recall} &
\textbf{F1} \\
\midrule
\endhead

\midrule
\multicolumn{11}{r}{Continued on next page} \\
\endfoot

\bottomrule
\endlastfoot

0.75 & 0.6 & 300 & 1,500 & 1 & 353,107 & 145 & 10 & 0.935 & 0.087 & 0.160 \\
0.75 & 0.6 & 300 & 1,500 & 3 & 243,902 & 58 & 3 & 0.951 & 0.035 & 0.067 \\
0.75 & 0.6 & 300 & 2,000 & 1 & 406,801 & 205 & 20 & 0.911 & 0.123 & 0.217 \\
0.75 & 0.6 & 300 & 2,000 & 3 & 303,549 & 110 & 5 & 0.957 & 0.066 & 0.124 \\
0.75 & 0.6 & 300 & 3,000 & 1 & 462,917 & 347 & 20 & 0.946 & 0.209 & 0.342 \\
0.75 & 0.6 & 300 & 3,000 & 3 & 370,204 & 217 & 5 & 0.977 & 0.131 & 0.230 \\
0.75 & 0.6 & 500 & 1,500 & 1 & 252,473 & 125 & 7 & 0.947 & 0.075 & 0.139 \\
0.75 & 0.6 & 500 & 1,500 & 3 & 151,608 & 42 & 0 & 1.000 & 0.025 & 0.049 \\
0.75 & 0.6 & 500 & 2,000 & 1 & 306,167 & 185 & 17 & 0.916 & 0.111 & 0.199 \\
0.75 & 0.6 & 500 & 2,000 & 3 & 209,302 & 89 & 2 & 0.978 & 0.054 & 0.102 \\
0.75 & 0.6 & 500 & 3,000 & 1 & 362,283 & 327 & 17 & 0.951 & 0.197 & 0.326 \\
0.75 & 0.6 & 500 & 3,000 & 3 & 274,989 & 196 & 2 & 0.990 & 0.118 & 0.211 \\
0.75 & 0.6 & 700 & 1,500 & 1 & 174,176 & 115 & 6 & 0.950 & 0.069 & 0.129 \\
0.75 & 0.6 & 700 & 1,500 & 3 & 82,919 & 15 & 0 & 1.000 & 0.009 & 0.018 \\
0.75 & 0.6 & 700 & 2,000 & 1 & 227,870 & 175 & 16 & 0.916 & 0.105 & 0.189 \\
0.75 & 0.6 & 700 & 2,000 & 3 & 135,919 & 62 & 0 & 1.000 & 0.037 & 0.072 \\
0.75 & 0.6 & 700 & 3,000 & 1 & 283,986 & 317 & 16 & 0.952 & 0.191 & 0.318 \\
0.75 & 0.6 & 700 & 3,000 & 3 & 199,810 & 169 & 0 & 1.000 & 0.102 & 0.185 \\
0.75 & 0.67 & 300 & 1,500 & 1 & 319,659 & 113 & 9 & 0.926 & 0.068 & 0.127 \\
0.75 & 0.67 & 300 & 1,500 & 3 & 214,869 & 45 & 3 & 0.938 & 0.027 & 0.053 \\
0.75 & 0.67 & 300 & 2,000 & 1 & 367,985 & 158 & 19 & 0.893 & 0.095 & 0.172 \\
0.75 & 0.67 & 300 & 2,000 & 3 & 267,450 & 97 & 5 & 0.951 & 0.058 & 0.110 \\
0.75 & 0.67 & 300 & 3,000 & 1 & 417,955 & 300 & 19 & 0.940 & 0.181 & 0.303 \\
0.75 & 0.67 & 300 & 3,000 & 3 & 325,800 & 187 & 5 & 0.974 & 0.113 & 0.202 \\
0.75 & 0.67 & 500 & 1,500 & 1 & 229,014 & 94 & 7 & 0.931 & 0.057 & 0.107 \\
0.75 & 0.67 & 500 & 1,500 & 3 & 132,956 & 25 & 0 & 1.000 & 0.015 & 0.030 \\
0.75 & 0.67 & 500 & 2,000 & 1 & 277,340 & 139 & 17 & 0.891 & 0.084 & 0.153 \\
0.75 & 0.67 & 500 & 2,000 & 3 & 183,691 & 72 & 2 & 0.973 & 0.043 & 0.083 \\
0.75 & 0.67 & 500 & 3,000 & 1 & 327,310 & 281 & 17 & 0.943 & 0.169 & 0.287 \\
0.75 & 0.67 & 500 & 3,000 & 3 & 241,151 & 162 & 2 & 0.988 & 0.098 & 0.178 \\
0.75 & 0.67 & 700 & 1,500 & 1 & 158,090 & 86 & 6 & 0.935 & 0.052 & 0.098 \\
0.75 & 0.67 & 700 & 1,500 & 3 & 72,653 & 0 & 0 & -- & 0.000 & -- \\
0.75 & 0.67 & 700 & 2,000 & 1 & 206,416 & 131 & 16 & 0.891 & 0.079 & 0.145 \\
0.75 & 0.67 & 700 & 2,000 & 3 & 118,984 & 47 & 0 & 1.000 & 0.028 & 0.055 \\
0.75 & 0.67 & 700 & 3,000 & 1 & 256,386 & 273 & 16 & 0.945 & 0.164 & 0.280 \\
0.75 & 0.67 & 700 & 3,000 & 3 & 174,671 & 137 & 0 & 1.000 & 0.082 & 0.152 \\
0.75 & 0.75 & 300 & 1,500 & 1 & 259,968 & 91 & 8 & 0.919 & 0.055 & 0.103 \\
0.75 & 0.75 & 300 & 1,500 & 3 & 165,694 & 28 & 1 & 0.966 & 0.017 & 0.033 \\
0.75 & 0.75 & 300 & 2,000 & 1 & 299,401 & 136 & 18 & 0.883 & 0.082 & 0.150 \\
0.75 & 0.75 & 300 & 2,000 & 3 & 206,624 & 75 & 3 & 0.962 & 0.045 & 0.086 \\
0.75 & 0.75 & 300 & 3,000 & 1 & 339,601 & 247 & 18 & 0.932 & 0.149 & 0.256 \\
0.75 & 0.75 & 300 & 3,000 & 3 & 251,858 & 134 & 3 & 0.978 & 0.081 & 0.149 \\
0.75 & 0.75 & 500 & 1,500 & 1 & 187,468 & 87 & 7 & 0.926 & 0.052 & 0.099 \\
0.75 & 0.75 & 500 & 1,500 & 3 & 102,424 & 16 & 0 & 1.000 & 0.010 & 0.019 \\
0.75 & 0.75 & 500 & 2,000 & 1 & 226,901 & 132 & 17 & 0.886 & 0.079 & 0.146 \\
0.75 & 0.75 & 500 & 2,000 & 3 & 141,714 & 63 & 2 & 0.969 & 0.038 & 0.073 \\
0.75 & 0.75 & 500 & 3,000 & 1 & 267,101 & 243 & 17 & 0.935 & 0.146 & 0.253 \\
0.75 & 0.75 & 500 & 3,000 & 3 & 186,095 & 102 & 2 & 0.981 & 0.061 & 0.116 \\
0.75 & 0.75 & 700 & 1,500 & 1 & 129,618 & 79 & 6 & 0.929 & 0.048 & 0.090 \\
0.75 & 0.75 & 700 & 1,500 & 3 & 55,714 & 0 & 0 & -- & 0.000 & -- \\
0.75 & 0.75 & 700 & 2,000 & 1 & 169,051 & 124 & 16 & 0.886 & 0.075 & 0.138 \\
0.75 & 0.75 & 700 & 2,000 & 3 & 91,337 & 47 & 0 & 1.000 & 0.028 & 0.055 \\
0.75 & 0.75 & 700 & 3,000 & 1 & 209,251 & 235 & 16 & 0.936 & 0.141 & 0.246 \\
0.75 & 0.75 & 700 & 3,000 & 3 & 134,037 & 86 & 0 & 1.000 & 0.052 & 0.098 \\
1 & 0.6 & 300 & 1,500 & 1 & 378,364 & 151 & 14 & 0.915 & 0.091 & 0.165 \\
1 & 0.6 & 300 & 1,500 & 3 & 264,990 & 59 & 12 & 0.831 & 0.036 & 0.068 \\
1 & 0.6 & 300 & 2,000 & 1 & 436,161 & 211 & 24 & 0.898 & 0.127 & 0.223 \\
1 & 0.6 & 300 & 2,000 & 3 & 330,142 & 111 & 14 & 0.888 & 0.067 & 0.124 \\
1 & 0.6 & 300 & 3,000 & 1 & 496,607 & 353 & 24 & 0.936 & 0.213 & 0.346 \\
1 & 0.6 & 300 & 3,000 & 3 & 402,559 & 218 & 14 & 0.940 & 0.131 & 0.230 \\
1 & 0.6 & 500 & 1,500 & 1 & 270,471 & 125 & 11 & 0.919 & 0.075 & 0.139 \\
1 & 0.6 & 500 & 1,500 & 3 & 165,218 & 42 & 10 & 0.808 & 0.025 & 0.049 \\
1 & 0.6 & 500 & 2,000 & 1 & 328,268 & 185 & 21 & 0.898 & 0.111 & 0.198 \\
1 & 0.6 & 500 & 2,000 & 3 & 228,206 & 89 & 12 & 0.881 & 0.054 & 0.101 \\
1 & 0.6 & 500 & 3,000 & 1 & 388,714 & 327 & 21 & 0.940 & 0.197 & 0.326 \\
1 & 0.6 & 500 & 3,000 & 3 & 299,687 & 196 & 12 & 0.942 & 0.118 & 0.210 \\
1 & 0.6 & 700 & 1,500 & 1 & 186,719 & 115 & 10 & 0.920 & 0.069 & 0.129 \\
1 & 0.6 & 700 & 1,500 & 3 & 90,812 & 15 & 3 & 0.833 & 0.009 & 0.018 \\
1 & 0.6 & 700 & 2,000 & 1 & 244,516 & 175 & 20 & 0.897 & 0.105 & 0.189 \\
1 & 0.6 & 700 & 2,000 & 3 & 148,811 & 62 & 3 & 0.954 & 0.037 & 0.072 \\
1 & 0.6 & 700 & 3,000 & 1 & 304,962 & 317 & 20 & 0.941 & 0.191 & 0.317 \\
1 & 0.6 & 700 & 3,000 & 3 & 218,444 & 169 & 3 & 0.983 & 0.102 & 0.184 \\
1 & 0.67 & 300 & 1,500 & 1 & 340,375 & 119 & 13 & 0.902 & 0.072 & 0.133 \\
1 & 0.67 & 300 & 1,500 & 3 & 231,608 & 45 & 12 & 0.789 & 0.027 & 0.052 \\
1 & 0.67 & 300 & 2,000 & 1 & 392,074 & 164 & 23 & 0.877 & 0.099 & 0.177 \\
1 & 0.67 & 300 & 2,000 & 3 & 288,598 & 97 & 14 & 0.874 & 0.058 & 0.109 \\
1 & 0.67 & 300 & 3,000 & 1 & 445,514 & 306 & 23 & 0.930 & 0.184 & 0.308 \\
1 & 0.67 & 300 & 3,000 & 3 & 351,540 & 187 & 14 & 0.930 & 0.113 & 0.201 \\
1 & 0.67 & 500 & 1,500 & 1 & 243,802 & 94 & 11 & 0.895 & 0.057 & 0.106 \\
1 & 0.67 & 500 & 1,500 & 3 & 143,851 & 25 & 10 & 0.714 & 0.015 & 0.029 \\
1 & 0.67 & 500 & 2,000 & 1 & 295,501 & 139 & 21 & 0.869 & 0.084 & 0.153 \\
1 & 0.67 & 500 & 2,000 & 3 & 198,855 & 72 & 12 & 0.857 & 0.043 & 0.083 \\
1 & 0.67 & 500 & 3,000 & 1 & 348,941 & 281 & 21 & 0.930 & 0.169 & 0.286 \\
1 & 0.67 & 500 & 3,000 & 3 & 260,932 & 162 & 12 & 0.931 & 0.098 & 0.177 \\
1 & 0.67 & 700 & 1,500 & 1 & 168,418 & 86 & 10 & 0.896 & 0.052 & 0.098 \\
1 & 0.67 & 700 & 1,500 & 3 & 79,002 & 0 & 3 & 0.000 & 0.000 & -- \\
1 & 0.67 & 700 & 2,000 & 1 & 220,117 & 131 & 20 & 0.868 & 0.079 & 0.145 \\
1 & 0.67 & 700 & 2,000 & 3 & 129,348 & 47 & 3 & 0.940 & 0.028 & 0.055 \\
1 & 0.67 & 700 & 3,000 & 1 & 273,557 & 273 & 20 & 0.932 & 0.164 & 0.279 \\
1 & 0.67 & 700 & 3,000 & 3 & 189,638 & 137 & 3 & 0.979 & 0.082 & 0.152 \\
1 & 0.75 & 300 & 1,500 & 1 & 273,851 & 91 & 12 & 0.883 & 0.055 & 0.103 \\
1 & 0.75 & 300 & 1,500 & 3 & 176,545 & 28 & 10 & 0.737 & 0.017 & 0.033 \\
1 & 0.75 & 300 & 2,000 & 1 & 315,585 & 136 & 22 & 0.861 & 0.082 & 0.150 \\
1 & 0.75 & 300 & 2,000 & 3 & 220,522 & 75 & 12 & 0.862 & 0.045 & 0.086 \\
1 & 0.75 & 300 & 3,000 & 1 & 358,168 & 247 & 22 & 0.918 & 0.149 & 0.256 \\
1 & 0.75 & 300 & 3,000 & 3 & 268,919 & 134 & 12 & 0.918 & 0.081 & 0.148 \\
1 & 0.75 & 500 & 1,500 & 1 & 197,533 & 87 & 11 & 0.888 & 0.052 & 0.099 \\
1 & 0.75 & 500 & 1,500 & 3 & 109,606 & 16 & 10 & 0.615 & 0.010 & 0.019 \\
1 & 0.75 & 500 & 2,000 & 1 & 239,267 & 132 & 21 & 0.863 & 0.079 & 0.146 \\
1 & 0.75 & 500 & 2,000 & 3 & 151,848 & 63 & 12 & 0.840 & 0.038 & 0.073 \\
1 & 0.75 & 500 & 3,000 & 1 & 281,850 & 243 & 21 & 0.920 & 0.146 & 0.252 \\
1 & 0.75 & 500 & 3,000 & 3 & 199,415 & 102 & 12 & 0.895 & 0.061 & 0.115 \\
1 & 0.75 & 700 & 1,500 & 1 & 136,726 & 79 & 10 & 0.888 & 0.048 & 0.090 \\
1 & 0.75 & 700 & 1,500 & 3 & 59,930 & 0 & 3 & 0.000 & 0.000 & -- \\
1 & 0.75 & 700 & 2,000 & 1 & 178,460 & 124 & 20 & 0.861 & 0.075 & 0.137 \\
1 & 0.75 & 700 & 2,000 & 3 & 98,312 & 47 & 3 & 0.940 & 0.028 & 0.055 \\
1 & 0.75 & 700 & 3,000 & 1 & 221,043 & 235 & 20 & 0.922 & 0.141 & 0.245 \\
1 & 0.75 & 700 & 3,000 & 3 & 144,207 & 86 & 3 & 0.966 & 0.052 & 0.098 \\
1.25 & 0.6 & 300 & 1,500 & 1 & 399,813 & 185 & 20 & 0.902 & 0.111 & 0.198 \\
1.25 & 0.6 & 300 & 1,500 & 3 & 283,171 & 70 & 12 & 0.854 & 0.042 & 0.080 \\
1.25 & 0.6 & 300 & 2,000 & 1 & 460,805 & 253 & 30 & 0.894 & 0.152 & 0.260 \\
1.25 & 0.6 & 300 & 2,000 & 3 & 352,670 & 130 & 14 & 0.903 & 0.078 & 0.144 \\
1.25 & 0.6 & 300 & 3,000 & 1 & 524,720 & 403 & 30 & 0.931 & 0.243 & 0.385 \\
1.25 & 0.6 & 300 & 3,000 & 3 & 429,742 & 251 & 14 & 0.947 & 0.151 & 0.261 \\
1.25 & 0.6 & 500 & 1,500 & 1 & 285,384 & 155 & 17 & 0.901 & 0.093 & 0.169 \\
1.25 & 0.6 & 500 & 1,500 & 3 & 176,655 & 48 & 10 & 0.828 & 0.029 & 0.056 \\
1.25 & 0.6 & 500 & 2,000 & 1 & 346,376 & 223 & 27 & 0.892 & 0.134 & 0.233 \\
1.25 & 0.6 & 500 & 2,000 & 3 & 243,895 & 103 & 12 & 0.896 & 0.062 & 0.116 \\
1.25 & 0.6 & 500 & 3,000 & 1 & 410,291 & 373 & 27 & 0.932 & 0.225 & 0.362 \\
1.25 & 0.6 & 500 & 3,000 & 3 & 320,067 & 224 & 12 & 0.949 & 0.135 & 0.236 \\
1.25 & 0.6 & 700 & 1,500 & 1 & 196,963 & 145 & 16 & 0.901 & 0.087 & 0.159 \\
1.25 & 0.6 & 700 & 1,500 & 3 & 97,492 & 21 & 3 & 0.875 & 0.013 & 0.025 \\
1.25 & 0.6 & 700 & 2,000 & 1 & 257,955 & 213 & 26 & 0.891 & 0.128 & 0.224 \\
1.25 & 0.6 & 700 & 2,000 & 3 & 159,501 & 76 & 3 & 0.962 & 0.046 & 0.087 \\
1.25 & 0.6 & 700 & 3,000 & 1 & 321,870 & 363 & 26 & 0.933 & 0.219 & 0.354 \\
1.25 & 0.6 & 700 & 3,000 & 3 & 233,864 & 197 & 3 & 0.985 & 0.119 & 0.212 \\
1.25 & 0.67 & 300 & 1,500 & 1 & 357,537 & 153 & 19 & 0.890 & 0.092 & 0.167 \\
1.25 & 0.67 & 300 & 1,500 & 3 & 245,522 & 52 & 12 & 0.812 & 0.031 & 0.060 \\
1.25 & 0.67 & 300 & 2,000 & 1 & 411,743 & 206 & 29 & 0.877 & 0.124 & 0.217 \\
1.25 & 0.67 & 300 & 2,000 & 3 & 306,009 & 112 & 14 & 0.889 & 0.067 & 0.125 \\
1.25 & 0.67 & 300 & 3,000 & 1 & 467,847 & 356 & 29 & 0.925 & 0.214 & 0.348 \\
1.25 & 0.67 & 300 & 3,000 & 3 & 372,487 & 220 & 14 & 0.940 & 0.132 & 0.232 \\
1.25 & 0.67 & 500 & 1,500 & 1 & 255,739 & 124 & 17 & 0.879 & 0.075 & 0.138 \\
1.25 & 0.67 & 500 & 1,500 & 3 & 152,668 & 31 & 10 & 0.756 & 0.019 & 0.036 \\
1.25 & 0.67 & 500 & 2,000 & 1 & 309,945 & 177 & 27 & 0.868 & 0.107 & 0.190 \\
1.25 & 0.67 & 500 & 2,000 & 3 & 211,015 & 86 & 12 & 0.878 & 0.052 & 0.098 \\
1.25 & 0.67 & 500 & 3,000 & 1 & 366,049 & 327 & 27 & 0.924 & 0.197 & 0.325 \\
1.25 & 0.67 & 500 & 3,000 & 3 & 276,711 & 194 & 12 & 0.942 & 0.117 & 0.208 \\
1.25 & 0.67 & 700 & 1,500 & 1 & 176,601 & 116 & 16 & 0.879 & 0.070 & 0.129 \\
1.25 & 0.67 & 700 & 1,500 & 3 & 84,202 & 6 & 3 & 0.667 & 0.004 & 0.007 \\
1.25 & 0.67 & 700 & 2,000 & 1 & 230,807 & 169 & 26 & 0.867 & 0.102 & 0.182 \\
1.25 & 0.67 & 700 & 2,000 & 3 & 137,683 & 61 & 3 & 0.953 & 0.037 & 0.071 \\
1.25 & 0.67 & 700 & 3,000 & 1 & 286,911 & 319 & 26 & 0.925 & 0.192 & 0.318 \\
1.25 & 0.67 & 700 & 3,000 & 3 & 201,596 & 169 & 3 & 0.983 & 0.102 & 0.184 \\
1.25 & 0.75 & 300 & 1,500 & 1 & 284,801 & 118 & 13 & 0.901 & 0.071 & 0.132 \\
1.25 & 0.75 & 300 & 1,500 & 3 & 184,952 & 31 & 10 & 0.756 & 0.019 & 0.036 \\
1.25 & 0.75 & 300 & 2,000 & 1 & 328,156 & 171 & 23 & 0.881 & 0.103 & 0.184 \\
1.25 & 0.75 & 300 & 2,000 & 3 & 231,176 & 86 & 12 & 0.878 & 0.052 & 0.098 \\
1.25 & 0.75 & 300 & 3,000 & 1 & 372,473 & 290 & 23 & 0.927 & 0.175 & 0.294 \\
1.25 & 0.75 & 300 & 3,000 & 3 & 281,865 & 163 & 12 & 0.931 & 0.098 & 0.178 \\
1.25 & 0.75 & 500 & 1,500 & 1 & 205,204 & 114 & 12 & 0.905 & 0.069 & 0.128 \\
1.25 & 0.75 & 500 & 1,500 & 3 & 115,004 & 19 & 10 & 0.655 & 0.011 & 0.022 \\
1.25 & 0.75 & 500 & 2,000 & 1 & 248,559 & 167 & 22 & 0.884 & 0.101 & 0.181 \\
1.25 & 0.75 & 500 & 2,000 & 3 & 159,436 & 74 & 12 & 0.860 & 0.045 & 0.085 \\
1.25 & 0.75 & 500 & 3,000 & 1 & 292,876 & 286 & 22 & 0.929 & 0.172 & 0.291 \\
1.25 & 0.75 & 500 & 3,000 & 3 & 209,326 & 131 & 12 & 0.916 & 0.079 & 0.145 \\
1.25 & 0.75 & 700 & 1,500 & 1 & 142,031 & 106 & 11 & 0.906 & 0.064 & 0.119 \\
1.25 & 0.75 & 700 & 1,500 & 3 & 63,113 & 3 & 3 & 0.500 & 0.002 & 0.004 \\
1.25 & 0.75 & 700 & 2,000 & 1 & 185,386 & 159 & 21 & 0.883 & 0.096 & 0.173 \\
1.25 & 0.75 & 700 & 2,000 & 3 & 103,582 & 58 & 3 & 0.951 & 0.035 & 0.067 \\
1.25 & 0.75 & 700 & 3,000 & 1 & 229,703 & 278 & 21 & 0.930 & 0.167 & 0.284 \\
1.25 & 0.75 & 700 & 3,000 & 3 & 151,828 & 115 & 3 & 0.975 & 0.069 & 0.129 \\

\end{longtable}
\endgroup
\clearpage
\twocolumn

\begin{table}[t]
\centering
\caption{Complete scrub/tree threshold permutations evaluated in the local
boundary-sensitivity experiment. The maximum stored size is fixed at
\(5{,}000{,}000\).}
\label{tab:complete_scrub_thresholds}
\small
\setlength{\tabcolsep}{3pt}
\renewcommand{\arraystretch}{1.06}
\begin{tabular}{rrrrrrr}
\toprule
\makecell{\textbf{Minimum}\\\textbf{size}} &
\makecell{\textbf{Retained}\\\textbf{segments}} &
\makecell{\textbf{Scrub}\\\textbf{TP}} &
\makecell{\textbf{Crop}\\\textbf{FP}} &
\makecell{\textbf{Preci-}\\\textbf{sion}} &
\textbf{Recall} &
\textbf{F1} \\
\midrule
20,000  & 27,781 & 663 & 282 & 0.702 & 0.613 & 0.654 \\
40,000  & 13,199 & 575 & 49  & 0.921 & 0.531 & 0.674 \\
60,000  & 7,532  & 399 & 12  & 0.971 & 0.369 & 0.534 \\
80,000  & 4,547  & 399 & 12  & 0.971 & 0.369 & 0.534 \\
100,000 & 3,467  & 229 & 3   & 0.987 & 0.212 & 0.349 \\
\bottomrule
\end{tabular}
\end{table}

\subsubsection{Interpretation and Scope}
\label{sec:threshold_sensitivity_interpretation}

The complete sensitivity sweep shows that increasingly restrictive thresholds
generally improve point-based precision while reducing the number of reference
points covered by the retained segments. For scrub/tree candidates, increasing
the minimum stored size from 20,000 to 100,000 raises precision from 0.702 to
0.987, while recall decreases from 0.613 to 0.212.

For farm candidates, stricter entropy, size, and neighbourhood conditions
similarly reduce the occurrence of scrub/tree reference points within retained
farm polygons. However, the more restrictive configurations also reduce the
number of crop reference points covered by the candidate segments.

These results are consistent with the intended role of the filtering stage.
The objective is not to delineate every valid farm or non-agricultural region
at very-high resolution. Instead, it is to retain a geographically distributed
set of sufficiently reliable polygons from which training samples can be
generated for the downstream \(10\,\mathrm{m}\) classifiers.

The local experiment should be interpreted as a diagnostic analysis of the
filtering attributes and their associated precision--coverage trade-off. It
does not replace the multi-region visual assessment used to establish the
final production rules.

The quantitative results show that entropy, rectangularity, segment size, and
neighbourhood consistency can produce highly precise candidate subsets.
However, the reference points are geographically sparse relative to the full
set of processed very-high-resolution regions, and point containment alone
cannot determine whether an entire candidate polygon is suitable for use as a
training label.

The final production thresholds therefore reflect both the quantitative
behaviour observed in this sensitivity analysis and manual assessment of
complete candidate polygons across multiple regions. The sensitivity results
support the overall precision-oriented design of the filtering procedure, but
the highest-ranked local threshold combination is not adopted directly as the
production rule.

\subsection{Geographic Distribution of Generated Training Samples}
\label{sec:training_sample_distribution}

\begin{figure*}[t]
    \centering
    \includegraphics[width=\linewidth]{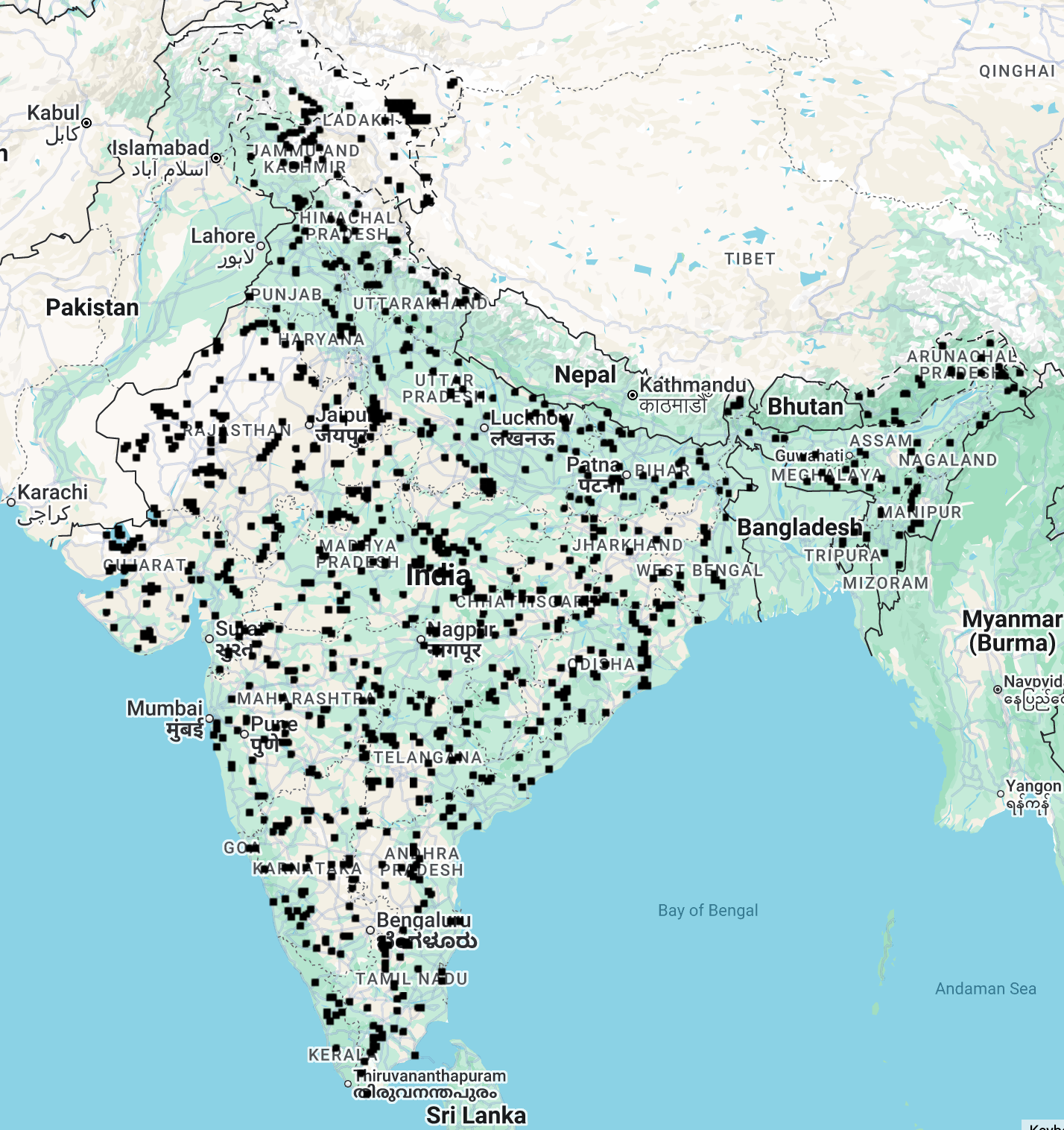}
    \caption{\textbf{Pan-India distribution of generated training samples.}
    Black points show the locations of the retained farm, scrubland, and
    plantation samples used to construct the training data for the
    AEZ-specific \(10\,\mathrm{m}\) classifiers.}
    \label{fig:pan_india_training_samples}
\end{figure*}

The retained high-confidence boundaries are converted into training samples
for the AEZ-specific \(10\,\mathrm{m}\) classifiers. Figure~
\ref{fig:pan_india_training_samples} shows the national distribution of the
resulting farm, scrubland, and plantation sample locations. The samples are
distributed across the study area because candidate generation and filtering
are applied within representative grids selected independently for each AEZ.

\chg{\subsection{Why AEZ-Specific Classifiers}}
\label{sec:why_aez_models}

\chg{The 1,109 selected grids yield 4,436 processing blocks and 1,461,450 labeled
64-dimensional training vectors. In Google Earth Engine, a training table of
about 400,000 such vectors already reaches the platform's training-data limit
of roughly 100\,MB before overhead, and training a single national Random
Forest ran out of memory. A national model would therefore require aggressive
subsampling of the generated labels. We instead train one classifier per AEZ,
which retains most of the locally generated samples and lets each model learn
region-specific decision boundaries; prior work likewise finds that localized
land-cover models outperform global ones \citep{hermosilla2022land,
kerner2024accurate}.}

\section{Per-AEZ Evaluation of Strict Farm--Scrub Separation}
\label{sec:per_aez_evaluation}

The evaluation in the main paper combines scrubland and tree-covered pixels
into a harmonized scrub--tree category. We additionally conduct a stricter
sensitivity analysis in which crop and scrub are evaluated as separate target
classes without merging tree cover into the scrub category. This analysis
examines how performance varies among agro-ecological zones (AEZs) and how
sensitive the comparison is to a narrower scrub definition.

The strict evaluation uses four public reference datasets:

\begin{enumerate}
    \item Dynamic World Test Tiles 2019;
    \item SRS Validation 2020;
    \item Geo-Wiki 2015; and
    \item GLV 2015.
\end{enumerate}

Four products are evaluated: the proposed LULC map, ESA WorldCover
(\textbf{WC}), Google Dynamic World (\textbf{DW}), and GLC-FCS10
(\textbf{GLC10}). The comparison products are evaluated using the explicitly
defined strict class mapping; their inclusion should not be interpreted as
indicating that their source classes have identical land-use semantics.
GLC-FCS10 is included only in this supplementary sensitivity analysis. Only a
single static GLC-FCS10 layer was available in the present processing workflow,
rather than annual layers corresponding to the complete 2017--2025 map series;
its results are therefore not included in the primary comparison reported in
the main paper.

\subsection{Evaluation Scheme}
\label{sec:strict_scrub_scheme}

Reference observations belonging to crop or scrub are retained. Predictions
from each evaluated product are harmonized into three possible outcomes:

\begin{equation}
\{\text{crop},\text{scrub},\text{rest}\}.
\end{equation}

A crop reference is considered correct only when the evaluated product assigns
it to crop. A scrub reference is considered correct only when the product
assigns it to scrub. Predictions assigned to the rest category are retained
as errors rather than being removed from the denominator.

For an AEZ \(z\), overall accuracy is therefore calculated as

\begin{equation}
\mathrm{OA}_{z}
=
\frac{
N_{\mathrm{crop\rightarrow crop},z}
+
N_{\mathrm{scrub\rightarrow scrub},z}
}{
N_{\mathrm{reference\ crop},z}
+
N_{\mathrm{reference\ scrub},z}
}.
\end{equation}

The analysis is performed independently within every AEZ containing valid
reference observations. A missing value indicates that the corresponding
reference dataset contains no valid crop or scrub observations within that
AEZ.

The Dynamic World Test Tiles dataset is raster based, whereas the other
reference datasets are point based. Reference-support counts for the raster
evaluation are rounded to the nearest displayed pixel count for readability.

\subsection{National Strict-Scrub Results}
\label{sec:national_strict_scrub}

Table~\ref{tab:national_strict_scrub} reports the national results under the
strict crop-versus-scrub mapping. These values differ from the main-paper
scrub--tree evaluation because tree-covered reference and prediction classes
are not merged into scrub.

\begin{table*}[t]
\centering
\caption{National overall accuracy under the strict crop-versus-scrub
evaluation. Values are percentages. \(N\) denotes the total crop and scrub
reference support.}
\label{tab:national_strict_scrub}
\small
\setlength{\tabcolsep}{6pt}
\renewcommand{\arraystretch}{1.08}
\begin{tabular}{lrrrrr}
\toprule
\textbf{Reference dataset} &
\textbf{\(N\)} &
\textbf{Ours} &
\textbf{WC} &
\textbf{DW} &
\textbf{GLC10} \\
\midrule
Dynamic World Test Tiles 2019 &
2,017,888 & 71.70 & 65.62 & 49.56 & 69.86 \\

SRS Validation 2020 &
1,239 & 73.04 & 66.10 & 63.84 & 74.58 \\

Geo-Wiki 2015 &
140,855 & 64.47 & 63.76 & 32.83 & 63.50 \\

GLV 2015 &
224 & 69.20 & 59.82 & 62.05 & 65.18 \\
\bottomrule
\end{tabular}
\end{table*}

The strict evaluation produces lower scrub agreement for several products than
the broader scrub--tree evaluation. This is expected because sparse tree
cover and tree pixels embedded within scrub-dominated landscapes are no
longer considered equivalent to scrub. The results should therefore be
interpreted as an ontology-sensitivity analysis rather than as a replacement
for the primary harmonized evaluation.

\subsection{Dynamic World Test Tiles 2019}
\label{sec:per_aez_dw_test}

The Dynamic World Test Tiles reference data provide valid crop or scrub
coverage in 11 of the 19 AEZs. Table~\ref{tab:per_aez_dw_test} reports the
corresponding regional overall accuracies.

\begin{table*}[t]
\centering
\caption{Per-AEZ overall accuracy on Dynamic World Test Tiles 2019 under the
strict crop-versus-scrub mapping. Values are percentages.}
\label{tab:per_aez_dw_test}
\scriptsize
\setlength{\tabcolsep}{5pt}
\renewcommand{\arraystretch}{1.04}
\begin{tabular}{crrrrr}
\toprule
\textbf{AEZ} &
\textbf{\(N\)} &
\textbf{Ours} &
\textbf{WC} &
\textbf{DW} &
\textbf{GLC10} \\
\midrule
1  & --      & --    & --    & --    & --    \\
2  & 222,641 & 82.09 & 90.39 & 94.32 & 94.52 \\
3  & --      & --    & --    & --    & --    \\
4  & --      & --    & --    & --    & --    \\
5  & 33,524  & 3.39  & 7.98  & 29.39 & 0.41  \\
6  & 178,289 & 61.46 & 80.17 & 84.54 & 36.26 \\
7  & 9,610   & 33.54 & 1.21  & 35.58 & 22.74 \\
8  & 304,184 & 85.79 & 57.60 & 26.12 & 65.36 \\
9  & --      & --    & --    & --    & --    \\
10 & --      & --    & --    & --    & --    \\
11 & --      & --    & --    & --    & --    \\
12 & 192,689 & 79.07 & 35.31 & 20.83 & 57.32 \\
13 & 199,074 & 96.96 & 91.01 & 27.34 & 97.75 \\
14 & 349,301 & 87.27 & 61.52 & 56.28 & 71.65 \\
15 & 13,669  & 84.55 & 75.78 & 63.74 & 76.14 \\
16 & --      & --    & --    & --    & --    \\
17 & --      & --    & --    & --    & --    \\
18 & 344,015 & 66.04 & 56.70 & 26.71 & 64.10 \\
19 & 643     & 0.78  & 0.00  & 37.64 & 1.71  \\
\bottomrule
\end{tabular}
\end{table*}

The regional values vary substantially because the reference raster is highly
unevenly distributed among AEZs and often strongly dominated by one target
class. For example, AEZ~19 contains only scrub reference support, while
AEZ~6 and AEZ~13 contain crop references but no scrub references. Such
single-class regions measure recovery of the available class rather than a
balanced crop--scrub distinction.

\subsection{SRS Validation 2020}
\label{sec:per_aez_srs}

SRS Validation contains valid reference points in 18 AEZs. The regional sample
sizes remain uneven, ranging from 12 observations in AEZ~16 to 179 in AEZ~4.
The per-AEZ results are reported in Table~\ref{tab:per_aez_srs}.

\begin{table*}[t]
\centering
\caption{Per-AEZ overall accuracy on SRS Validation 2020 under the strict
crop-versus-scrub mapping. Values are percentages.}
\label{tab:per_aez_srs}
\scriptsize
\setlength{\tabcolsep}{5pt}
\renewcommand{\arraystretch}{1.04}
\begin{tabular}{crrrrr}
\toprule
\textbf{AEZ} &
\textbf{\(N\)} &
\textbf{Ours} &
\textbf{WC} &
\textbf{DW} &
\textbf{GLC10} \\
\midrule
1  & --  & --    & --    & --    & --    \\
2  & 101 & 60.40 & 78.22 & 68.32 & 81.19 \\
3  & 26  & 84.62 & 88.46 & 80.77 & 80.77 \\
4  & 179 & 78.21 & 77.09 & 83.24 & 91.06 \\
5  & 68  & 79.41 & 64.71 & 80.88 & 76.47 \\
6  & 96  & 77.08 & 75.00 & 69.79 & 65.62 \\
7  & 41  & 75.61 & 75.61 & 68.29 & 73.17 \\
8  & 146 & 74.66 & 59.59 & 52.05 & 60.27 \\
9  & 71  & 87.32 & 77.46 & 77.46 & 87.32 \\
10 & 71  & 84.51 & 70.42 & 77.46 & 83.10 \\
11 & 33  & 78.79 & 60.61 & 57.58 & 66.67 \\
12 & 71  & 63.38 & 53.52 & 33.80 & 59.15 \\
13 & 78  & 84.62 & 79.49 & 67.95 & 96.15 \\
14 & 25  & 60.00 & 40.00 & 52.00 & 36.00 \\
15 & 54  & 75.93 & 64.81 & 53.70 & 74.07 \\
16 & 12  & 50.00 & 41.67 & 33.33 & 50.00 \\
17 & 15  & 33.33 & 20.00 & 33.33 & 26.67 \\
18 & 129 & 61.24 & 49.61 & 48.06 & 74.42 \\
19 & 23  & 39.13 & 13.04 & 30.43 & 43.48 \\
\bottomrule
\end{tabular}
\end{table*}

The proposed map obtains comparatively strong agreement in several zones,
including AEZs~8, 10, 11, 12, 14, 15, and 19. However, the regional ordering
of products changes across AEZs, reflecting differences in reference
composition, landscape characteristics, and product-specific class
definitions. The small sample sizes in several AEZs prevent strong conclusions
from being drawn from individual regional percentages.

\subsection{Geo-Wiki 2015}
\label{sec:per_aez_geowiki}

Geo-Wiki provides valid crop and scrub reference support in all 19 AEZs and
therefore offers the most geographically complete regional comparison.
Table~\ref{tab:per_aez_geowiki} reports the results.

\begin{table*}[t]
\centering
\caption{Per-AEZ overall accuracy on Geo-Wiki 2015 under the strict
crop-versus-scrub mapping. Values are percentages.}
\label{tab:per_aez_geowiki}
\scriptsize
\setlength{\tabcolsep}{5pt}
\renewcommand{\arraystretch}{1.04}
\begin{tabular}{crrrrr}
\toprule
\textbf{AEZ} &
\textbf{\(N\)} &
\textbf{Ours} &
\textbf{WC} &
\textbf{DW} &
\textbf{GLC10} \\
\midrule
1  & 297    & 3.03  & 0.34  & 0.00  & 2.36  \\
2  & 13,106 & 46.95 & 75.83 & 59.85 & 75.77 \\
3  & 2,712  & 46.05 & 82.78 & 50.44 & 53.32 \\
4  & 11,871 & 73.20 & 73.33 & 52.59 & 78.27 \\
5  & 13,869 & 79.96 & 85.83 & 76.26 & 65.07 \\
6  & 18,445 & 76.71 & 72.78 & 26.39 & 74.76 \\
7  & 6,935  & 58.15 & 71.23 & 18.62 & 62.13 \\
8  & 9,400  & 57.46 & 48.71 & 23.49 & 43.96 \\
9  & 4,437  & 77.12 & 76.22 & 37.82 & 81.07 \\
10 & 10,061 & 72.89 & 74.40 & 47.76 & 77.43 \\
11 & 4,986  & 73.27 & 65.24 & 27.78 & 67.31 \\
12 & 7,509  & 64.58 & 48.73 & 7.02  & 50.86 \\
13 & 6,187  & 84.03 & 80.54 & 9.16  & 91.61 \\
14 & 3,929  & 39.81 & 24.26 & 17.82 & 24.23 \\
15 & 11,245 & 57.16 & 45.51 & 8.59  & 48.12 \\
16 & 1,082  & 77.82 & 50.74 & 13.22 & 55.36 \\
17 & 2,006  & 39.18 & 24.83 & 3.44  & 32.20 \\
18 & 4,729  & 68.58 & 67.27 & 10.13 & 67.67 \\
19 & 8,049  & 33.72 & 12.62 & 6.56  & 30.71 \\
\bottomrule
\end{tabular}
\end{table*}

The proposed map performs particularly well relative to the other products in
AEZs~6, 8, 11, 12, 14, 15, 16, and 17, although it is not the highest-scoring
product in every zone. The substantial regional variation reinforces the
difficulty of applying a single globally defined scrub ontology across
India's ecologically diverse landscapes.

The very low values observed in AEZ~1 for most products indicate a strong
mismatch between the strict product mappings and the reference composition in
that zone. This should not be interpreted solely as classifier failure because
temporal differences, class definitions, and the spatial support of the
reference data may also contribute.

\subsection{GLV 2015}
\label{sec:per_aez_glv_2015}

The GLV 2015 dataset contains only 224 crop or scrub observations
nationally. Its per-AEZ sample sizes are therefore too small for robust
regional ranking, with several zones containing fewer than ten observations.
The values in Table~\ref{tab:per_aez_glv_2015} are reported for
completeness but should be interpreted descriptively.

\begin{table*}[t]
\centering
\caption{Per-AEZ overall accuracy on GLV 2015 under the strict
crop-versus-scrub mapping. Values are percentages.}
\label{tab:per_aez_glv_2015}
\scriptsize
\setlength{\tabcolsep}{5pt}
\renewcommand{\arraystretch}{1.04}
\begin{tabular}{crrrrr}
\toprule
\textbf{AEZ} &
\textbf{\(N\)} &
\textbf{Ours} &
\textbf{WC} &
\textbf{DW} &
\textbf{GLC10} \\
\midrule
1  & 1  & 0.00   & 0.00   & 0.00   & 0.00   \\
2  & 16 & 31.25  & 62.50  & 37.50  & 68.75  \\
3  & 2  & 100.00 & 50.00  & 100.00 & 0.00   \\
4  & 30 & 76.67  & 30.00  & 53.33  & 96.67  \\
5  & 7  & 42.86  & 42.86  & 42.86  & 28.57  \\
6  & 18 & 83.33  & 72.22  & 61.11  & 83.33  \\
7  & 43 & 81.40  & 67.44  & 79.07  & 32.56  \\
8  & 9  & 55.56  & 55.56  & 55.56  & 77.78  \\
9  & 2  & 100.00 & 100.00 & 100.00 & 50.00  \\
10 & 10 & 30.00  & 30.00  & 30.00  & 40.00  \\
11 & 4  & 50.00  & 50.00  & 0.00   & 50.00  \\
12 & 5  & 20.00  & 20.00  & 0.00   & 20.00  \\
13 & 50 & 100.00 & 100.00 & 96.00  & 98.00  \\
14 & -- & --     & --     & --     & --     \\
15 & 1  & 100.00 & 100.00 & 100.00 & 100.00 \\
16 & -- & --     & --     & --     & --     \\
17 & 16 & 0.00   & 0.00   & 6.25   & 12.50  \\
18 & 6  & 83.33  & 66.67  & 83.33  & 100.00 \\
19 & 4  & 75.00  & 25.00  & 50.00  & 50.00  \\
\bottomrule
\end{tabular}
\end{table*}

Values of \(0\%\) or \(100\%\) in AEZs containing only one or two observations
are direct consequences of the small regional sample sizes and should not be
interpreted as stable estimates of map quality.

\subsection{Regional Interpretation}
\label{sec:regional_evaluation_interpretation}

The per-AEZ evaluation demonstrates substantial geographic variation in
strict crop--scrub agreement. No single product achieves the highest overall
accuracy in every AEZ or against every reference dataset. The ranking of the
products changes with the reference source, regional class prevalence, and
adopted class harmonization.

Several factors limit direct comparison among AEZs. First, the reference
datasets are unevenly distributed, and some AEZs contain only one of the two
target classes. Second, the products and reference datasets correspond to
different years and use different class definitions and annotation protocols.
Third, scrubland, shrubland, rangeland, sparse vegetation, and tree-covered
open land are not semantically equivalent across the evaluated products.

The regional results are therefore intended to reveal spatial heterogeneity
and sensitivity to a strict scrub definition. The primary evaluation remains
the harmonized farm-versus-scrub--tree analysis reported in the main paper,
which better reflects the treatment of sparse and individual tree pixels in
the proposed LULC framework.

\section{Plantation-Detection Evaluation}
\label{sec:plantation_evaluation}

We separately evaluate the very-high-resolution instance-segmentation model
used to generate agro-horticultural plantation candidates. This evaluation
assesses the model's ability to localize plantation blocks and delineate their
spatial extent before the confidence and area-based filtering described in
Section~\ref{sec:plantation_filtering}.

\subsection{Plantation Annotation Dataset}
\label{sec:plantation_evaluation_dataset}

Plantation imagery was collected from four plantation-rich regions:
Tumakuru, Kolar, Kadiri, and Paithan. The initial imagery collection contained
9,811 candidate \(256\times256\)-pixel tiles. A subset of these tiles was
manually annotated with instance-level polygon masks representing individual
plantation blocks.

The initial annotation dataset contained 657 training images and 72 held-out
test images, with 1,215 plantation polygon annotations. The same 72-image test
set was retained throughout the subsequent hard-negative and CutMix
experiments, allowing direct comparison between the initial and expanded
training configurations.

Initial model inference revealed a recurring failure mode in which natural
tree clusters, non-plantation orchards, and other regularly arranged
vegetation structures were detected as plantations. To expose the model to
these difficult non-plantation contexts, 100 hard-negative image tiles were
collected from regions in which such detections were observed.

For each hard-negative tile, two synthetic training examples were produced by
placing distinct manually annotated plantation instances into the negative
image context using a CutMix-style copy-paste procedure
\cite{yun2019cutmix}. This produced 200 additional training images. The
expanded dataset therefore contained 857 training images, 72 unchanged test
images, and 1,415 plantation polygon annotations.

Table~\ref{tab:plantation_evaluation_dataset} summarizes the two dataset
configurations.

\begin{table}[t]
\centering
\caption{Plantation annotation dataset before and after hard-negative
enrichment and custom CutMix augmentation. The test set remains unchanged.}
\label{tab:plantation_evaluation_dataset}
\small
\setlength{\tabcolsep}{4pt}
\renewcommand{\arraystretch}{1.08}
\begin{tabular}{lrrrr}
\toprule
\textbf{Dataset} &
\textbf{Train} &
\textbf{Test} &
\textbf{Total} &
\textbf{Polygons} \\
\midrule
Initial &
657 & 72 & 729 & 1,215 \\

Hard negatives + CutMix &
857 & 72 & 929 & 1,415 \\
\bottomrule
\end{tabular}
\end{table}

\subsection{Training Configuration}
\label{sec:plantation_training_configuration}

We use the extra-large segmentation variant of YOLO11,
YOLO11x-seg, initialized using pretrained \texttt{yolo11x.pt} transfer
weights. The model operates on the same \(256\times256\)-pixel RGB patches
used elsewhere in the very-high-resolution processing pipeline.

The model is trained for 100 epochs using a batch size of two. Built-in image
augmentations are disabled so that the effect of the separately generated
hard-negative and CutMix training examples is not confounded by additional
augmentation operations.

The optimizer is configured using the Ultralytics
\texttt{optimizer=auto} setting. Under this setting, the training framework
selects either AdamW or SGD according to the estimated number of training
iterations: AdamW is selected when the estimated iteration count does not
exceed 10,000, whereas SGD is selected for larger iteration counts with an
initial learning rate of \(0.01\) and momentum of \(0.9\).

A linear learning-rate schedule is used with an initial learning-rate
parameter of \(\mathrm{lr0}=0.01\) and a final learning-rate factor of
\(\mathrm{lrf}=0.01\). The random seed is fixed to zero.

Table~\ref{tab:plantation_training_configuration} reports the complete
training configuration.

\begin{table}[t]
\centering
\caption{Training configuration of the plantation
instance-segmentation model.}
\label{tab:plantation_training_configuration}
\footnotesize
\setlength{\tabcolsep}{3pt}
\renewcommand{\arraystretch}{1.12}

\begin{tabular}{@{}p{0.29\columnwidth}p{0.64\columnwidth}@{}}
\toprule
\textbf{Setting} & \textbf{Value} \\
\midrule

Model variant
& YOLO11x-seg \\

Initialization
& Pretrained \texttt{yolo11x.pt} weights \\

Input size
& \(256\times256\) pixels \\

Epochs
& 100 \\

Batch size
& 2 \\

Optimizer
& Ultralytics \texttt{auto} mode \\

Optimizer selection
& AdamW for at most 10,000 iterations; otherwise SGD with
\(\mathrm{lr0}=0.01\) and momentum \(=0.9\) \\

Initial learning rate
& \(\mathrm{lr0}=0.01\) \\

Final learning-rate factor
& \(\mathrm{lrf}=0.01\) \\

Learning-rate schedule
& Linear decay \\

Built-in augmentations
& Disabled \\

Custom augmentation
& Hard-negative enrichment and CutMix applied separately \\

Random seed
& 0 \\

Inference threshold
& Confidence \(>0.5\) \\

\bottomrule
\end{tabular}
\end{table}

The initial and expanded plantation models use the same architecture, test
set, input size, and training configuration. The principal experimental
difference is the addition of the hard-negative and custom CutMix examples to
the training collection.

\subsection{Evaluation Metrics}
\label{sec:plantation_evaluation_metrics}

Performance is evaluated on the fixed 72-image held-out test set. We report
mean average precision at an intersection-over-union threshold of \(0.50\)
for both bounding-box localization and instance-mask segmentation.

Bounding-box mAP measures whether plantation instances are correctly
localized by their predicted boxes, whereas mask mAP evaluates the agreement
between the predicted instance masks and the manually annotated plantation
polygons. We denote these metrics as
\(\mathrm{mAP}_{50}^{\mathrm{box}}\) and
\(\mathrm{mAP}_{50}^{\mathrm{mask}}\), respectively.

\subsection{Held-Out Evaluation Results}
\label{sec:plantation_map_results}

Table~\ref{tab:plantation_map_results} compares the initial plantation model
with the model trained using the expanded hard-negative and CutMix dataset.

\begin{table}[t]
\centering
\caption{Held-out plantation-detection results before and after
hard-negative enrichment and custom CutMix augmentation.}
\label{tab:plantation_map_results}
\small
\setlength{\tabcolsep}{5pt}
\renewcommand{\arraystretch}{1.08}
\begin{tabular}{lcc}
\toprule
\textbf{Training dataset} &
\(\mathbf{\mathrm{mAP}_{50}^{box}}\) &
\(\mathbf{\mathrm{mAP}_{50}^{mask}}\) \\
\midrule
Initial &
0.83347 &
0.85314 \\

Hard negatives + CutMix &
0.83794 &
0.84968 \\
\bottomrule
\end{tabular}
\end{table}

The initial model achieves a bounding-box mAP\(_{50}\) of \(0.83347\) and a
mask mAP\(_{50}\) of \(0.85314\). Following hard-negative enrichment and
CutMix augmentation, bounding-box mAP\(_{50}\) increases slightly to
\(0.83794\), while mask mAP\(_{50}\) changes slightly to \(0.84968\).

The corresponding changes are \(+0.00447\) for bounding-box mAP\(_{50}\) and
\(-0.00346\) for mask mAP\(_{50}\). These small differences indicate that
the expanded training set preserves the held-out localization and
segmentation performance of the initial model.

The primary purpose of the hard-negative enrichment was not to maximize
mAP\(_{50}\) on the existing test set. Instead, it was introduced to expose
the model to vegetation structures that had produced visually implausible
plantation detections during broader geographic inference. Because the
held-out test set was constructed before these broader failure cases were
identified, it may not contain enough of these difficult negative structures
for their effect to be reflected strongly in aggregate mAP.

No separate quantitative false-positive benchmark was constructed for the
hard-negative locations. We therefore do not interpret the small change in
mAP as a direct measurement of false-positive reduction. Rather, the
experiment shows that targeted hard-negative enrichment can be introduced
without materially degrading held-out plantation localization or mask
segmentation performance.

\subsection{Qualitative Error Analysis}
\label{sec:plantation_qualitative_evaluation}

\begin{figure*}[t]
\centering
\begin{minipage}[t]{0.48\textwidth}
    \centering
    \includegraphics[width=\linewidth]{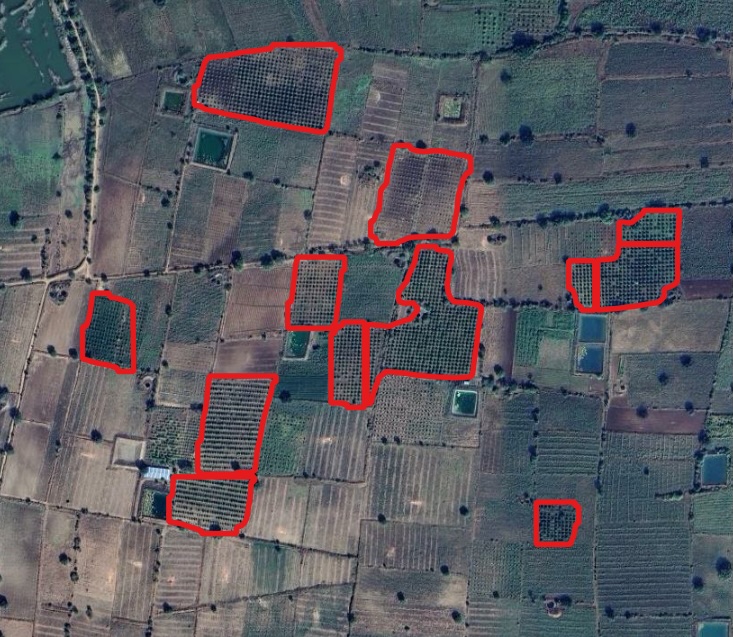}\\
    \small (a) Representative correctly detected plantation blocks.
\end{minipage}
\hfill
\begin{minipage}[t]{0.48\textwidth}
    \centering
    \includegraphics[width=\linewidth]{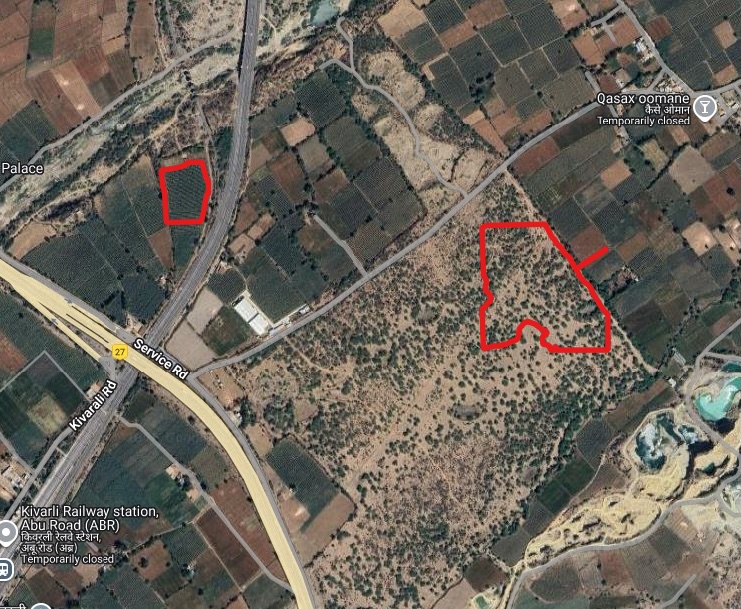}\\
    \small (b) Difficult non-plantation vegetation structures.
\end{minipage}
\caption{Representative examples used in the qualitative assessment of the
plantation model. The difficult negative examples motivated the targeted
hard-negative and CutMix enrichment of the training dataset.}
\label{fig:plantation_detection_examples}
\end{figure*}

Figure~\ref{fig:plantation_detection_examples} illustrates representative
plantation detections and difficult non-plantation structures encountered
during model development. Correct detections generally correspond to
contiguous plantation blocks with repeated canopy organization and
well-defined management boundaries. Difficult cases include natural tree
clusters, orchards, and regularly spaced vegetation patterns whose local
geometry resembles managed plantations.

During production inference, predictions with confidence greater than
\(0.5\) are retained as plantation candidates. These outputs are not treated
directly as final labels. They are georeferenced and subjected to the
plantation area filter and overlap-resolution procedure described in
Section~\ref{sec:segment_filtering}. The model evaluation therefore measures
the quality of the candidate-generation component, while the downstream
filtering stage further prioritizes the precision of the plantation
supervision used by the \(10\,\mathrm{m}\) classification pipeline.

\section{Qualitative Results}
\label{sec:qualitative_results}

The quantitative reference datasets used in this study are geographically
uneven and do not provide complete coverage of the farm--scrub transition or
the newly introduced agro-horticultural plantation class. We therefore
complement the quantitative evaluation with qualitative inspection of the
predicted maps across multiple regions and years.

The qualitative analysis has three objectives. First, it examines whether the
predicted farm, non-agricultural, tree, and built-up classes form spatially
coherent landscape patterns. Second, it evaluates whether the plantation
predictions correspond to visibly organized tree-crop regions rather than
ordinary tree cover. Third, it examines whether temporal changes in predicted
plantation coverage are consistent with visible changes in historical
high-resolution imagery.

These examples are intended to illustrate the spatial behaviour of the
resulting maps. They are not treated as a substitute for independent
quantitative validation.

\subsection{Regional Land-Use and Land-Cover Outputs}
\label{sec:regional_lulc_outputs}

\begin{figure*}[t]
    \centering
    \includegraphics[width=\linewidth]{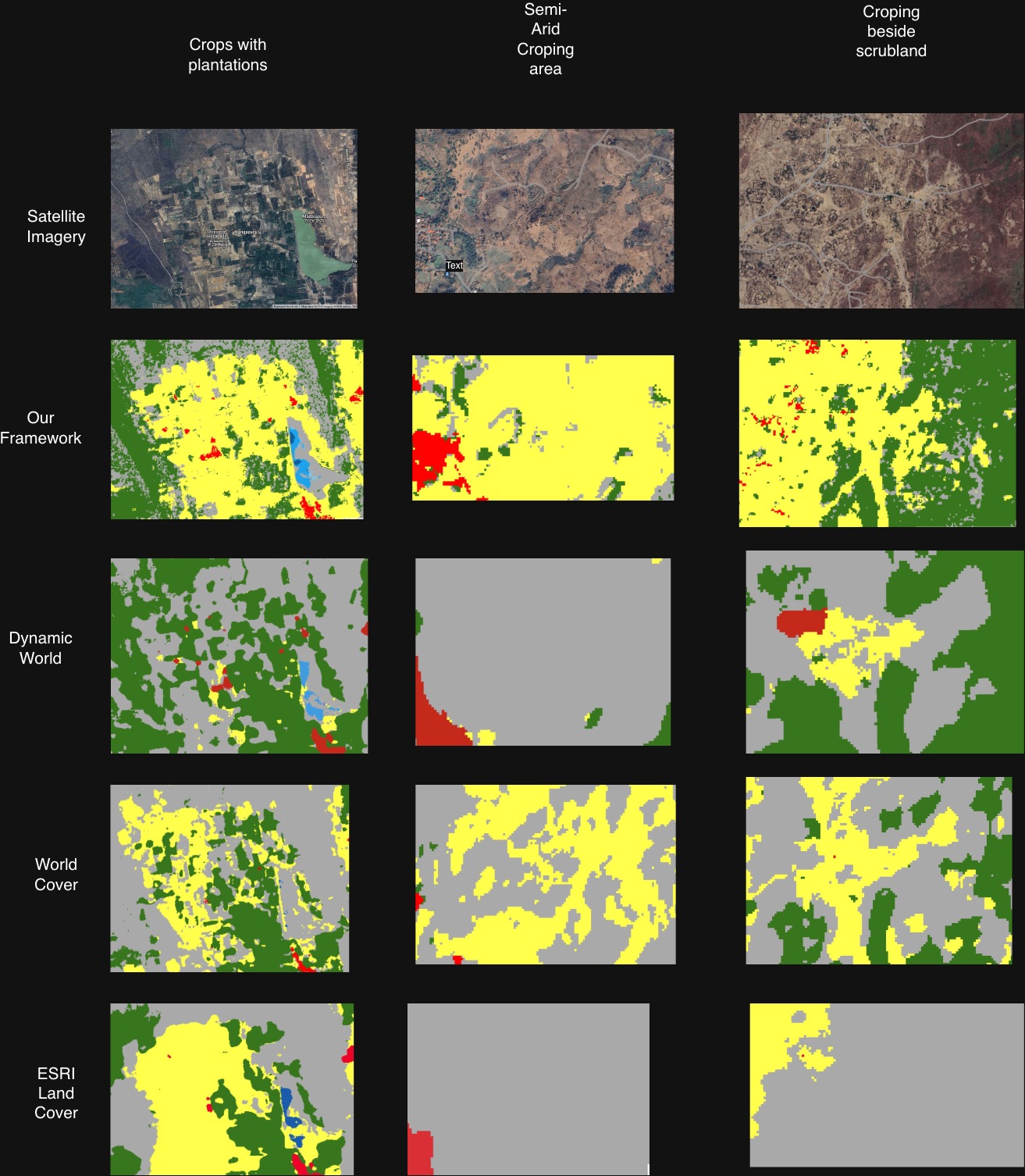}
    \caption{\textbf{Representative LULC outputs across multiple regions.}
    Agricultural land is shown in yellow, scrub--barren and other
    non-agricultural open land in grey, built-up land in red, and tree cover
    in green.}
    \label{fig:regional_lulc_outputs}
\end{figure*}

Figure~\ref{fig:regional_lulc_outputs} presents representative LULC outputs
from multiple regions. Agricultural land is shown in yellow,
scrub--barren or non-agricultural open land in grey, built-up land in red,
and tree cover in green.

Across the illustrated regions, the predicted classes form spatially
contiguous patterns rather than isolated pixel-level fragments. Agricultural
predictions generally follow parcel-scale landscape organization, while large
contiguous open-land regions are assigned to the non-agricultural category.
Tree-covered regions remain distinguishable from both agricultural land and
scrub-dominated open land.

The examples also illustrate the purpose of separating farm and
non-agricultural regions before reintegrating the remaining IndiaSAT classes.
The resulting maps preserve the broader spatial structure of built-up, tree,
and open-land regions while refining the distinction between agricultural
parcels and nearby scrub-dominated landscapes.

These visual results should not be interpreted as complete polygon-boundary
validation. The final map is generated at \(10\,\mathrm{m}\) resolution, and
the very-high-resolution segments are used as training supervision rather
than as the final wall-to-wall output. The qualitative inspection instead
assesses whether the learned class distinctions produce plausible regional
landscape patterns after national-scale classification.

\subsection{Annual Map Visualization}
\label{sec:annual_map_visualization}

\begin{figure*}[t]
    \centering
    \includegraphics[width=\linewidth]{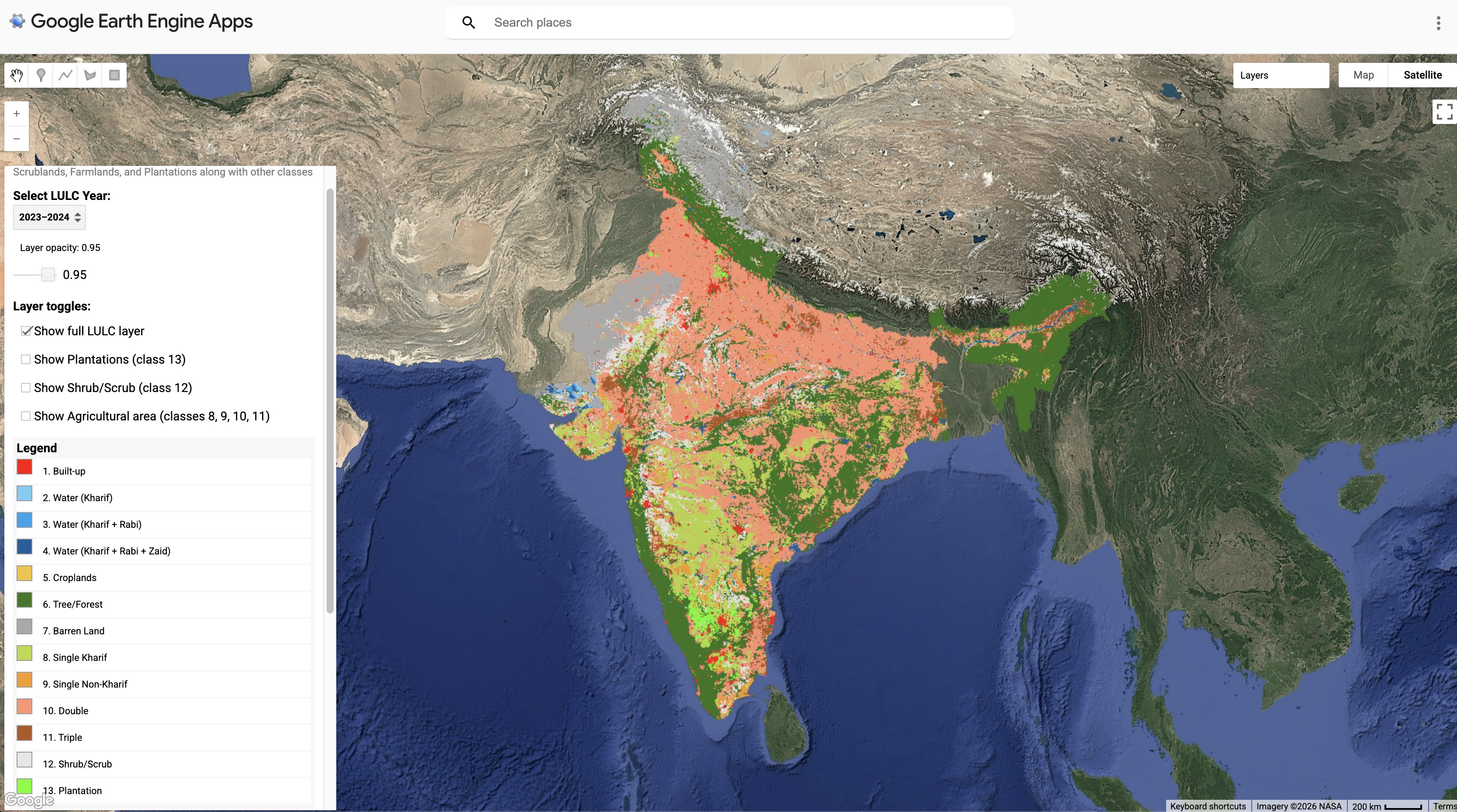}
    \caption{\textbf{Interactive visualization of the annual pan-India LULC
    maps from 2017 to 2025.} The interface supports spatial and temporal
    inspection of the generated annual layers.}
    \label{fig:annual_lulc_application}
\end{figure*}

The complete annual LULC series from 2017 to 2025 is accessible through the
interactive visualization interface shown in
Figure~\ref{fig:annual_lulc_application}. The interface allows the annual
layers to be inspected consistently across locations and years.

The annual visualization is particularly useful for examining whether
predicted class patterns persist across neighbouring pixels and whether
apparent changes are spatially coherent. It also enables inspection of
locations that are not represented in the available public validation
datasets.

Because the annual maps may use imagery acquired at different times within
each mapping period, visual temporal comparisons are interpreted at the
annual-map level rather than as precise change-date estimates.

\subsection{Temporal Plantation Assessment}
\label{sec:temporal_plantation_assessment}

No public, nationally distributed reference dataset containing
year-specific plantation boundaries was available for a direct temporal
accuracy assessment. We therefore conducted a qualitative temporal comparison
between the annual plantation predictions and historical high-resolution
imagery.

For selected plantation regions, predicted plantation coverage from 2017 to
2025 was compared visually with the corresponding historical imagery.
Particular attention was given to whether the appearance, expansion, or
contraction of organized canopy patterns was reflected in the predicted
plantation class.

\begin{figure*}[t]
    \centering
    \includegraphics[width=\linewidth]{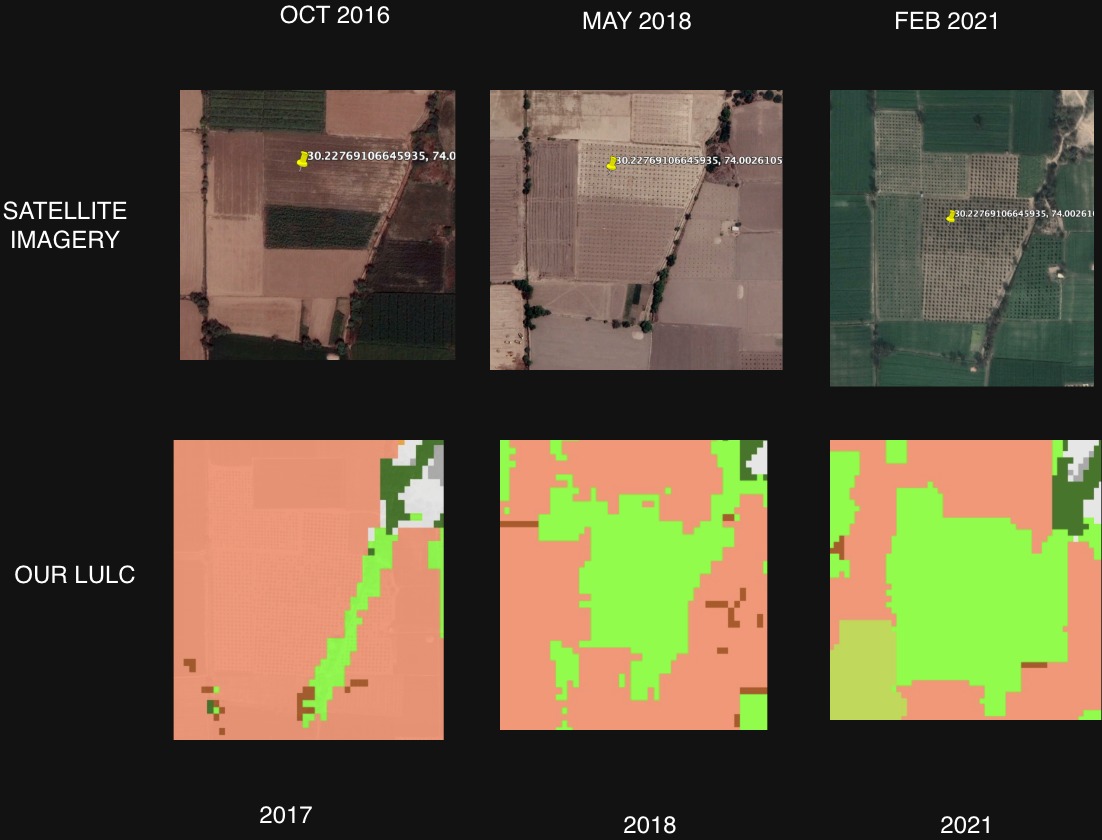}
    \caption{\textbf{Temporal example of plantation predictions.}
    Plantation is shown in light green, tree cover in dark green,
    double-cropped agricultural land in red, and scrub-dominated land in
    grey. The sequence is used to compare changes in predicted plantation
    coverage with changes visible in historical high-resolution imagery.}
    \label{fig:temporal_plantation_predictions}
\end{figure*}

Figure~\ref{fig:temporal_plantation_predictions} illustrates one such
temporal sequence. In this visualization, plantation is shown in light green,
tree cover in dark green, double-cropped agricultural land in red, and
scrub-dominated land in grey.

The illustrated sequence shows that plantation predictions can be maintained
as a distinct category from surrounding agricultural land, scrub, and other
tree cover across annual maps. Where organized canopy coverage visibly
changes through time, the predicted plantation extent exhibits a corresponding
spatial change.

This temporal comparison provides qualitative evidence that the plantation
class is not simply a static redistribution of the tree class. However, it
does not constitute a formal change-detection evaluation. Differences among
annual predictions may also be influenced by imagery timing, canopy
phenology, image quality, or variation in the annual satellite
representations.

\subsection{National Distribution of Plantation Predictions}
\label{sec:national_plantation_distribution}

\begin{figure*}[t]
    \centering
    \includegraphics[width=\linewidth]{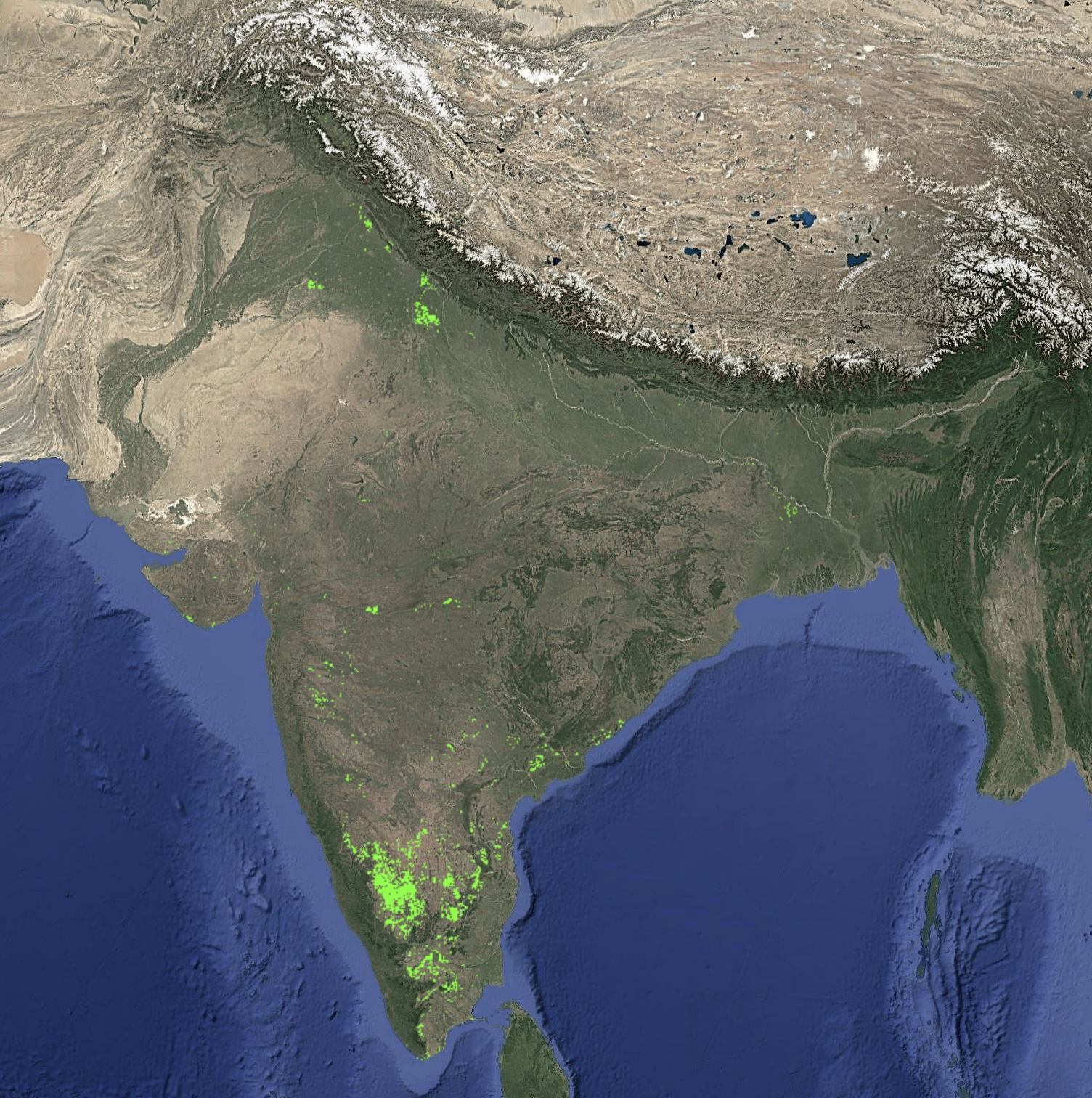}
    \caption{\textbf{Pan-India distribution of predicted
    agro-horticultural plantations.} The map illustrates the geographic
    distribution of the plantation class after national-scale
    \(10\,\mathrm{m}\) classification and integration.}
    \label{fig:pan_india_plantations}
\end{figure*}

Figure~\ref{fig:pan_india_plantations} presents the national distribution of
the predicted agro-horticultural plantation class.

The national output demonstrates that the plantation class is not restricted
to the regions used to construct the very-high-resolution annotation
dataset. Plantation predictions occur across geographically separated parts
of the country, enabling the class to be represented consistently within the
national LULC legend.

The national distribution itself should not be interpreted as an estimate of
plantation-area accuracy. Rather, it demonstrates the geographic application
of the learned plantation representation after training on the filtered
very-high-resolution supervision.

\subsection{Geographic Transfer to Northern India}
\label{sec:plantation_geographic_transfer}

\begin{figure*}[t]
    \centering
    \includegraphics[width=\linewidth]{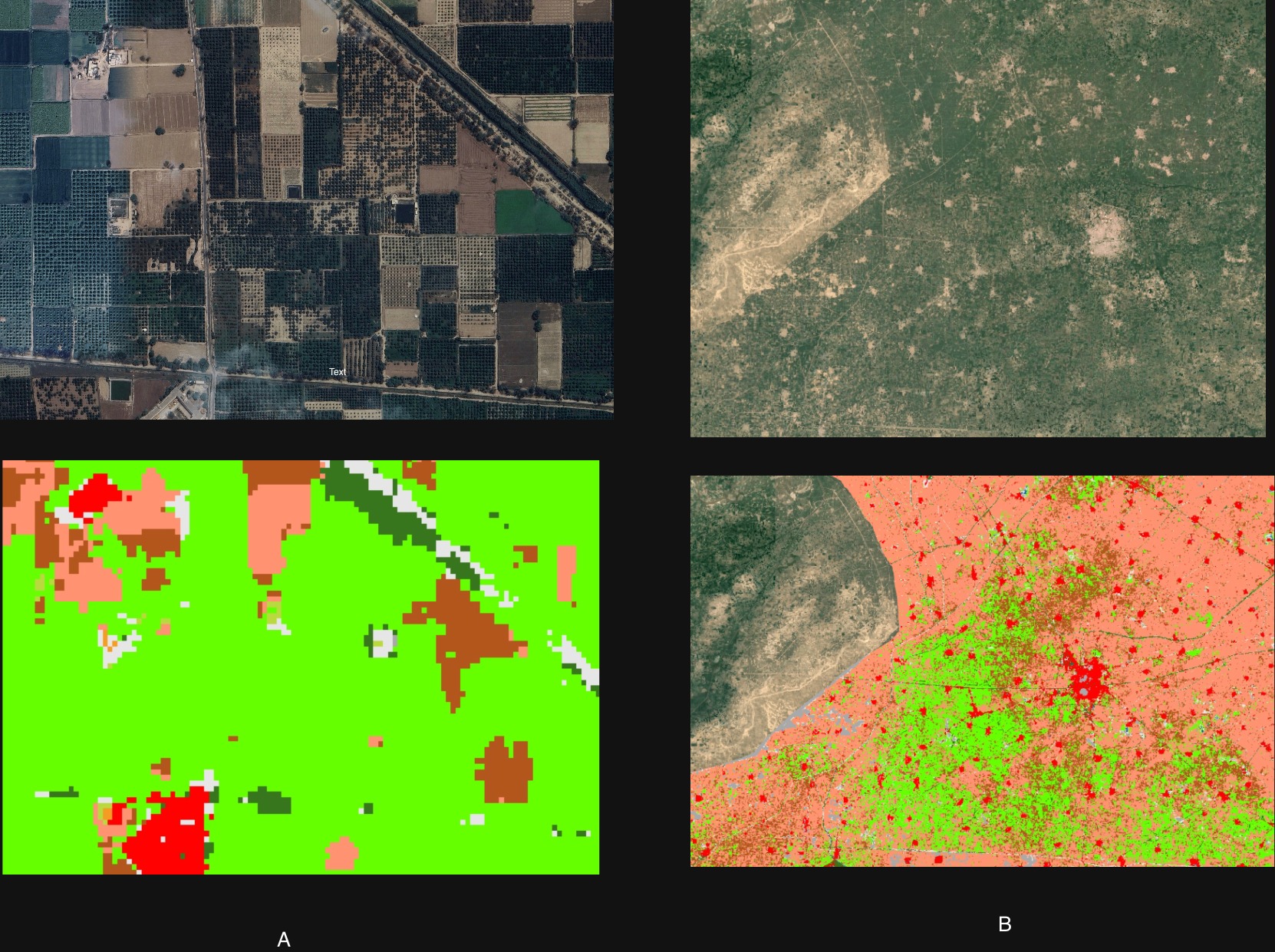}
    \caption{\textbf{Predicted kinnow plantations near Abohar in northern
    India.} This example illustrates application of the plantation class in
    a region geographically distinct from the principal very-high-resolution
    annotation regions.}
    \label{fig:abohar_plantations}
\end{figure*}

The plantation instance-segmentation model was developed using annotated
examples from plantation-rich regions in Karnataka and Maharashtra.
Figure~\ref{fig:abohar_plantations} presents predictions for kinnow
plantations near Abohar in northern India, geographically separated from the
principal annotation regions.

The Abohar example indicates that the learned plantation representation can
identify organized horticultural canopy patterns outside the principal
training regions. This provides a qualitative example of geographic transfer,
although a dedicated manually annotated test set from northern India would be
required to quantify out-of-region performance.

\subsection{Observed Ambiguities and Failure Modes}
\label{sec:qualitative_failure_modes}

Visual inspection also reveals several sources of ambiguity. Fallow,
recently harvested, or sparsely cultivated fields may resemble scrub-dominated
open land in annual satellite representations. Conversely, scrub regions
containing regular vegetation patterns may resemble fragmented agricultural
parcels.

For plantations, natural tree clusters, orchards, and regularly spaced
non-plantation vegetation can exhibit canopy arrangements similar to managed
plantation blocks. These visually difficult structures motivated the
hard-negative and CutMix enrichment described in
Section~\ref{sec:plantation_evaluation}.

Additional ambiguity occurs where individual trees or narrow tree-covered
boundaries are embedded within agricultural parcels. At \(10\,\mathrm{m}\)
resolution, such pixels may be assigned to tree cover even though the
surrounding landscape is agricultural. This behaviour also motivates the
broader scrub--tree harmonization used in the primary quantitative
evaluation.

Temporal interpretation introduces further uncertainty because the
very-high-resolution imagery used for visual comparison and the annual
satellite representations may not correspond to exactly the same acquisition
date. Apparent disagreement may therefore reflect phenological or acquisition
differences rather than a persistent class error.

Overall, the qualitative examples support the spatial coherence of the
national maps, the separation of plantation from the existing agricultural
and tree classes, and the applicability of the plantation representation
beyond its principal annotation regions. At the same time, the observed
ambiguities reinforce the need to interpret these examples as complementary
visual evidence rather than as independent accuracy estimates.

\section{Data, Artifact and Code Availability}
\label{sec:data_availability}

This supplementary material serves as the data appendix for the datasets and
artifacts introduced in this work. The generated annual pan-India LULC outputs for 2017--2025 \chg{are publicly available at \url{https://doi.org/10.5281/zenodo.25161825}}.

To support reproducibility, the complete research release will additionally
include the intermediate artifacts produced by the proposed pipeline. These
will include the agro-ecological-zone partitions, candidate and selected grid
locations, very-high-resolution tile indices, generated farm and
non-agricultural boundary candidates, filtered high-confidence training
boundaries, plantation annotations, plantation training and test splits, and
the corresponding class labels used to train the \(10\,\mathrm{m}\)
classifiers. We will also release the derived evaluation tables and the
configuration files required to reproduce the representative-grid-selection,
threshold-sensitivity, and plantation-detection experiments.

The release will contain only data and imagery-derived artifacts that can be
redistributed under the applicable source-data terms. For source imagery or
third-party reference datasets that cannot be redistributed directly, we will
provide the corresponding identifiers, geographic extents, processing
instructions, and source links required to reconstruct the inputs.

The code is available at \url{https://github.com/ramank1137/Scrubland-Field-Delineation}.

\section{Computing Infrastructure and Software Environment} \label{sec:computing_infrastructure} The local experiments were run on a Dell Precision 5860 Tower with Ubuntu~22.04.5 LTS. The system has one Intel Xeon w3-2423 processor with six physical cores and 12 logical CPUs, 125\,GiB of RAM, and one NVIDIA RTX~4500 Ada Generation GPU with 24\,GB of memory. The NVIDIA driver version was 550.163.01 and the CUDA version reported by the system was 12.4. All GPU experiments were run on this single GPU. The experiments used Python~3.10.20 in a Conda environment. The package versions available in the archived environment include NumPy~2.2.6, Pandas~2.2.3, GeoPandas~1.0.1, Shapely~2.0.7, Matplotlib~3.10.9, the Google Earth Engine Python API~1.7.36, and geemap~0.37.2. Google Earth Engine was used for the large-scale geospatial parts of the pipeline, including AEZ partitioning, satellite-embedding extraction, clustering, training-sample generation, AEZ-specific classification, evaluation, and export of the annual national maps. The computing resources used internally by Google Earth Engine are managed by the platform and were not configured by us.

\end{document}